\pdfoutput=1
\documentclass{article}

\usepackage{iclr2027_conference,times}

\usepackage{amsmath}
\usepackage{amssymb}
\usepackage{amsfonts}
\usepackage{amsthm}
\usepackage{mathtools}
\usepackage{bm}
\usepackage{graphicx}
\usepackage{booktabs}

\usepackage{multirow}
\usepackage{array}
\usepackage{tabularx}
\usepackage[section]{placeins}

\usepackage{algorithm}
\usepackage{algpseudocode}

\usepackage{xcolor}
\usepackage{enumitem}
\usepackage{microtype}
\usepackage{url}
\usepackage{hyperref}

\hypersetup{
    colorlinks=true,
    linkcolor=blue,
    citecolor=blue,
    urlcolor=blue,
    pdfauthor={Nischal Subedi, Iryna Snahoshchenko, Peng Zhao},
    pdftitle={Finite-Time Hessian Sketching Below the Effective-Dimension Threshold}
}

\graphicspath{
    {figures/}
    {images/}
}

\allowdisplaybreaks

\newtheorem{theorem}{Theorem}[section]
\newtheorem{proposition}[theorem]{Proposition}
\newtheorem{lemma}[theorem]{Lemma}
\newtheorem{corollary}[theorem]{Corollary}

\theoremstyle{definition}

\theoremstyle{remark}
\newtheorem{remark}[theorem]{Remark}

\providecommand{\FT}{\ensuremath{\mathrm{FT}}}

\title{Finite-Time Hessian Sketching Below the Effective-Dimension Threshold}

\author{
    Nischal Subedi, Iryna Snahoshchenko \& Peng Zhao\\
    Department of Applied Economics and Statistics\\
    University of Delaware\\
    Newark, DE 19716, USA\\
    \texttt{\{nsubedi,isnahos,pzhao\}@udel.edu}
}

\iclrfinalcopy

\begin{document}

\maketitle
\lhead{Accepted at ICLR 2027}

\begin{abstract}
Distributed Hessian sketching gives each worker only a small sketched matrix.
Averaging the workers' Newton directions reduces random error, but not the
bias that all small sketches share. Positive-shift debiasing requires the sketch size
\(m\) to exceed the effective dimension of the Hessian; we study
memory-capped workers with smaller \(m\). We
show that no stable sketched inverse with a positive or negative shift
recovers the mean Newton direction when \(m\) is below a smaller threshold
that we call the fold. This holds for any number of workers once the gradient
has components on two distinct Hessian eigenvalues. We introduce \emph{finite-time Hessian sketching} (FT): each worker
runs a negatively shifted gradient flow on its sketched quadratic and stops
it at a finite time, which keeps the worker operator positive semidefinite even when
the shifted sketched Hessian is indefinite. Our main
result assumes Gaussian sketches in the proportional limit, weak
regularization and a Hessian with a few large eigenvalues above a tail of
high effective rank. Let \(\zeta\) be the ratio of the sketched-tail spread to
the smallest large eigenvalue. When the large
eigenvalues and the gradient's weights on them stay in fixed proportion,
every stable shifted inverse keeps a mean-direction loss of at least order
\(\zeta^2\), whereas FT with explicit parameters reaches
\(O(\zeta^4\log^2(1/\zeta))\) under conditions on the tail spread. Below the fold, FT has a smaller mean-direction loss than every stable shifted inverse
for any gradient with weight on two or more eigenvalues in the limit.
Averaging
\(q\) workers of a fixed policy reduces the remaining variance at rate
\(1/q\), which gives contraction bounds on quadratics with no condition on
the sketch size. Experiments confirm the predicted
response matching and worker crossover and show fewer outer iterations on
synthetic and real-data problems with small local sketches.

\end{abstract}

\section{Introduction}
\label{sec:introduction}

Newton's method scales each step by the curvature, but forming and factoring
a large Hessian is often too expensive. At an iterate \(x\) of
\(F(x)=f(x)+{\lambda}\|x\|^2/{2}\), with \(f\) convex and twice
differentiable and \(\lambda>0\), let \(H=\nabla^2f(x)\) and
\(g=\nabla F(x)\). The Newton direction is
\(d_\star=(H+\lambda I)^{-1}g\).

Massively parallel Hessian sketching splits this work across workers
\citep{derezinski2020debiasing,romanov2025newton}. Worker \(j\) draws a
Gaussian sketch \(S_j\in\mathbb{R}^{m\times d}\), forms
\(B_j=S_jHS_j^\top\), and returns \(S_j^\top(B_j+\alpha I)^{-1}S_jg\) for a
local shift \(\alpha\), which is stable when \(B_j+\alpha I\) is positive
definite; the server averages the \(q\) directions. More
workers reduce random error but leave the mean response unchanged: in the
proportional limit a stable sketched inverse acts in the mean like
\((H+\kappa I)^{-1}\) for an effective regularization \(\kappa\) that the
shift sets and that in general differs from \(\lambda\). Existing
positive-shift corrections set the effective regularization to \(\kappa=\lambda\)
\citep{derezinski2020debiasing,romanov2025newton}, which is possible only when
\(m\) exceeds the effective dimension \(d_1(\lambda)\)\(\,=\sum_ih_i/(h_i+\lambda)\),
where \(h_i\) are the eigenvalues of \(H\). A larger sketch costs
\(m\) Hessian--vector products and \(O(md)\) memory per worker, which a
per-worker cap may not allow. These corrections bypass smaller
sketches. We study sketch sizes below the fold threshold defined next,
where no stable shift of either sign works. In our memory-capped, massively parallel
setting, synchronization rounds are the binding cost, so we count outer
iterations at a fixed local sketch.

\begin{figure}[t]
    \centering
    \includegraphics[width=\linewidth]{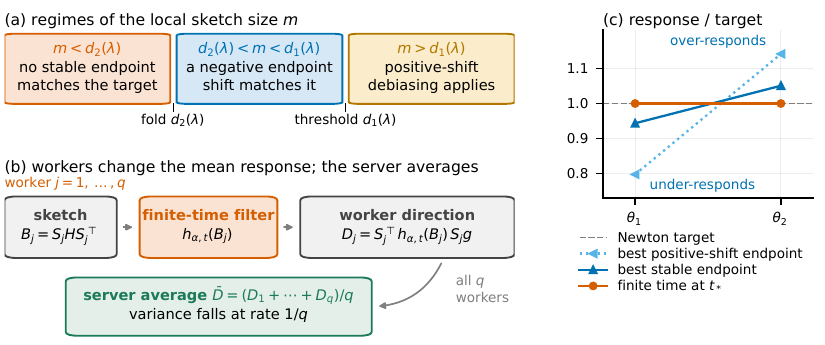}
    \caption{\textbf{Finite-time correction before worker averaging.}
    \textbf{(a)} Sketch-size regimes: a positive shift reaches the Newton
    target for \(m>d_1(\lambda)\), a negative shift for
    \(d_2(\lambda)<m<d_1(\lambda)\), and no stable shift for
    \(m<d_2(\lambda)\).
    \textbf{(b)} FT corrects the mean response of each worker; averaging
    across workers reduces the variance.
    \textbf{(c)} After a common rescaling, FT matches the response on both
    spikes that carry the gradient, while the best stable endpoint leaves a
    mismatch.}
    \label{fig:overview}
\end{figure}

Negative shifts help only up to a point. In the proportional Gaussian limit,
\citet{lejeune2024asymptotics} characterize the stable negative branch of
the sketched inverse and the lower end of the effective regularization it
reaches. The matching threshold on the sketch size is
\(d_2(\lambda)=\sum_i\{h_i/(h_i+\lambda)\}^2\le d_1(\lambda)\): it decides
whether a stable negative shift can still reach \(\kappa=\lambda\). We call
this threshold the fold rather than a lower limit because it binds only
stable inverses. For \(d_2(\lambda)<m<d_1(\lambda)\) a
stable negative shift still reaches the target; for \(m<d_2(\lambda)\) no
stable shift does, positive or negative (Proposition~\ref{prop:threshold}),
and extra workers only estimate the biased mean more precisely
(Figure~\ref{fig:overview}a).

We get past this limit by replacing the shifted inverse with a finite-time
filter, the early-stopped, negatively shifted gradient flow of
\citet{zhao2026negative}, which introduced it for regression. Each worker runs this flow on its
sketched
quadratic for a time \(t\) and returns the result mapped back to
\(\mathbb{R}^d\). The negative shift counteracts the shrinkage of the small
sketch, and stopping at a finite \(t\) bounds the amplification. As
\(t\to\infty\) the flow converges to the shifted inverse above, which we
therefore call a fixed-shift \emph{endpoint}, but only when the shifted
system is stable. At finite \(t\) the flow is defined for every shift, even
past the endpoint's pole, and the operator it applies is positive
semidefinite even when the shifted sketched Hessian is indefinite. With the
stopping time as a second parameter, \emph{finite-time Hessian sketching}
(FT) reaches mean directions that no stable endpoint can.

We compare directions by the scale-free Newton-energy ray loss of
Section~\ref{sec:setup}, which on a quadratic is the relative objective gap
after the best step along the direction. It is \(0\) for the Newton
direction and \(1\) for a direction that makes no progress. Its value at
the mean worker direction, the limit of the server average as \(q\to\infty\),
is the \emph{mean-direction loss}.

\paragraph{Contributions.}
\begin{itemize}[leftmargin=*,itemsep=1pt,topsep=2pt]
    \item \textbf{A limit of fixed-shift debiasing.} Below the fold, every
    stable fixed-shift endpoint keeps a mean-direction loss above a positive
    floor after the best rescaling when the gradient has
    components on two eigenvectors with distinct eigenvalues; more workers do
    not reduce it (Proposition~\ref{prop:threshold}). This covers the positive
    corrections of \citet{derezinski2020debiasing} and
    \citet{romanov2025newton} and the negative branch of
    \citet{lejeune2024asymptotics}.
    \item \textbf{Finite-time correction with sharper rates.} Our main result
    concerns a gradient that lies on a few large eigenvalues (the head) well
    above a long tail. Under weak
    regularization and the high-effective-rank tail conditions of
    Theorem~\ref{thm:rate-separation}, an explicit FT pair (shift and stopping time) whose shift lies
    beyond the stability boundary of every endpoint gives
    mean-direction loss \(O(\zeta^4\log^2(1/\zeta))\), compared with an
    endpoint floor of \(\Omega(\zeta^2)\) for fixed relative head locations
    and weights. Here the small parameter \(\zeta\) is the ratio of the
    sketched-tail spread to
    the smallest head eigenvalue; it is small when the head stands well
    above the tail. Joint tuning can improve on this pair and
    matches both limiting responses exactly in a two-spike example
    (Section~\ref{sec:spiked-experiment}).
    \item \textbf{Gains beyond the head.} Below the fold, for any gradient on
    two or more eigenvalues in the limit, also when it lies only on the tail, some finite-time
    pair has a smaller mean-direction loss than every stable endpoint
    (Propositions~\ref{prop:any-source} and~\ref{prop:tail-band}). On the
    tail-only gradients of Appendix~\ref{app:power-law-head}, in closed loops FT needs
    fewer rounds in all 12 paired runs at \(q=1024\).
    \item \textbf{A finite-worker guarantee.} For any fixed
    positive-semidefinite worker rule, we bound the averaged direction's
    loss by its mean-direction error and a variance term that decreases as
    \(1/q\), with no condition on the sketch size. This yields a sufficient
    worker count for FT to overtake an endpoint, a fixed-budget bound and
    contraction guarantees on
    quadratics (Theorem~\ref{thm:calibrated-workers}), also for selection on
    the current workers when a reference pair fixed in advance stays among the
    candidates (Proposition~\ref{prop:retained-reference}).
    \item \textbf{Simulation and real-data evidence.} Experiments on
    fixed spectra, sampled covariance models and real data
    show FT's advantage with small sketches and many workers. On sampled
    covariance models, the gain persists with parameter reuse and
    without outer calibration; control experiments show how the gain
    depends on gradient geometry
    (Section~\ref{sec:experiments}). To reach the same accuracy, FT also needs
    fewer round trips and Hessian--vector products than the tuned stable
    endpoint (Section~\ref{sec:closed-loop}).
\end{itemize}

\section{Related Work}
\label{sec:related}

Randomized Newton and Hessian-sketch methods reduce the cost of second-order
steps through low-dimensional projections
\citep{pilanci2016iterative,pilanci2017newton,lacotte2020effective}.
In massively parallel variants, workers approximate a shared Newton
direction independently and the server averages their outputs
\citep{derezinski2020debiasing,romanov2025newton}. Existing corrections
rescale the local regularization or the averaged direction
\citep{derezinski2020debiasing,zhang2023optimal}, and adaptive methods grow
the sketch until an effective-dimension condition holds
\citep{romanov2025newton}. Resolvent equivalents give the limiting response
of these shifted inverses, and ensemble analyses show that averaging reduces
their fluctuations without changing that response
\citep{lejeune2024asymptotics,du2023subsample}. We work below the fold,
where no stable fixed-shift endpoint reaches the target response. The worker
filter is the signed finite-time filter of negative-shifted gradient descent
\citep{zhao2026negative}, which established the negative-ridge barrier and
early-stopped negative-shifted descent for regression. The novelty of this paper is the
Hessian-sketch analogue: the fold barrier for distributed endpoints, the
bias-cancelling shift that lies beyond their stability boundary, the
Newton-direction rates under the scale-free ray loss, and the finite-worker
averaging and optimization guarantees.

\section{Theory}
\label{sec:theory}

\paragraph{Standing assumptions.}
(A1) At the analyzed iterate, \(H\succeq0\), \(\lambda>0\) and \(g\ne0\);
each statement concerns one outer step for the quadratic model below.
(A2) Sketches have iid \(N(0,1/m)\) entries and are independent across
workers and of any fixed policy assessed on them; selection on the same pool
is not covered, except as in Proposition~\ref{prop:retained-reference}. (A3) Limits take \(d,m\to\infty\) with \(d/m\to\gamma>1\) and
a tail satisfying (G1)--(G3) of Appendix~\ref{app:spiked-proof}.
(A4) Separations take a gradient with positive Newton-energy weight on two
distinct eigenvalues; the rate theorem adds an outlying head and
\(\lambda\le\rho\mu_0\), \(\rho<1\). The finite-worker theorem needs only
(A1)--(A2). Appendix~\ref{app:assumptions} states the assumptions in full;
proofs are in Appendices~\ref{app:structural} and~\ref{app:spiked-proof}.

\subsection{The stable-endpoint barrier}
\label{sec:setup}
\label{sec:mean-shape}

At a fixed outer iterate, write \(A=H+\lambda I\),
\(d_\star=A^{-1}g\), and \(Q(d)=\tfrac12d^\top Ad-g^\top d\).
Worker \(j\) forms \(B_j=S_jHS_j^\top\) and returns
\(D_j=M_jg\), where \(M_j=S_j^\top h(B_j)S_j\) applies a scalar filter
\(h\) to the eigenvalues of \(B_j\): \(h(b)=1/(b+\alpha)\) for an endpoint,
and the finite-time filter of Section~\ref{sec:method} for FT. The server
averages \(\overline D=q^{-1}\sum_jD_j\).

The outer step size absorbs any positive scale, so we measure only the
direction, through the Newton-energy ray loss
\begin{equation}
    \mathcal R_{\rm ray}(d)
    =
    \min_{c\ge0}
    \frac{\|cd-d_\star\|_A^2}{g^\top A^{-1}g}.
    \label{eq:ray-risk}
\end{equation}
When \(g^\top d>0\),
\begin{equation}
    \mathcal R_{\rm ray}(d)
    =
    1-
    \frac{(g^\top d)^2}
         {(d^\top A d)(g^\top A^{-1}g)}.
    \label{eq:ray-risk-closed}
\end{equation}
On a quadratic objective this is exactly the relative objective gap after
the best step along \(d\).

Let \(h_1,\ldots,h_d\) be the eigenvalues of \(H\), and define
\begin{equation}
    d_1(\mu)=\sum_{i=1}^d\frac{h_i}{h_i+\mu},
    \qquad
    d_2(\mu)=\sum_{i=1}^d\left(\frac{h_i}{h_i+\mu}\right)^2,
    \qquad
    \ell(\mu)=\mu\left(1-\frac{d_1(\mu)}{m}\right).
\label{eq:resolvent-map}
\end{equation}
If \(\operatorname{rank}(H)>m\), the fold \(\mu_0>0\) solves
\(d_2(\mu_0)=m\); the name refers to the shift map \(\ell\), which turns back
at \(\mu_0\) because \(\ell'(\mu)=1-d_2(\mu)/m\). The two thresholds are
\begin{equation}
    \ell(\lambda)<0
    \iff
    m<d_1(\lambda),
    \qquad
    \lambda<\mu_0
    \iff
    m<d_2(\lambda).
    \label{eq:threshold-regimes}
\end{equation}
The first marks where the shift that targets \(\lambda\) turns negative; the
second, where \(\lambda\) falls below every effective regularization a
stable endpoint can reach (Proposition~\ref{prop:threshold}).

Write \(H=U\operatorname{diag}(h_i)U^\top\) and express \(g\) in this basis;
we call these coordinates the \emph{source}. Its Newton-energy weights are
\begin{equation}
    w_i
    =
    \frac{g_i^2/(h_i+\lambda)}
         {g^\top A^{-1}g},
    \qquad
    \sum_i w_i=1.
    \label{eq:newton-energy-weights}
\end{equation}
By Gaussian sign symmetry, \(\mathbb EM=U\operatorname{diag}(\eta_i)U^\top\),
so the mean direction multiplies the \(i\)th Newton coordinate by the
relative response \(r_i=(h_i+\lambda)\eta_i\). For a fixed
positive-semidefinite spectral rule with nonzero mean action, the
mean-direction loss \(R_\infty=\mathcal R_{\rm ray}(\mathbb E[M]g)\) is the
weighted relative variance of these responses:
\begin{equation}
    R_\infty
    =
    1-
    \frac{\left(\sum_i w_i r_i\right)^2}
         {\sum_i w_i r_i^2}
    =
    \frac{\operatorname{Var}_w(r)}
         {\mathbb E_w[r^2]}.
    \label{eq:mean-shape}
\end{equation}
Matching the Newton direction therefore means flattening the responses on
the eigenvalues that carry the source (Proposition~\ref{prop:mean-shape} in
Appendix~\ref{app:structural}). For an endpoint with effective
regularization \(\kappa\), write \(r_i(\kappa)=(h_i+\lambda)/(h_i+\kappa)\) and
\(J_{\rm end}(\kappa)=\operatorname{Var}_w(r(\kappa))/\mathbb E_w[r(\kappa)^2]\).

\begin{proposition}[Stable-endpoint barrier]
\label{prop:threshold}
\label{prop:negative-endpoint-floor}
Suppose \(\operatorname{rank}(H)>m\).
\begin{enumerate}[leftmargin=*,itemsep=3pt,topsep=3pt,label=(\roman*)]
    \item \textup{Stable endpoint responses.}
    Under the proportional deterministic equivalent of
    \citet{lejeune2024asymptotics}, stable endpoints have limiting mean action
    \((H+\kappa I)^{-1}\) with \(\alpha=\ell(\kappa)\) and \(\kappa>\mu_0\).
    The target \(\kappa=\lambda\) requires a negative local shift when
    \(d_2(\lambda)<m<d_1(\lambda)\); below the fold,
    \(m<d_2(\lambda)\), every stable endpoint has \(\kappa>\mu_0>\lambda\).
    \item \textup{Scalar-optimized floor.}
    If \(0<\lambda<\mu_0\), then
    \(\inf_{\kappa>\mu_0}J_{\rm end}(\kappa)=J_{\rm end}(\mu_0)\).
    The floor is strictly positive whenever the source assigns positive
    Newton-energy weight to two distinct eigenvalues.
\end{enumerate}
\end{proposition}

Below the fold, every stable endpoint has effective regularization
\(\kappa>\mu_0>\lambda\), so its responses \((h_i+\lambda)/(h_i+\kappa)\)
differ across distinct eigenvalues, and a common rescaling cannot make them
equal. Proposition~\ref{prop:threshold} therefore establishes a floor for every stable
fixed-shift endpoint, negative shifts included.
Appendix~\ref{app:negative-safety} gives the limit of the guarded fixed-shift
endpoints used in practice; positive mixtures also retain nonzero
mean-direction loss (Remark~\ref{rem:mixtures}).

\subsection{Finite time beats the endpoint floor}
\label{sec:spiked-mechanism}

Apart from a head of finitely many eigenvalues, let the spectrum of \(H_d\)
converge to a limit \(\tau_H\) as \(d/m\to\gamma>1\). We assume bounded norm,
nonzero eigenvalues bounded away from zero and limiting rank above \(m\)
(conditions (G1)--(G3) of Appendix~\ref{app:spiked-proof}).

Write
\(D_k(u)=\gamma\int\{h/(h+u)\}^k\,d\tau_H(h)\) for the limit of \(d_k(u)/m\),
so that the limiting fold solves \(D_2(\mu_0)=1\). Let the tail floor
\(a=\gamma\int h\,d\tau_H(h)\) be the limit of \(\operatorname{tr}(H_d)/m\),
and let \(a_-=\mu_0\{D_1(\mu_0)-1\}\) be the lower edge of
the limiting spectrum of \(SH_dS^\top\); the stable shifts are those above
\(-a_-\). Let \(\bar h\) be the largest tail eigenvalue. The fold
\(\mu_0\) measures the spread of the sketched tail around \(a\);
Appendix~\ref{app:general-setting} gives the variance bounds and flat-tail
formulas.

FT applies to each sketched Hessian the filter
\(h_{\alpha,t}(x)=\int_0^te^{-(x+\alpha)s}\,ds\) with shift \(\alpha=-\nu\)
(Section~\ref{sec:method}). For a head eigenvalue \(\theta\) with unit
eigenvector \(e_\theta\), define
\begin{equation}
    L_\theta(\nu,t)
    =
    \lim_{d\to\infty}
    \mathbb E\,
    e_\theta^\top
    S^\top h_{-\nu,t}(SH_dS^\top)Se_\theta,
    \qquad
    r_\theta(t)=(\theta+\lambda)L_\theta(\nu,t).
    \label{eq:spike-response}
\end{equation}
The source has Newton-energy weights \(w\) on the head, free of \(d\), and
\(R_{\infty,\mathrm{FT}}(\nu,t)\) is the loss \eqref{eq:mean-shape} of the
responses \(r_\theta(t)\). The next theorem says that when the sketched tail
is narrow relative to the head, the best stable endpoint keeps a
second-order directional error, while FT at a suitable signed level and
stopping time reduces it to fourth order, up to logarithms.

\begin{theorem}[Rate separation over a high-effective-rank tail]
\label{thm:rate-separation}
Assume (G1)--(G3) and \(0<\lambda\le\rho\mu_0\) with \(\rho<1\). Let the
source lie on head eigenvalues \(\theta\in[\theta_{\min},\theta_{\max}]\) that
are outliers of the sketched tail (\(\theta>\bar h\) and
\(m_\theta=\gamma\int h^2/(\theta-h)^2\,d\tau_H<1\)), with positive weight on
at least two distinct ones; put \(\zeta=\mu_0/\theta_{\min}\).
\begin{enumerate}[leftmargin=*,itemsep=1pt,topsep=2pt,label=(\roman*)]
    \item Every stable fixed-shift endpoint has limiting mean-direction loss at
    least
    \begin{equation}
        J_{\rm end}(\mu_0)\ge(1-\rho)^2\,\zeta^2\,V,
        \qquad
        V=\operatorname{Var}_w\{\theta_{\min}/(\theta+\mu_0)\}>0.
        \label{eq:rate-endpoint}
    \end{equation}
    \item The level \(\nu=a-\lambda\) exceeds \(a_-\)
    (Lemma~\ref{lem:tail-fold}), so it is available to finite time but to no
    stable endpoint. At this level, for every \(t>0\), the head-response error is
    bounded below by a displacement defect and above by an exposure term: with
    \(\varepsilon_\theta=\gamma\int h^2/(\theta-h)\,d\tau_H\),
    \begin{equation}
        -\bigl(m_\theta+\varepsilon_\theta/\theta+e^{-\theta t}\bigr)
        \le
        r_\theta(t)-1
        \le
        (\theta+\lambda)\,m_\theta\,t\,e^{(\nu-a_-)t}.
        \label{eq:rate-sandwich}
    \end{equation}
    \item If the tail eigenvalues are at most \(\mu_0\) and
    \(\zeta\le1/4\), then at \(t=2\log(1/\zeta)/\theta_{\min}\),
    \(\sup_\theta|r_\theta(t)-1|\le\delta_\zeta=O(\zeta^2\log(1/\zeta))\),
    with \(\delta_\zeta\) given explicitly in Appendix~\ref{app:spiked-proof},
    and, when \(\delta_\zeta<1\),
    \begin{equation}
        R_{\infty,\mathrm{FT}}(\nu,t)
        \le
        \frac{\delta_\zeta^2}{(1-\delta_\zeta)^2}
        =
        O\bigl(\zeta^4\log^2(1/\zeta)\bigr).
        \label{eq:rate-ft}
    \end{equation}
\end{enumerate}
Along any joint sequence with \(d,m,q\to\infty\) and \(d/m\to\gamma\), the
expected actual FT ray loss converges to \(R_{\infty,\mathrm{FT}}(\nu,t)\).
\end{theorem}

\paragraph{Why finite time helps.}
Sketching moves an outlying head eigenvalue from \(\theta\) to about
\(\theta+a\), almost the same displacement for every head eigenvalue. The
level \(\nu=a-\lambda\) that cancels it lies at least \(2\mu_0-\lambda\) past
the lower edge \(a_-\) of the sketched spectrum (Lemma~\ref{lem:tail-fold}).
There a shifted inverse has its pole inside the spectrum, so no stable
endpoint can use it. Finite stopping removes the
pole (Proposition~\ref{prop:removable}), so FT runs at exactly this level;
the head then evolves at the Newton scale \(\theta+\lambda\)
(Lemma~\ref{lem:atom}) while finite time keeps the tail's contribution small
and, under part (iii), the exposure at the edge bounded. The head responses
are then within \(O(\zeta^2\log(1/\zeta))\) of one, whereas the best stable endpoint
is off by a first-order amount that differs across distinct eigenvalues
carrying the source. The loss is quadratic in the response error, which
gives the fourth-order rate: the signed path removes the leading distortion
\citep{zhao2026negative}. For fixed relative head locations and weights,
\(V\) stays positive and the endpoint floor is \(\Omega(\zeta^2)\).

\paragraph{The explicit pair and the tuned method.}
The theorem's shift and stopping time certify what the finite-time family
can reach. The closed-form constants are
conservative: exact limiting responses already separate at moderate spectral
ratios (Appendix~\ref{app:general-tail}). The endpoint floor is at least \(11\)
times the loss of the explicit pair in all 90 grid cells with
\(\zeta\le0.15\) and \(\lambda\le0.3\mu_0\). With \(m=16\) fixed and \(d\)
from \(10^3\) to \(10^5\), the pair stays \(2.05\) to \(9.5\) times below the
best of 131 tested stable shifts (Appendix~\ref{app:fixed-m}). The separation also tolerates a
fraction of tail Newton energy that is small relative to \(\zeta^2\)
(Corollary~\ref{cor:tail-energy}).

\paragraph{Sources beyond the head.}
The floor of Proposition~\ref{prop:threshold} holds for every source on two or
more eigenvalues, head or tail, and FT goes below it whenever the limiting weights are not a point mass.
FT with shift \(\alpha\) and stopping time \(t\) has limiting mean responses
\(L_h(-\alpha,t)\) (Lemma~\ref{lem:spike-measure}), and its limiting loss is
\(\operatorname{Var}_w(r)/\mathbb E_w[r^2]\) with \(r(h)=(h+\lambda)L_h(-\alpha,t)\),
as in~\eqref{eq:mean-shape}.

\begin{proposition}[Finite time below the floor for any source]
\label{prop:any-source}
Assume (G1)--(G3) and \(0<\lambda<\mu_0\). Let the Newton-energy weights
converge weakly to a compactly supported law \(w\) on \([0,\infty)\) that is
not a point mass, and let \(h_{\min}\) be the smallest point of its support.
For \(t>0\), run FT with stopping time \(t\) and shift
\(\alpha_t=-a_--1/t\), which lies \(1/t\) past the lower edge of the limiting
sketched spectrum, and let \(J_{\rm FT}(t)\) be its limiting mean-direction
loss. Then, as \(t\to\infty\),
\[
    J_{\rm FT}(t)=J_{\rm end}(\mu_0)-c_w\,t^{-1/2}+o(t^{-1/2}),
    \qquad
    c_w\ge\varphi\,J_{\rm end}(\mu_0)>0,
\]
where
\[
    \varphi=\frac{8C\mu_0^2\psi^2}{(\mu_0-\lambda)(1+\psi)^2},
    \qquad
    \psi=\frac{h_{\min}+\lambda}{h_{\min}+\mu_0},
\]
and \(C>0\) depends only on the limiting sketched spectrum. Hence there is
\(t_0<\infty\) such that for every \(t\ge t_0\) FT has a smaller loss than
every stable endpoint, and
\(J_{\rm FT}(t)\le(1-\varphi\,t^{-1/2})\,J_{\rm end}(\mu_0)+o(t^{-1/2})\).
\end{proposition}

Here \(\psi\in[\lambda/\mu_0,1)\) is the endpoint response \((h+\lambda)/(h+\mu_0)\)
at the lowest eigenvalue that carries the gradient. In the scale-free time
\(\mu_0t\), \(\varphi\,t^{-1/2}\ge0.23\,\psi^2(\mu_0t)^{-1/2}\) for every spectrum
and every \(\lambda<\mu_0\), so to first order FT removes at least this fraction
of the floor. In the check of Appendix~\ref{app:beyond-head}, \(\varphi\approx0.30\)
against the exact \(c_w/J_{\rm end}(\mu_0)=0.34\) and \(0.36\), and FT is below
the floor at every tested \(t\ge100\), by at most \(2.1\%\) of the floor along this
pair. For sources on the lower part of the tail, a shift held fixed past the
edge keeps the gain as \(t\) grows (Proposition~\ref{prop:tail-band}). Pairs
past the edge can gain much more than the first-order term: on the tail-only
gradients of Appendix~\ref{app:power-law-head}, the best pair on an
analog of the experiment's grid, with exposure at most 12 (Section~\ref{sec:method}), has a mean-direction loss \(2.4\) to \(3.8\)
times below the floor (proofs and computations in
Appendix~\ref{app:beyond-head}).

\subsection{Workers reduce the remaining variance}
\label{sec:worker-theory}

Let \(T_i=A^{1/2}M_iA^{1/2}\),
\(v=A^{-1/2}g/\sqrt{g^\top A^{-1}g}\) and
\(\overline u_q=q^{-1}\sum_{i=1}^qT_iv\).

\begin{theorem}[Calibrated loss with independent workers]
\label{thm:calibrated-workers}
Let \(T_1,\ldots,T_q\succeq0\) be iid with
\(\mathbb E\|T_iv\|^2<\infty\). Define \(\mu=\mathbb E[T_iv]\neq0\),
\(\sigma^2=\mathbb E\|T_iv-\mu\|^2\), \(\omega=\sigma^2/\|\mu\|^2\),
\(R_q=\min_{c\ge0}\|v-c\overline u_q\|^2\) and
\(R_\infty=1-(v^\top\mu)^2/\|\mu\|^2\). Then
\begin{equation}
    \mathbb E R_q
    \le
    \frac{R_\infty+\omega/q}{1+\omega/q}
    \le
    R_\infty+\frac{\omega}{q},
    \qquad
    \left|\mathbb E R_q-R_\infty\right|
    \le
    \frac{6\omega}{q}.
    \label{eq:calibrated-workers}
\end{equation}
\end{theorem}

The filter sets \(R_\infty\) and averaging sets \(\omega/q\), so a filter
with the better mean direction can still lose at small \(q\) if its workers
are noisier. For fixed FT and endpoint policies with
\(\Delta=R_{\infty,\mathrm{end}}-R_{\infty,\mathrm{FT}}>0\), FT has the
smaller expected loss once
\(q>(\omega_{\mathrm{FT}}+6\omega_{\mathrm{end}})/\Delta\). At a total budget
of \(N=qm\) sketch columns, the FT bound reads
\(\mathbb E R_{N/m,\mathrm{FT}}(m)\le R_{\infty,\mathrm{FT}}(m)
+\omega_{\mathrm{FT}}(m)\,m/N\), with no requirement \(m>d_1(\lambda)\)
(Corollary~\ref{cor:calibrated-crossover} and
Proposition~\ref{prop:budget}).

On a quadratic objective the ray loss is the next relative objective gap,
so Corollary~\ref{cor:rate} gives the contraction
\(\mathbb E[\Gamma_{k+1}\mid x_k]\le
\{R_\infty(w^{(k)})+\omega(w^{(k)})/q\}\,\Gamma_k/\{1+\omega(w^{(k)})/q\}\).
The guarantee covers fixed rules and policies chosen independently of the
sketches they are applied to.

\paragraph{Selection with a retained reference.}
On a quadratic, selection on the current workers keeps the upper bound of
Theorem~\ref{thm:calibrated-workers} for a reference pair fixed before the
sketches are drawn whenever that
pair stays among the candidates scored by the exact calibrated model
(Proposition~\ref{prop:retained-reference}). Full retuning that keeps the
previous pair among the candidates meets this condition and needs the same
rounds as full retuning without it in all 42 paired runs
(Appendix~\ref{app:retained-run}).

\section{Finite-Time Hessian Sketching}
\label{sec:method}

One outer iteration works as follows, in the notation of
Section~\ref{sec:setup}. The server coordinates \(q\) workers; each can call
the same Hessian--vector product (HVP) oracle \(v\mapsto Hv\) but stores
only an \(m\)-row sketch.

\paragraph{Finite-time worker filter.}
Worker \(j\) draws \(S_j\in\mathbb{R}^{m\times d}\) with iid \(N(0,1/m)\)
entries and forms the sketched Hessian \(B_j=S_jHS_j^\top\) with \(m\)
HVPs. For a shift \(\alpha\in\mathbb{R}\) and a stopping time \(t>0\),
define
\begin{equation}
    h_{\alpha,t}(b)
    =
    \int_0^t e^{-(b+\alpha)s}\,ds
    =
    \begin{cases}
        \displaystyle
        \frac{1-e^{-(b+\alpha)t}}{b+\alpha},
        & b+\alpha\neq 0,\\[6pt]
        t,
        & b+\alpha=0.
    \end{cases}
    \label{eq:finite-time-filter}
\end{equation}
The worker runs the shifted gradient flow of its sketched quadratic up to
time \(t\) and returns the state mapped back to \(\mathbb{R}^d\):
\begin{equation}
    D_j(\alpha,t)
    =
    S_j^\top h_{\alpha,t}(B_j)S_jg
    =
    S_j^\top z_j(t),
    \qquad
    \dot z_j(s)
    =
    S_jg-(B_j+\alpha I)z_j(s),
    \quad
    z_j(0)=0.
    \label{eq:worker-direction}
\end{equation}
Proposition~\ref{prop:nsgd-reduction} identifies this trajectory with
negative-shifted gradient descent on an auxiliary regression problem.

A negative shift counteracts the shrinkage of the small sketch, and finite
stopping bounds the amplification. Since \(h_{\alpha,t}(b)>0\) for every
real \(b+\alpha\), the worker operator \(S_j^\top h_{\alpha,t}(B_j)S_j\) is
positive semidefinite even when \(B_j+\alpha I\) is indefinite. The exposure
\(E_j(\alpha,t)=t[-\lambda_{\min}(B_j)-\alpha]_+\) controls unstable
amplification (Proposition~\ref{prop:removable}):
\begin{equation}
    0
    \preceq
    S_j^\top h_{\alpha,t}(B_j)S_j
    \preceq
    t e^{E_j(\alpha,t)}S_j^\top S_j.
    \label{eq:exposure-bound}
\end{equation}
The experiments bound the search by a cap on \(E_j\) (\(12\) in the
sampled-covariance and corn studies) that fixes the grid's range and guards
reuse; the filter itself does not need it, because the calibrated step is
scale-invariant and the model score selects (Appendix~\ref{app:grid}).

\begin{table}[t]
    \centering
    \footnotesize
    \setlength{\tabcolsep}{3pt}
    \caption{\textbf{Methods compared.} The sketch baselines backtrack from
    step one and L-BFGS uses its native line search; our calibration \(c_Q\)
    may exceed one. The loss column refers to the head-source setting of
    Theorem~\ref{thm:rate-separation}. The FT rate is
    that of the theorem's explicit pair; the implemented method tunes its
    signed level and stopping time.}
    \label{tab:methods}
    \begin{tabular}{@{}>{\raggedright\arraybackslash}p{2.8cm}>{\raggedright\arraybackslash}p{4.3cm}>{\raggedright\arraybackslash}p{3.1cm}>{\raggedright\arraybackslash}p{2.6cm}@{}}
        \toprule
        Method & Direction & Mean-direction loss below the fold & Step \\
        \midrule
        RZP, limited \(m\)
            & resolvent \(S^\top(B+\hat\lambda I)^{-1}Sg\) with the shift
              \(\hat\lambda\in[5\lambda/12,\lambda]\) of
              \citet{romanov2025newton}
            & floor for the fixed fallback shift
            & from 1, shrink only \\
        Undebiased endpoint
            & resolvent, \(\alpha=\lambda\)
            & positive
            & from 1, shrink only \\
        L-BFGS
            & quasi-Newton, one worker, no HVPs
            & not applicable
            & own line search \\
        Tuned stable endpoint
            & resolvent, best of 65 positive and 65 admissible negative
              shifts
            & positive, at least \(J_{\rm end}(\mu_0)\) for each fixed shift
              (Prop.~\ref{prop:negative-endpoint-floor})
            & from \(c_Q\), then backtracking \\
        FT, no \(c_Q\)
            & finite-time filter, model value at unit scale
            & \(O(\zeta^4\log^2(1/\zeta))\)
            & from 1, shrink only \\
        FT
            & finite-time filter, calibrated model value
            & \(O(\zeta^4\log^2(1/\zeta))\)
            & from \(c_Q\), then backtracking \\
        \bottomrule
    \end{tabular}
\end{table}

\paragraph{Worker averaging and calibration.}
For each candidate \((\alpha,t)\), the server averages
\(\overline D(\alpha,t)=q^{-1}\sum_{j=1}^q D_j(\alpha,t)\). The filter sets
the shape of the direction, and the local quadratic model \(Q\) of
Section~\ref{sec:setup} fixes its scale: for a nonzero direction \(D\),
\begin{equation}
    c_Q(D)
    =
    \frac{[g^\top D]_+}{D^\top A D}
    =
    \frac{[g^\top D]_+}
         {D^\top(HD+\lambda D)}
    \label{eq:model-calibration}
\end{equation}
minimizes \(Q(cD)\) over \(c\geq0\) and attains the ray loss
\eqref{eq:ray-risk}. The server keeps the candidate with the smallest
calibrated model value and sets \(p=c_Q(\overline D)\overline D\). On a
quadratic objective the step \(x^+=x-p\) is optimal along the chosen ray,
and the next relative gap equals the realized ray loss; on other objectives
we apply Armijo backtracking to \(F(x-sp)\) from \(s=1\). The scalar \(c_Q\)
can exceed one, so we also report FT without it,
with the baselines' step rule of backtracking only from $c_Q = 1$.

\paragraph{Small-matrix implementation.}
Because \(m\ll d\), each worker diagonalizes
\(B_j=U_j\operatorname{diag}(b_{j,1},\ldots,b_{j,m})U_j^\top\) once and
caches \(L_j=S_j^\top U_j\) and \(\widetilde K_j=HS_j^\top U_j\). With
\(a_j=(h_{\alpha,t}(b_{j,i}))_{i\le m}\),
\begin{equation}
    D_j(\alpha,t)
    =
    L_j\operatorname{diag}(a_j)L_j^\top g,
    \qquad
    HD_j(\alpha,t)
    =
    \widetilde K_j\operatorname{diag}(a_j)L_j^\top g,
    \label{eq:small-matrix-direction}
\end{equation}
so extra candidates cost no further HVPs, and returning both \(D_j\) and
\(HD_j\) lets the server evaluate \eqref{eq:model-calibration} without
another HVP.

\paragraph{Parameter selection and cost.}
The shift and time are selected on the calibrated quadratic model, without
knowledge of \(\mu_0\), \(\theta_{\min}\) or the tail law. The explicit pair
of Theorem~\ref{thm:rate-separation} certifies what the family can reach;
joint tuning over an expanded grid of shifts and times is the
experimental method; quality-aware reuse, the low-overhead variant, keeps
the previous pair and searches again only when a nearby probe improves the
model score materially or the stored pair leaves the grid's exposure range
(Appendix~\ref{app:grid}). Every round draws fresh sketches. Theorem~\ref{thm:calibrated-workers} covers a stored
pair conditional on past sketches; selection on the current pool is
evaluated experimentally, except on quadratics with a retained
reference (Proposition~\ref{prop:retained-reference}). With \(C\) candidates, each worker spends \(m\)
HVPs, one \(O(m^3)\) factorization, \(O(Cmd)\) filter work and \(O(md)\)
storage, and sends \(m+2Cd\) numbers. Table~\ref{tab:methods} defines the
comparators; the full algorithms and resource accounting are in
Appendix~\ref{app:algorithm}.

\section{Experiments}
\label{sec:results}
\label{sec:experiments}

\begin{figure}[t]
    \centering
    \includegraphics[width=\linewidth,trim=0 6 0 1.5,clip]{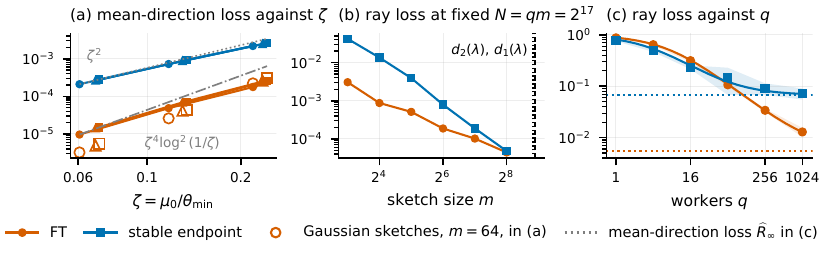}
    \caption{\textbf{Finite time corrects the mean response before
    averaging.}
    (a) Limiting floor of the stable endpoints and limiting FT loss at the
    explicit pair of Theorem~\ref{thm:rate-separation}, for flat, geometric
    and power-law tails (circles, squares, triangles) at
    \(\lambda=\mu_0/4\). Open markers are the same losses measured from the
    mean responses of Gaussian sketches with \(m=64\); grey lines are the
    guides \(\zeta^2\) and \(\zeta^4\log^2(1/\zeta)\).
    (b) Ray loss of FT and the stable endpoint at a fixed total
    budget \(N=qm\), for a source on the head; vertical lines mark
    \(d_2(\lambda)\) and \(d_1(\lambda)\).
    (c) Independently selected, frozen policies against the number of workers: markers
    are measured losses, curves the bound of
    Theorem~\ref{thm:calibrated-workers} at independently estimated
    moments, and dotted lines the mean-direction losses.}
    \label{fig:mechanism}
\end{figure}

All sketched methods use Gaussian sketches, the same HVP oracle, and fresh
sketches at every outer iteration. The target is a certified relative
objective gap of \(10^{-4}\); a run that does not reach it within the
study's budget counts as no hit (protocols in
Appendices~\ref{app:experiments}--\ref{app:sweep}).

\paragraph{Regime.}
The local sketch size is \(m=16\) unless stated otherwise, and the problems are weakly
regularized with a tail of high effective rank, so that this sketch lies
below the fold. Fixed-Hessian studies isolate the mechanism
(Section~\ref{sec:spiked-experiment}); sampled covariance models and real
ridge regressions on corn spectroscopy, CT slice location and
superconductivity test the optimization benefit
(Sections~\ref{sec:closed-loop} and~\ref{sec:real-data}). Nonlinear and
broad-source controls are in Appendix~\ref{app:next-stage}. The \(d=128\)
closed loops are controlled studies with paired seeds and certified gaps. 

\subsection{Response matching and worker averaging}
\label{sec:spiked-experiment}

Joint tuning matches the two limiting head responses exactly in a model
with two outlying spikes over a flat tail. This model satisfies
Theorem~\ref{thm:rate-separation}(i)--(ii); the tuned shift and stopping time
give zero FT mean-direction loss while every stable endpoint retains a
positive floor. The exposure stays below six, and stopping \(20\%\) early
or late still keeps the loss below the endpoint floor. The model and tuned
pair are given in Appendix~\ref{app:experiments}, with timing robustness in
Appendix~\ref{app:matching-robustness}.

The prediction holds at finite size. At fixed \(d/m=16\), FT's estimated
mean-direction loss falls to its noise level as \(d\) grows from \(256\) to \(8{,}192\),
while the stable endpoints stay above their floor
(Figure~\ref{fig:fixed-gamma}). Across flat,
geometric and power-law tails with aspect ratios from \(16\) to \(1024\) and
\(\lambda\le\mu_0/4\), the endpoint floor is \(9.9\) to \(405\) times the
limiting FT loss at the theorem's explicit pair
(Figure~\ref{fig:mechanism}a and Appendix~\ref{app:general-tail}).

Figure~\ref{fig:mechanism}c tests the finite-worker bound in the fixed-rule
setting of Theorem~\ref{thm:calibrated-workers}, unlike the same-pool closed
loops of Section~\ref{sec:closed-loop}. On a polynomial spectrum with
\(d=500\), \(\lambda=10^{-4}\) and \(m=16\), policies chosen on an
independent pilot are frozen and assessed on disjoint worker pools. FT has
the smaller estimated mean-direction loss but the noisier workers
(Appendix~\ref{app:ensemble-experiments}). Averaging turns its smaller mean
error into a gain: FT overtakes the endpoint between \(q=16\) and \(64\),
consistent with the independently estimated moment-curve crossing near \(q=49\). At a fixed total budget \(N=qm\), FT gains most for sketches below the fold,
and both methods improve as \(m\) grows (Figure~\ref{fig:mechanism}b); in
the well-regularized control the endpoint matches FT as the sketch
grows (Appendix~\ref{app:sweep}).

\subsection{Closed-loop optimization}
\label{sec:closed-loop}

\begin{figure}[t]
    \centering
    \includegraphics[width=\linewidth,trim=0 9 0 4.5,clip]{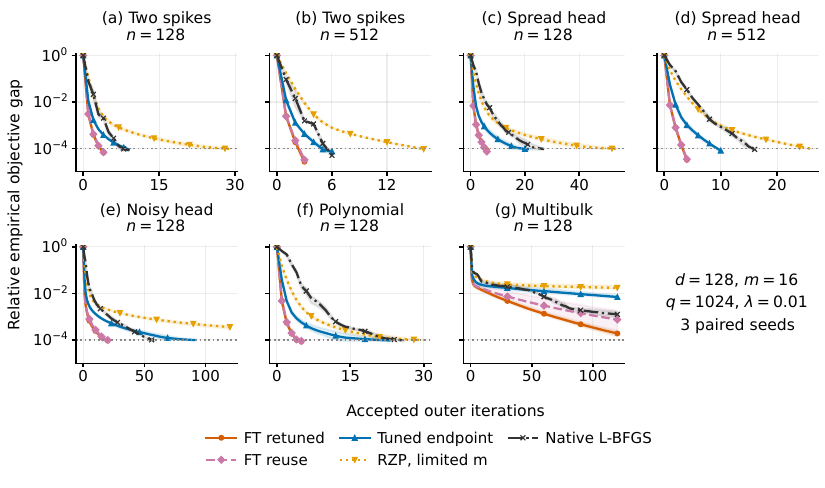}
    \caption{\textbf{FT reduces outer iterations on sampled covariance
    objectives.} All seven models, \(d=128\), \(m=16\), \(q=1024\),
    \(\lambda=0.01\). Lines are mean relative objective gaps over three
    paired seeds, shading their range; the dotted line marks \(10^{-4}\),
    and converged runs keep their final gap. Quality-aware reuse closely
    tracks full retuning. The horizontal axis counts accepted outer
    iterations.}
    \label{fig:sampled-covariance}
    \vspace{-0.2cm}
\end{figure}
Each model fixes a covariance \(\Sigma\) and a signal \(\beta\) mainly on the
population head, then samples \(X=Z\Sigma^{1/2}\) and
\(y=X\beta+\varepsilon\). Every method minimizes the same ridge objective
\(F(x)=\|Xx-y\|^2/(2n)+\lambda\|x\|^2/2\) from \(x_0=0\). Sampling couples
head and tail, so the empirical gradient is not confined to the population
head. We use \(d=128\), \(n\in\{128,512\}\), two-spike, spread-head and
polynomial covariances, a noisy-response case and a multibulk control, all
below the fold at \(m=16\) (Appendix~\ref{app:sampled-covariance}).

At \(q=1024\), FT achieves a \(1.8\)- to \(4.3\)-fold reduction in
iterations relative to the tuned stable endpoint on the six non-multibulk
models, and takes \(50\%\) to \(82\%\) fewer iterations than native L-BFGS
(Figure~\ref{fig:sampled-covariance}, Table~\ref{tab:closed-loop}). The gain
holds under quality-aware reuse, and FT without \(c_Q\) beats L-BFGS in all
18 paired runs, so it comes from the filter rather than the calibration. At
\(q=256\), retuning and reuse again win all 18 comparisons with L-BFGS
(Table~\ref{tab:sampled-q256}). No method reaches the target on the
multibulk control within 120 iterations.

\paragraph{Cumulative cost.}
To reach \(10^{-4}\) at \(q=1024\), FT needs fewer rounds, round trips and
HVPs than the tuned stable endpoint: the pooled means are \(3.3\) to \(4.1\)
times smaller on the six sampled models and \(1.3\) to \(1.4\) times smaller in the power-law sweep
(Appendices~\ref{app:power-law-head} and~\ref{app:cumulative-cost}). Choosing
\((\alpha,t)\) adds communication but no HVPs, and in bytes the picture is
mixed. As implemented, FT's 300-candidate search sends more than the endpoint's in the power-law
sweep (\(608\) against \(364\) GiB) and less on the sampled models (\(3.88\)
against \(5.87\) GiB); with reuse it sends more in both. Round trips and HVPs
set the cost when latency, synchronization or HVPs dominate a round; the search
payload limits FT at large \(d\) on bandwidth-limited networks
(Appendix~\ref{app:complexity}).

\subsection{Real-data regression}
\label{sec:corn}
\label{sec:real-data}

On corn spectroscopy, FT takes fewer outer iterations
on all four outcomes (Table~\ref{tab:realdata-main}). The common
\(\lambda=10^{-8}\) was fixed by a validation screen before any optimizer
was run. At \(m=16\) and \(q=256\), plain FT and quality-aware reuse both
beat the tuned endpoint and native L-BFGS. Across
\(q\in\{64,256,1024\}\), all \(108\) FT runs reach \(10^{-4}\).
 On CT slice regression, retuned FT and reuse take \(36.7\) and \(37.7\)
iterations, against \(60.7\) for L-BFGS. Superconductivity is harder: each
FT variant reaches the target on one of three splits, and no endpoint and no
L-BFGS run reaches it within 120 iterations. Data, selection and tuning
protocols are in Appendices~\ref{app:corn} and~\ref{app:uci-data}.

\begin{table}[tb]
    \centering
    \footnotesize
    \setlength{\tabcolsep}{2pt}
    \caption{\textbf{FT reduces outer iterations on corn and CT slice.}
    Iterations to relative gap \(10^{-4}\) at \(m=16\), \(q=256\): mean
    [range] over three paired runs, which are three sketch seeds on one
    split for corn and three grouped data splits for CT slice and
    superconductivity. Corn L-BFGS is deterministic and ran with an extended
    budget. A fraction marks partial success, \(>120\) no hit within 120
    iterations, and a dash a method not run. Bold marks the fewest
    iterations in each column. Counts are outer iterations.}
    \label{tab:corn-main}
    \label{tab:realdata-main}
    \begin{tabular}{@{}lrrrrrr@{}}
\toprule
 & \multicolumn{4}{c}{Corn spectroscopy} & \multicolumn{2}{c}{UCI regression} \\
\cmidrule(lr){2-5}\cmidrule(lr){6-7}
Method & Moisture & Oil & Protein & Starch & CT slice & Supercond. \\
\midrule
\textbf{FT, retuned} & \textbf{4.7 [4--5]} & 43.7 [40--47] & 38.3 [36--40] & 37.3 [35--40] & \textbf{36.7 [34--39]} & 1/3 hit \\
\textbf{FT, quality reuse} & 7.3 [6--9] & 70.7 [68--73] & 60.7 [57--63] & 56.7 [54--61] & 37.7 [35--40] & 1/3 hit \\
\textbf{FT, no $c_Q$} & 5.3 [5--6] & \textbf{36.3 [35--38]} & \textbf{32.3 [31--34]} & \textbf{30.0 [29--31]} & 37.0 [35--38] & 1/3 hit \\
\midrule
Tuned endpoint & 12.3 [10--15] & 1/3 hit & 93.7 [82--100] & 97.0 [86--117] & 1/3 hit & $>120$ \\
Endpoint reuse & 15.0 [12--20] & $>120$ & $>120$ & $>120$ & \textemdash & \textemdash \\
RZP, limited $m$ & 27.7 [27--28] & $>120$ & $>120$ & $>120$ & $>120$ & $>120$ \\
Undebiased endpoint & \textemdash & \textemdash & \textemdash & \textemdash & $>120$ & $>120$ \\
Native L-BFGS & 1,125 & 5,657 & 5,055 & 5,018 & 60.7 [56--65] & $>120$ \\
\bottomrule
\end{tabular}

\end{table}

\section{Conclusion}
\label{sec:conclusion}
\label{sec:limitations}

Below the fold, the shift that cancels sketch bias lies past the stability
edge of every shifted inverse. No stable endpoint then gives the mean Newton
direction for any number of workers, but a negatively shifted flow stopped
at finite time crosses that edge. Over a tail of high effective rank and
under conditions on its spread, the flow turns the endpoint floor of order
\(\zeta^2\) into a loss of \(O(\zeta^4\log^2(1/\zeta))\). Averaging then
reduces the remaining variance at rate \(1/q\). For any gradient on two or more eigenvalues in the limit,
including one on the tail alone, some finite-time pair beats every stable
endpoint in mean direction. On quadratics, the finite-worker bound also
covers selection on the current workers when a reference pair stays among
the candidates. In closed loops on
sampled covariance models and real data sets, FT needs fewer outer
iterations than every stable shift, also with parameter reuse and without the
outer calibration. It also needs fewer outer iterations in runs where the
gradient starts on the tail alone, and fewer round trips and HVPs to reach the
same accuracy, which saves time when synchronization, latency or HVPs dominate
a round, as with many workers or expensive HVPs. Its
parameter search can send more bytes than the endpoint's,
which limits FT at large \(d\) on bandwidth-limited networks. It helps most
with small local sketches, a gradient spread
over several large eigenvalues, and many workers.

\section*{Reproducibility Statement}
The code, the frozen experiment protocols, the saved result summaries and
the table and figure generators are available at
\url{https://github.com/pengzhaostat/finite-time-hessian-sketching}. Its
README explains how to regenerate every table and figure of the paper and how
to rerun each experiment from its protocol.
Appendix~\ref{app:reproducibility} lists data sources, preprocessing,
and objective and stopping conventions. Complete proofs
are in Appendices~\ref{app:structural} and~\ref{app:spiked-proof}, with the
standing assumptions collected in Appendix~\ref{app:assumptions} and
restated in each theorem.

\section*{AI Use Statement}
The research idea, the research questions and the approach are the authors'.
AI assistants (GPT and Claude) helped develop and refine intermediate claims
and proof arguments, drafted Propositions~\ref{prop:any-source},
\ref{prop:retained-reference} and~\ref{prop:tail-band} and their proofs,
checked proofs and notation, implemented and ran the experiment code,
generated tables and figures from saved results, and edited the text. The
authors verified the proofs, checked the code against exact reference
implementations and replay audits, and take full responsibility for the
content.

\section*{Acknowledgments}
Peng Zhao's work was partially supported by a research gift from Microsoft
Research.

\bibliographystyle{iclr2027_conference}
\bibliography{references}

\begin{thebibliography}{58}
\providecommand{\natexlab}[1]{#1}
\providecommand{\url}[1]{\texttt{#1}}
\expandafter\ifx\csname urlstyle\endcsname\relax
  \providecommand{\doi}[1]{doi: #1}\else
  \providecommand{\doi}{doi: \begingroup \urlstyle{rm}\Url}\fi

\bibitem[Agarwal et~al.(2017)Agarwal, Bullins, and Hazan]{agarwal2017second}
Naman Agarwal, Brian Bullins, and Elad Hazan.
\newblock Second-order stochastic optimization for machine learning in linear
  time.
\newblock \emph{Journal of Machine Learning Research}, 18\penalty0
  (116):\penalty0 1--40, 2017.
\newblock URL \url{https://jmlr.org/papers/v18/16-491.html}.

\bibitem[Ali et~al.(2019)Ali, Kolter, and Tibshirani]{ali2019continuous}
Alnur Ali, J.~Zico Kolter, and Ryan~J. Tibshirani.
\newblock A continuous-time view of early stopping for least squares
  regression.
\newblock In \emph{Proceedings of the 22nd International Conference on
  Artificial Intelligence and Statistics}, volume~89 of \emph{Proceedings of
  Machine Learning Research}, pp.\  1370--1378. PMLR, 2019.
\newblock URL \url{https://proceedings.mlr.press/v89/ali19a.html}.

\bibitem[Bai \& Silverstein(2010)Bai and Silverstein]{bai2010spectral}
Zhidong Bai and Jack~W. Silverstein.
\newblock \emph{Spectral Analysis of Large Dimensional Random Matrices}.
\newblock Springer Series in Statistics. Springer, 2nd edition, 2010.
\newblock \doi{10.1007/978-1-4419-0661-8}.

\bibitem[Baik et~al.(2005)Baik, Ben~Arous, and P{\'e}ch{\'e}]{baik2005phase}
Jinho Baik, G{\'e}rard Ben~Arous, and Sandrine P{\'e}ch{\'e}.
\newblock Phase transition of the largest eigenvalue for nonnull complex sample
  covariance matrices.
\newblock \emph{The Annals of Probability}, 33\penalty0 (5):\penalty0
  1643--1697, 2005.
\newblock \doi{10.1214/009117905000000233}.

\bibitem[Bartan \& Pilanci(2023)Bartan and Pilanci]{bartan2023distributed}
Burak Bartan and Mert Pilanci.
\newblock Distributed sketching for randomized optimization: Exact
  characterization, concentration, and lower bounds.
\newblock \emph{IEEE Transactions on Information Theory}, 69\penalty0
  (6):\penalty0 3850--3879, 2023.
\newblock \doi{10.1109/TIT.2023.3247559}.

\bibitem[Berahas et~al.(2020)Berahas, Bollapragada, and
  Nocedal]{berahas2020investigation}
Albert~S. Berahas, Raghu Bollapragada, and Jorge Nocedal.
\newblock An investigation of {N}ewton-sketch and subsampled {N}ewton methods.
\newblock \emph{Optimization Methods and Software}, 35\penalty0 (4):\penalty0
  661--680, 2020.
\newblock \doi{10.1080/10556788.2020.1725751}.

\bibitem[Bollapragada et~al.(2019)Bollapragada, Byrd, and
  Nocedal]{bollapragada2019exact}
Raghu Bollapragada, Richard~H. Byrd, and Jorge Nocedal.
\newblock Exact and inexact subsampled {N}ewton methods for optimization.
\newblock \emph{IMA Journal of Numerical Analysis}, 39\penalty0 (2):\penalty0
  545--578, 2019.
\newblock \doi{10.1093/imanum/dry009}.

\bibitem[Crane \& Roosta(2019)Crane and Roosta]{crane2019dingo}
Rixon Crane and Fred Roosta.
\newblock {DINGO}: Distributed {N}ewton-type method for gradient-norm
  optimization.
\newblock In \emph{Advances in Neural Information Processing Systems},
  volume~32, 2019.

\bibitem[Dembo et~al.(1982)Dembo, Eisenstat, and Steihaug]{dembo1982inexact}
Ron~S. Dembo, Stanley~C. Eisenstat, and Trond Steihaug.
\newblock Inexact {N}ewton methods.
\newblock \emph{SIAM Journal on Numerical Analysis}, 19\penalty0 (2):\penalty0
  400--408, 1982.
\newblock \doi{10.1137/0719025}.

\bibitem[Derezi{\'n}ski \& Mahoney(2019)Derezi{\'n}ski and
  Mahoney]{derezinski2019distributed}
Micha{\l} Derezi{\'n}ski and Michael~W. Mahoney.
\newblock Distributed estimation of the inverse {H}essian by determinantal
  averaging.
\newblock In \emph{Advances in Neural Information Processing Systems},
  volume~32, 2019.

\bibitem[Derezi{\'n}ski et~al.(2020)Derezi{\'n}ski, Bartan, Pilanci, and
  Mahoney]{derezinski2020debiasing}
Micha{\l} Derezi{\'n}ski, Burak Bartan, Mert Pilanci, and Michael~W. Mahoney.
\newblock Debiasing distributed second order optimization with surrogate
  sketching and scaled regularization.
\newblock In \emph{Advances in Neural Information Processing Systems},
  volume~33, 2020.

\bibitem[Derezi{\'n}ski et~al.(2021)Derezi{\'n}ski, Liao, Dobriban, and
  Mahoney]{derezinski2021sparse}
Micha{\l} Derezi{\'n}ski, Zhenyu Liao, Edgar Dobriban, and Michael~W. Mahoney.
\newblock Sparse sketches with small inversion bias.
\newblock In \emph{Proceedings of the 34th Conference on Learning Theory},
  volume 134 of \emph{Proceedings of Machine Learning Research}. PMLR, 2021.

\bibitem[Dobriban \& Sheng(2020)Dobriban and Sheng]{dobriban2020wonder}
Edgar Dobriban and Yue Sheng.
\newblock {WONDER}: Weighted one-shot distributed ridge regression in high
  dimensions.
\newblock \emph{Journal of Machine Learning Research}, 21\penalty0
  (66):\penalty0 1--52, 2020.
\newblock URL \url{https://jmlr.org/papers/v21/19-277.html}.

\bibitem[Dobriban \& Sheng(2021)Dobriban and Sheng]{dobriban2021distributed}
Edgar Dobriban and Yue Sheng.
\newblock Distributed linear regression by averaging.
\newblock \emph{The Annals of Statistics}, 49\penalty0 (2):\penalty0 918--943,
  2021.
\newblock \doi{10.1214/20-AOS1984}.

\bibitem[Dobriban \& Wager(2018)Dobriban and Wager]{dobriban2018high}
Edgar Dobriban and Stefan Wager.
\newblock High-dimensional asymptotics of prediction: Ridge regression and
  classification.
\newblock \emph{The Annals of Statistics}, 46\penalty0 (1):\penalty0 247--279,
  2018.
\newblock \doi{10.1214/17-AOS1549}.

\bibitem[Du et~al.(2023)Du, Patil, and Kuchibhotla]{du2023subsample}
Jin-Hong Du, Pratik Patil, and Arun~K. Kuchibhotla.
\newblock Subsample ridge ensembles: Equivalences and generalized
  cross-validation.
\newblock In \emph{Proceedings of the 40th International Conference on Machine
  Learning}, volume 202 of \emph{Proceedings of Machine Learning Research},
  pp.\  8585--8631. PMLR, 2023.
\newblock URL \url{https://proceedings.mlr.press/v202/du23d.html}.

\bibitem[{Eigenvector Research}(n.d.)]{eigenvectorCorn}
{Eigenvector Research}.
\newblock {NIR} of corn samples for standardization benchmarking.
\newblock Public spectroscopy dataset, n.d.
\newblock URL \url{https://www.eigenvector.com/data/Corn/}.
\newblock Accessed September 21, 2026.

\bibitem[Emrich et~al.(2010)Emrich, Graf, Kriegel, Schubert, Thoma, and
  Cavallaro]{emrich2010ct}
Tobias Emrich, Franz Graf, Hans-Peter Kriegel, Matthias Schubert, Markus Thoma,
  and Alexander Cavallaro.
\newblock {CT} slice localization via instance-based regression.
\newblock In \emph{Medical Imaging 2010: Image Processing}, volume 7623 of
  \emph{Proceedings of SPIE}, pp.\  762320, 2010.
\newblock \doi{10.1117/12.841877}.

\bibitem[Erdogdu \& Montanari(2015)Erdogdu and
  Montanari]{erdogdu2015convergence}
Murat~A. Erdogdu and Andrea Montanari.
\newblock Convergence rates of sub-sampled {N}ewton methods.
\newblock In \emph{Advances in Neural Information Processing Systems},
  volume~28, 2015.

\bibitem[Garg et~al.(2024)Garg, Tan, and Derezi{\'n}ski]{garg2024distributed}
Sachin Garg, Kevin Tan, and Micha{\l} Derezi{\'n}ski.
\newblock Distributed least squares in small space via sketching and bias
  reduction.
\newblock In \emph{Advances in Neural Information Processing Systems},
  volume~37, 2024.
\newblock URL
  \url{https://proceedings.neurips.cc/paper_files/paper/2024/hash/86c283920335ed1fec3edee227e05fbf-Abstract-Conference.html}.

\bibitem[Gower et~al.(2019)Gower, Kovalev, Lieder, and
  Richt{\'a}rik]{gower2019rsn}
Robert~M. Gower, Dmitry Kovalev, Felix Lieder, and Peter Richt{\'a}rik.
\newblock {RSN}: Randomized subspace {N}ewton.
\newblock In \emph{Advances in Neural Information Processing Systems},
  volume~32, 2019.

\bibitem[Graf et~al.(2011)Graf, Kriegel, Schubert, Poelsterl, and
  Cavallaro]{graf2011ctslice}
Franz Graf, Hans-Peter Kriegel, Matthias Schubert, Sebastian Poelsterl, and
  Alexander Cavallaro.
\newblock Relative location of {CT} slices on axial axis.
\newblock UCI Machine Learning Repository, 2011.
\newblock URL \url{https://doi.org/10.24432/C5CP6G}.
\newblock Dataset.

\bibitem[Gupta et~al.(2024)Gupta, Jindal, Kashyap, Jeevan, and
  Sethi]{gupta2024flens}
Sunny Gupta, Mohit Jindal, Pankhi Kashyap, Pranav Jeevan, and Amit Sethi.
\newblock {FLeNS}: Federated learning with enhanced {N}esterov-{N}ewton sketch.
\newblock In \emph{2024 IEEE International Conference on Big Data (BigData)},
  pp.\  7774--7783, 2024.
\newblock \doi{10.1109/bigdata62323.2024.10825820}.

\bibitem[Hamidieh(2018{\natexlab{a}})]{hamidieh2018critical}
Kam Hamidieh.
\newblock A data-driven statistical model for predicting the critical
  temperature of a superconductor.
\newblock \emph{Computational Materials Science}, 154:\penalty0 346--354,
  2018{\natexlab{a}}.
\newblock \doi{10.1016/j.commatsci.2018.07.052}.

\bibitem[Hamidieh(2018{\natexlab{b}})]{hamidieh2018superconductivitydata}
Kam Hamidieh.
\newblock Superconductivty data.
\newblock UCI Machine Learning Repository, 2018{\natexlab{b}}.
\newblock URL \url{https://doi.org/10.24432/C53P47}.
\newblock Dataset; repository title preserves the original spelling.

\bibitem[Hastie et~al.(2022)Hastie, Montanari, Rosset, and
  Tibshirani]{hastie2022surprises}
Trevor Hastie, Andrea Montanari, Saharon Rosset, and Ryan~J. Tibshirani.
\newblock Surprises in high-dimensional ridgeless least squares interpolation.
\newblock \emph{The Annals of Statistics}, 50\penalty0 (2):\penalty0 949--986,
  2022.
\newblock \doi{10.1214/21-AOS2133}.

\bibitem[Islamov et~al.(2021)Islamov, Qian, and
  Richt{\'a}rik]{islamov2021distributed}
Rustem Islamov, Xun Qian, and Peter Richt{\'a}rik.
\newblock Distributed second order methods with fast rates and compressed
  communication.
\newblock In \emph{Proceedings of the 38th International Conference on Machine
  Learning}, volume 139 of \emph{Proceedings of Machine Learning Research}.
  PMLR, 2021.

\bibitem[Johnstone(2001)]{johnstone2001distribution}
Iain~M. Johnstone.
\newblock On the distribution of the largest eigenvalue in principal components
  analysis.
\newblock \emph{The Annals of Statistics}, 29\penalty0 (2):\penalty0 295--327,
  2001.
\newblock \doi{10.1214/aos/1009210544}.

\bibitem[Knowles \& Yin(2017)Knowles and Yin]{knowles2017anisotropic}
Antti Knowles and Jun Yin.
\newblock Anisotropic local laws for random matrices.
\newblock \emph{Probability Theory and Related Fields}, 169\penalty0
  (1--2):\penalty0 257--352, 2017.
\newblock \doi{10.1007/s00440-016-0730-4}.

\bibitem[Kobak et~al.(2020)Kobak, Lomond, and Sanchez]{kobak2020optimal}
Dmitry Kobak, Jonathan Lomond, and Benoit Sanchez.
\newblock The optimal ridge penalty for real-world high-dimensional data can be
  zero or negative due to the implicit ridge regularization.
\newblock \emph{Journal of Machine Learning Research}, 21\penalty0
  (169):\penalty0 1--16, 2020.
\newblock URL \url{https://jmlr.org/papers/v21/19-844.html}.

\bibitem[Lacotte \& Pilanci(2020)Lacotte and Pilanci]{lacotte2020effective}
Jonathan Lacotte and Mert Pilanci.
\newblock Effective dimension adaptive sketching methods for faster regularized
  least-squares optimization.
\newblock In \emph{Advances in Neural Information Processing Systems},
  volume~33, 2020.
\newblock URL
  \url{https://proceedings.neurips.cc/paper/2020/hash/e105b88b3e1ac23ec811a708cd7edebf-Abstract.html}.

\bibitem[Lacotte \& Pilanci(2022)Lacotte and Pilanci]{lacotte2022adaptive}
Jonathan Lacotte and Mert Pilanci.
\newblock Adaptive and oblivious randomized subspace methods for
  high-dimensional optimization: Sharp analysis and lower bounds.
\newblock \emph{IEEE Transactions on Information Theory}, 68\penalty0
  (5):\penalty0 3281--3303, 2022.

\bibitem[Ledoit \& P{\'e}ch{\'e}(2011)Ledoit and
  P{\'e}ch{\'e}]{ledoit2011eigenvectors}
Olivier Ledoit and Sandrine P{\'e}ch{\'e}.
\newblock Eigenvectors of some large sample covariance matrix ensembles.
\newblock \emph{Probability Theory and Related Fields}, 151\penalty0
  (1--2):\penalty0 233--264, 2011.
\newblock \doi{10.1007/s00440-010-0298-3}.

\bibitem[LeJeune et~al.(2020)LeJeune, Javadi, and
  Baraniuk]{lejeune2020implicit}
Daniel LeJeune, Hamid Javadi, and Richard~G. Baraniuk.
\newblock The implicit regularization of ordinary least squares ensembles.
\newblock In \emph{Proceedings of the 23rd International Conference on
  Artificial Intelligence and Statistics}, volume 108 of \emph{Proceedings of
  Machine Learning Research}. PMLR, 2020.
\newblock URL \url{https://proceedings.mlr.press/v108/lejeune20b.html}.

\bibitem[LeJeune et~al.(2024)LeJeune, Patil, Javadi, Baraniuk, and
  Tibshirani]{lejeune2024asymptotics}
Daniel LeJeune, Pratik Patil, Hamid Javadi, Richard~G. Baraniuk, and Ryan~J.
  Tibshirani.
\newblock Asymptotics of the sketched pseudoinverse.
\newblock \emph{SIAM Journal on Mathematics of Data Science}, 6\penalty0
  (1):\penalty0 199--225, 2024.
\newblock \doi{10.1137/22M1530264}.

\bibitem[Li et~al.(2024)Li, Liu, and Wang]{li2024fedns}
Jian Li, Yong Liu, and Weiping Wang.
\newblock {FedNS}: A fast sketching {N}ewton-type algorithm for federated
  learning.
\newblock In \emph{Proceedings of the AAAI Conference on Artificial
  Intelligence}, volume~38, pp.\  13509--13517, 2024.
\newblock \doi{10.1609/aaai.v38i12.29254}.

\bibitem[Liu \& Nocedal(1989)Liu and Nocedal]{liu1989lbfgs}
Dong~C. Liu and Jorge Nocedal.
\newblock On the limited memory {BFGS} method for large scale optimization.
\newblock \emph{Mathematical Programming}, 45\penalty0 (1--3):\penalty0
  503--528, 1989.
\newblock \doi{10.1007/BF01589116}.

\bibitem[Marchenko \& Pastur(1967)Marchenko and
  Pastur]{marchenko1967distribution}
Vladimir~A. Marchenko and Leonid~A. Pastur.
\newblock Distribution of eigenvalues for some sets of random matrices.
\newblock \emph{Mathematics of the {USSR}-Sbornik}, 1\penalty0 (4):\penalty0
  457--483, 1967.
\newblock \doi{10.1070/SM1967v001n04ABEH001994}.

\bibitem[Martens(2010)]{martens2010deep}
James Martens.
\newblock Deep learning via {H}essian-free optimization.
\newblock In \emph{Proceedings of the 27th International Conference on Machine
  Learning}, pp.\  735--742, 2010.

\bibitem[Na et~al.(2023)Na, Derezi{\'n}ski, and Mahoney]{na2023hessian}
Sen Na, Micha{\l} Derezi{\'n}ski, and Michael~W. Mahoney.
\newblock Hessian averaging in stochastic {N}ewton methods achieves superlinear
  convergence.
\newblock \emph{Mathematical Programming}, 201\penalty0 (1--2):\penalty0
  473--520, 2023.
\newblock \doi{10.1007/s10107-022-01913-5}.

\bibitem[Niu et~al.(2025)Niu, Liao, Ling, and Mahoney]{niu2025bias}
Chengmei Niu, Zhenyu Liao, Zenan Ling, and Michael~W. Mahoney.
\newblock Fundamental bias in inverting random sampling matrices with
  application to sub-sampled {N}ewton.
\newblock In \emph{Proceedings of the 42nd International Conference on Machine
  Learning}, volume 267 of \emph{Proceedings of Machine Learning Research},
  pp.\  46649--46692. PMLR, 2025.
\newblock URL \url{https://proceedings.mlr.press/v267/niu25c.html}.

\bibitem[Patil \& Du(2023)Patil and Du]{patil2023generalized}
Pratik Patil and Jin-Hong Du.
\newblock Generalized equivalences between subsampling and ridge
  regularization.
\newblock In \emph{Advances in Neural Information Processing Systems},
  volume~36, pp.\  78926--78963, 2023.
\newblock URL
  \url{https://proceedings.neurips.cc/paper_files/paper/2023/hash/f976982cd1c1b9e076c096787ef6652e-Abstract-Conference.html}.

\bibitem[Patil \& LeJeune(2024)Patil and LeJeune]{patil2024asymptotically}
Pratik Patil and Daniel LeJeune.
\newblock Asymptotically free sketched ridge ensembles: Risks,
  cross-validation, and tuning.
\newblock In \emph{International Conference on Learning Representations}, 2024.
\newblock URL \url{https://iclr.cc/virtual/2024/poster/18074}.

\bibitem[Pilanci \& Wainwright(2016)Pilanci and
  Wainwright]{pilanci2016iterative}
Mert Pilanci and Martin~J. Wainwright.
\newblock Iterative {H}essian sketch: Fast and accurate solution approximation
  for constrained least-squares.
\newblock \emph{Journal of Machine Learning Research}, 17\penalty0
  (53):\penalty0 1--38, 2016.
\newblock URL \url{https://jmlr.org/papers/v17/14-460.html}.

\bibitem[Pilanci \& Wainwright(2017)Pilanci and Wainwright]{pilanci2017newton}
Mert Pilanci and Martin~J. Wainwright.
\newblock Newton sketch: A near linear-time optimization algorithm with
  linear-quadratic convergence.
\newblock \emph{SIAM Journal on Optimization}, 27\penalty0 (1):\penalty0
  205--245, 2017.
\newblock \doi{10.1137/15M1021106}.

\bibitem[Reddi et~al.(2016)Reddi, Kone{\v{c}}n{\'y}, Richt{\'a}rik, P{\'o}czos,
  and Smola]{reddi2016aide}
Sashank~J. Reddi, Jakub Kone{\v{c}}n{\'y}, Peter Richt{\'a}rik, Barnab{\'a}s
  P{\'o}czos, and Alexander~J. Smola.
\newblock {AIDE}: Fast and communication efficient distributed optimization.
\newblock \emph{arXiv preprint arXiv:1608.06879}, 2016.
\newblock \doi{10.48550/arXiv.1608.06879}.
\newblock URL \url{https://arxiv.org/abs/1608.06879}.

\bibitem[Romanov et~al.(2025)Romanov, Zhang, and Pilanci]{romanov2025newton}
Elad Romanov, Fangzhao Zhang, and Mert Pilanci.
\newblock Newton meets {Marchenko--Pastur}: Massively parallel second-order
  optimization with {H}essian sketching and debiasing.
\newblock In \emph{International Conference on Learning Representations}, 2025.
\newblock URL
  \url{https://proceedings.iclr.cc/paper_files/paper/2025/hash/ed9dcde1eb9c597f68c1d375bbecf3fc-Abstract-Conference.html}.

\bibitem[Roosta-Khorasani \& Mahoney(2019)Roosta-Khorasani and
  Mahoney]{roosta2019subsampled}
Farbod Roosta-Khorasani and Michael~W. Mahoney.
\newblock Sub-sampled {N}ewton methods.
\newblock \emph{Mathematical Programming}, 174\penalty0 (1--2):\penalty0
  293--326, 2019.
\newblock \doi{10.1007/s10107-018-1346-5}.

\bibitem[Shamir et~al.(2014)Shamir, Srebro, and Zhang]{shamir2014dane}
Ohad Shamir, Nati Srebro, and Tong Zhang.
\newblock Communication-efficient distributed optimization using an approximate
  {N}ewton-type method.
\newblock In \emph{Proceedings of the 31st International Conference on Machine
  Learning}, volume~32 of \emph{Proceedings of Machine Learning Research}, pp.\
   1000--1008. PMLR, 2014.
\newblock URL \url{https://proceedings.mlr.press/v32/shamir14.html}.

\bibitem[Silverstein(1995)]{silverstein1995strong}
Jack~W. Silverstein.
\newblock Strong convergence of the empirical distribution of eigenvalues of
  large dimensional random matrices.
\newblock \emph{Journal of Multivariate Analysis}, 55\penalty0 (2):\penalty0
  331--339, 1995.
\newblock \doi{10.1006/jmva.1995.1083}.

\bibitem[Silverstein \& Choi(1995)Silverstein and
  Choi]{silverstein1995analysis}
Jack~W. Silverstein and Sang-Il Choi.
\newblock Analysis of the limiting spectral distribution of large dimensional
  random matrices.
\newblock \emph{Journal of Multivariate Analysis}, 54\penalty0 (2):\penalty0
  295--309, 1995.
\newblock \doi{10.1006/jmva.1995.1058}.

\bibitem[Tsigler \& Bartlett(2023)Tsigler and Bartlett]{tsigler2023benign}
Alexander Tsigler and Peter~L. Bartlett.
\newblock Benign overfitting in ridge regression.
\newblock \emph{Journal of Machine Learning Research}, 24\penalty0
  (123):\penalty0 1--76, 2023.
\newblock URL \url{https://jmlr.org/papers/v24/22-1398.html}.

\bibitem[Wang et~al.(2018)Wang, Roosta, Xu, and Mahoney]{wang2018giant}
Shusen Wang, Fred Roosta, Peng Xu, and Michael~W. Mahoney.
\newblock {GIANT}: Globally improved approximate {N}ewton method for
  distributed optimization.
\newblock In \emph{Advances in Neural Information Processing Systems},
  volume~31, 2018.

\bibitem[Wu \& Xu(2020)Wu and Xu]{wu2020optimal}
Denny Wu and Ji~Xu.
\newblock On the optimal weighted {$\ell_2$} regularization in
  overparameterized linear regression.
\newblock In \emph{Advances in Neural Information Processing Systems},
  volume~33, 2020.

\bibitem[Zhang \& Pilanci(2023)Zhang and Pilanci]{zhang2023optimal}
Fangzhao Zhang and Mert Pilanci.
\newblock Optimal shrinkage for distributed second-order optimization.
\newblock In \emph{Proceedings of the 40th International Conference on Machine
  Learning}, volume 202 of \emph{Proceedings of Machine Learning Research},
  pp.\  41523--41549. PMLR, 2023.
\newblock URL \url{https://proceedings.mlr.press/v202/zhang23ah.html}.

\bibitem[Zhang \& Lin(2015)Zhang and Lin]{zhang2015disco}
Yuchen Zhang and Xiao Lin.
\newblock {DiSCO}: Distributed optimization for self-concordant empirical loss.
\newblock In \emph{Proceedings of the 32nd International Conference on Machine
  Learning}, volume~37 of \emph{Proceedings of Machine Learning Research}, pp.\
   362--370. PMLR, 2015.
\newblock URL \url{https://proceedings.mlr.press/v37/zhangb15.html}.

\bibitem[Zhang et~al.(2013)Zhang, Duchi, and
  Wainwright]{zhang2013communication}
Yuchen Zhang, John~C. Duchi, and Martin~J. Wainwright.
\newblock Communication-efficient algorithms for statistical optimization.
\newblock \emph{Journal of Machine Learning Research}, 14:\penalty0 3321--3363,
  2013.
\newblock URL \url{https://jmlr.org/papers/v14/zhang13b.html}.

\bibitem[Zhao(2026)]{zhao2026negative}
Peng Zhao.
\newblock Beyond negative-ridge endpoints: Mixed-sign spectral regularization
  via negative-shifted gradient descent.
\newblock \emph{arXiv preprint arXiv:2607.22474}, 2026.
\newblock \doi{10.48550/arXiv.2607.22474}.
\newblock URL \url{https://arxiv.org/abs/2607.22474}.

\end{thebibliography}

\appendix

\setcounter{topnumber}{4}
\setcounter{bottomnumber}{2}
\setcounter{totalnumber}{6}
\renewcommand{\bottomfraction}{0.7}
\renewcommand{\floatpagefraction}{0.8}

\providecommand{\FT}{\mathrm{FT}}

\section{Extended Related Work}
\label{app:related}

\paragraph{Randomized and distributed second-order methods.}
Newton sketch and iterative Hessian sketch replace a Hessian or its square
root with a randomized low-dimensional approximation
\citep{pilanci2017newton,pilanci2016iterative}; subsampled Newton, LiSSA and
randomized subspace Newton are related routes
\citep{erdogdu2015convergence,roosta2019subsampled,bollapragada2019exact,
berahas2020investigation,agarwal2017second,gower2019rsn,lacotte2022adaptive}.
Hessian-free
inexact Newton methods spend Krylov depth
\citep{dembo1982inexact,martens2010deep}, whereas our setting spends parallel
width: each of \(q\) workers computes an \(m\)-row Hessian sketch before one
aggregation. DANE, AIDE, DiSCO, GIANT and DINGO aggregate local second-order
information of sharded data
\citep{shamir2014dane,reddi2016aide,zhang2015disco,wang2018giant,
crane2019dingo}, and compressed Newton methods reduce their communication
\citep{islamov2021distributed}. One-shot averaging of local estimators is
analyzed by
\citet{zhang2013communication,dobriban2021distributed,dobriban2020wonder}.
Federated Newton-sketch methods pool sketched square-root Hessians at a
server, with a sketch size matched to the effective dimension
\citep{li2024fedns,gupta2024flens}. We instead average directions from
sketches below the effective dimension of a shared objective, the model of
\citet{derezinski2020debiasing,zhang2023optimal,romanov2025newton,
garg2024distributed}; exact bias characterizations of averaged sketched
solutions are given by \citet{bartan2023distributed}. Methods that aggregate
Hessian information across iterations \citep{na2023hessian} enlarge the
accumulated sketch, whereas FT modifies the spectral response produced within
each round. Averaging directions also differs from pooling all \(qm\) sketch
columns and solving over their span, which has different server-memory
requirements.

\paragraph{Inversion bias, debiasing and deterministic equivalents.}
The inverse of a sketched matrix is biased even when the sketch is unbiased.
Determinantal averaging removes this bias exactly
\citep{derezinski2019distributed}, sparse sketches make it small
\citep{derezinski2021sparse}, surrogate sketches with scaled regularization
debias distributed Newton directions \citep{derezinski2020debiasing}, and
related work studies bias in sampled matrices \citep{niu2025bias} and
deterministic shrinkage of the averaged direction \citep{zhang2023optimal}.
The endpoint equivalent used here,
including its stable negative branch, is due to
\citet{lejeune2024asymptotics}, and ensembles of subsampled or sketched ridge
estimators are equivalent to a ridge estimator with modified regularization
\citep{lejeune2020implicit,du2023subsample,patil2023generalized,
patil2024asymptotically}. The sketched spectrum
is described by the equation of \citet{marchenko1967distribution}
\citep{silverstein1995analysis,bai2010spectral}, with eigenvector and
anisotropic refinements \citep{ledoit2011eigenvectors,knowles2017anisotropic}
and applications to ridge regression
\citep{dobriban2018high,hastie2022surprises}. Spiked covariance models
with the BBP transition \citep{johnstone2001distribution,baik2005phase} supply
the structure of Appendix~\ref{app:spiked-proof}: over a tail of high
effective rank, a head eigenvalue appears in the sketched spectrum as an
outlier displaced by the tail floor, with a mass defect of second order in the
spread of the sketched tail.

\paragraph{Negative regularization and early stopping.}
The statistically optimal ridge parameter can be negative
\citep{kobak2020optimal,wu2020optimal,tsigler2023benign}. Early-stopped
gradient flow acts as a spectral filter and tracks ridge risk along a
regularization path \citep{ali2019continuous}. Negative-shifted gradient
descent (NSGD) combines a negative shift with early stopping and thereby
avoids the negative-ridge pole at finite time \citep{zhao2026negative}.

\section{Assumptions and Selection Modes}
\label{app:assumptions}

\subsection{Standing assumptions}

The results use the following assumptions only where explicitly cited.

\begin{description}[leftmargin=1.2cm,style=nextline]
    \item[\textbf{(A1)}]
    At the analyzed iterate, \(H\succeq0\), \(\lambda>0\), and \(g\ne0\),
    so \(A=H+\lambda I\succ0\). Nonlinear guarded-descent statements
    additionally assume that \(F\) is twice continuously differentiable,
    strongly convex, and smooth.

    \item[\textbf{(A2)}]
    Worker sketches have iid entries
    \(S_{ab}\sim\mathcal N(0,1/m)\), are independent across workers, and
    are independent of any fixed policy being assessed. A policy selected
    from the same assessment pool is not covered by this independence
    condition.

    \item[\textbf{(A3)}]
    For random-matrix limits, \(d,m\to\infty\) with
    \(d/m\to\gamma\in(1,\infty)\), and the spectrum of \(H_d\) satisfies
    conditions (G1)--(G3) of Appendix~\ref{app:spiked-proof}: bounded norm,
    nonzero eigenvalues bounded away from zero, a limiting spectral
    distribution, and limiting rank above \(m\).

    \item[\textbf{(A4)}]
    For a strict endpoint separation, the source has positive
    Newton-energy weight on at least two distinct eigenvalues. The rate
    theorem takes a source on finitely many head eigenvalues that are
    outliers of the sketched tail, and \(\lambda\le\rho\mu_0\) with \(\rho<1\);
    its explicit rates also use tail eigenvalues at most \(\mu_0\) and
    \(\mu_0/\theta_{\min}\le1/4\).
\end{description}

\subsection{Selection modes}
\label{app:selection-modes}

We distinguish three policy-selection modes:

\begin{description}[leftmargin=1.2cm,style=nextline]
    \item[Independent pilot.]
    A disjoint worker pool selects one filter, which is frozen before
    assessment. The fixed-policy worker theorem applies conditionally on
    the pilot.

    \item[Same pool.]
    Candidate filters are selected using the workers that produce the
    reported direction. The fixed-policy iid theorem does not directly
    apply to the selected estimator.

    \item[Closed-loop adaptive.]
    Candidates are evaluated at each outer iteration. Exact model-based
    selection and line-search guarantees remain valid, but the
    fixed-policy \(1/q\) theorem applies only when the current policy is
    independent of the current assessment sketches.
\end{description}

\subsection{Which results need which assumptions}
\label{app:assumption-map}

\begin{itemize}[leftmargin=*,itemsep=1pt,topsep=2pt]
    \item \emph{Endpoint barrier} (Proposition~\ref{prop:threshold}): the
    proportional limit (A3), through the deterministic equivalent of
    \citet{lejeune2024asymptotics}, and a source on two or more distinct
    eigenvalues (A4); no head--tail structure.
    \item \emph{Finite time below the floor} (Propositions~\ref{prop:any-source}
    and~\ref{prop:tail-band}): (A3) and a source law that is not a point mass,
    on any eigenvalues for Proposition~\ref{prop:any-source} and on
    \([0,\mu_0-2\lambda]\) for Proposition~\ref{prop:tail-band}; many-worker
    mean direction, no head--tail structure and no rate.
    \item \emph{Rate separation} (Theorem~\ref{thm:rate-separation}): (A3), an
    outlying head that carries the source, and \(\lambda\le\rho\mu_0\); part
    (iii) also uses \(\bar h\le\mu_0\) and \(\zeta\le1/4\).
    \item \emph{Finite-worker bound} (Theorem~\ref{thm:calibrated-workers}):
    (A1)--(A2) only, for any \(d\), \(m\) and \(q\); non-asymptotic, for a
    policy fixed independently of the current sketches.
    \item \emph{Selection on the current workers}
    (Proposition~\ref{prop:retained-reference}): a quadratic objective and a
    reference pair fixed in advance that stays among the candidates.
    \item \emph{Evaluated empirically}: nonlinear objectives
    (Appendix~\ref{app:next-stage}), the size of the gain on sources with
    substantial tail energy (Appendices~\ref{app:broad-source}
    and~\ref{app:power-law-head}), fixed \(m\) as \(d\) grows
    (Appendix~\ref{app:fixed-m}), and the closed loops of the implemented
    selection rules.
\end{itemize}

\section{Structural and Finite-Worker Results}
\label{app:structural}

\subsection{Filter positivity and exposure}

\begin{proposition}[Filter positivity, exposure, and rank]
\label{prop:removable}
For \(t>0\), define
\[
    h_{\alpha,t}(b)
    =
    \int_0^t e^{-(b+\alpha)s}\,ds,
\]
with continuous value \(t\) at \(b+\alpha=0\). For \(B\succeq0\), let
\[
    E=t[-\lambda_{\min}(B)-\alpha]_+,
    \qquad
    M=S^\top h_{\alpha,t}(B)S.
\]
Then
\[
    h_{\alpha,t}(b)>0,
    \qquad
    0\preceq M\preceq t e^E S^\top S,
    \qquad
    \operatorname{rank}(M)\le m.
\]
\end{proposition}

\begin{proof}
Put \(c=b+\alpha\). The integral representation is positive for every
\(c\in\mathbb R\) and has value \(t\) at \(c=0\). For \(0\le s\le t\),
\[
    e^{-cs}\le e^{[-ct]_+},
\]
so
\[
    0<h_{\alpha,t}(b)\le t e^{[-ct]_+}.
\]
Applying this scalar inequality in a spectral decomposition of \(B\), then
taking a congruence with \(S\), gives the operator bounds. The rank bound
follows because \(M\) factors through an \(m\)-dimensional space.
\end{proof}

\subsection{Auxiliary NSGD representation}

\begin{proposition}[Exact sample-covariance representation]
\label{prop:nsgd-reduction}
Let
\[
    C=SH^{1/2},
    \qquad
    W=C^\top C,
    \qquad
    f_{\alpha,t}(b)=b\,h_{\alpha,t}(b).
\]
For every \(H\succeq0\),
\begin{equation}
    H^{1/2}MH^{1/2}=f_{\alpha,t}(W).
    \label{eq:nsgd-reduction}
\end{equation}
If \(H\succ0\), consider the auxiliary noiseless regression problem
\[
    X=\sqrt m\,C,
    \qquad
    \beta_0=H^{-1/2}g,
    \qquad
    y=X\beta_0.
\]
The negative-shifted gradient-flow estimate satisfies
\[
    \widehat\beta
    =
    f_{\alpha,t}(W)\beta_0
    =
    H^{1/2}Mg.
\]
With \(\beta_\lambda=H^{1/2}A^{-1}g\),
\begin{equation}
    \|Mg-A^{-1}g\|_A^2
    =
    \|\widehat\beta-\beta_\lambda\|_{I+\lambda H^{-1}}^2.
    \label{eq:nsgd-loss}
\end{equation}
\end{proposition}

\begin{proof}
An SVD of \(C\) gives
\[
    C^\top h_{\alpha,t}(CC^\top)C
    =
    (C^\top C)h_{\alpha,t}(C^\top C).
\]
Zero singular values contribute zero because \(f_{\alpha,t}(0)=0\), proving
\eqref{eq:nsgd-reduction}. Multiplication by \(H^{-1/2}g\) gives the
auxiliary estimator. If \(z=Mg-A^{-1}g\), then
\[
    \widehat\beta-\beta_\lambda=H^{1/2}z
\]
and
\[
    H^{1/2}(I+\lambda H^{-1})H^{1/2}=H+\lambda I=A.
\]
This proves \eqref{eq:nsgd-loss}.
\end{proof}

The identity transfers the NSGD filter exactly, but not every NSGD risk
theorem. In particular, Newton-energy loss corresponds to a weighted
coefficient error rather than the auxiliary prediction error. The
auxiliary sample size is \(m\) per worker; the product \(qm\) enters only
through worker averaging.

\subsection{Scale-free mean response}

\begin{proposition}[Loss of the mean direction]
\label{prop:mean-shape}
For a positive-semidefinite spectral worker rule selected independently of
the sketches on which it is assessed, with nonzero mean action,
the relative mean responses satisfy \eqref{eq:mean-shape}.
Consequently, \(R_\infty=0\) exactly when the relative responses are
constant on the source-bearing eigenvalues.
\end{proposition}

\begin{proof}[Proof of Proposition~\ref{prop:mean-shape}]
Work in an eigenbasis of \(H\). For every diagonal sign matrix \(D\), the
Gaussian sketches \(S\) and \(SD\) have the same distribution, while
\[
    SDHD S^\top=SHS^\top.
\]
A fixed spectral worker rule therefore satisfies
\[
    M(SD)=DM(S)D.
\]
Taking expectations removes off-diagonal entries of \(\mathbb E M\).
Orthogonal invariance makes the mean scalar within repeated-eigenvalue
blocks.

Let
\[
    T=A^{1/2}MA^{1/2},
    \qquad
    v=
    \frac{A^{-1/2}g}{\sqrt{g^\top A^{-1}g}},
    \qquad
    w_i=v_i^2.
\]
Then \(\sum_iw_i=1\). Write
\[
    \mathbb ET=\operatorname{diag}(r_1,\ldots,r_d).
\]
The ray loss of the mean worker direction is
\[
    R_\infty
    =
    1-
    \frac{(v^\top\mathbb ETv)^2}
         {\|\mathbb ETv\|^2}
    =
    1-
    \frac{(\sum_iw_ir_i)^2}
         {\sum_iw_ir_i^2}.
\]
Consequently,
\begin{equation}
    R_\infty
    =
    \frac{\operatorname{Var}_w(r)}
         {\mathbb E_w[r^2]}.
    \label{eq:mean-shape-appendix}
\end{equation}
Thus \(R_\infty=0\) exactly when the relative response is constant on all
source-bearing eigenspaces.
\end{proof}

\subsection{Stable-endpoint barrier}

\begin{proof}[Proof of Proposition~\ref{prop:threshold}\textup{(i)}]
The sign of the conventional correction follows directly from
\[
    \ell(\lambda)
    =
    \lambda\left(1-\frac{d_1(\lambda)}{m}\right).
\]
For the stable endpoint branch,
\citet{lejeune2024asymptotics} identify the limiting mean action as
\[
    (H+\kappa I)^{-1},
    \qquad
    \alpha=\ell(\kappa).
\]
Differentiating the fixed-point map gives
\[
    \ell'(\mu)
    =
    1-\frac{d_2(\mu)}{m}.
\]
Since \(d_2\) is decreasing, the increasing branch is
\(\kappa>\mu_0\), where \(d_2(\mu_0)=m\). The target
\(\kappa=\lambda\) is on this branch exactly when
\(m>d_2(\lambda)\). If \(m<d_2(\lambda)\), every stable endpoint has
\(\kappa>\mu_0>\lambda\).
\end{proof}

\begin{proof}[Proof of Proposition~\ref{prop:negative-endpoint-floor}\textup{(ii)}]
For a stable endpoint, define
\[
    r_i(\kappa)
    =
    \frac{h_i+\lambda}{h_i+\kappa},
    \qquad
    J_{\mathrm{end}}(\kappa)
    =
    1-
    \frac{(\mathbb E_wr)^2}{\mathbb E_wr^2}.
\]
Let
\[
    a=\mathbb E_wr,
    \qquad
    b_2=\mathbb E_wr^2,
    \qquad
    c_3=\mathbb E_wr^3,
    \qquad
    \Delta=\kappa-\lambda.
\]
Direct differentiation gives
\[
    r_i'=\frac{r_i^2-r_i}{\Delta},
    \qquad
    a'=\frac{b_2-a}{\Delta},
    \qquad
    b_2'=\frac{2(c_3-b_2)}{\Delta}.
\]
Therefore,
\[
    J_{\mathrm{end}}'(\kappa)
    =
    \frac{2a(ac_3-b_2^2)}
         {\Delta b_2^2}
    \ge0,
\]
where the inequality follows from
\[
    (\mathbb E_wr^2)^2
    \le
    (\mathbb E_wr)(\mathbb E_wr^3).
\]
Hence
\[
    \inf_{\kappa>\mu_0}J_{\mathrm{end}}(\kappa)
    =
    J_{\mathrm{end}}(\mu_0).
\]
If the source assigns positive weight to two distinct eigenvalues, their
responses at \(\mu_0\) are distinct and the weighted variance is positive.
For a source supported on one eigenvalue, the calibrated loss is zero.
\end{proof}

\subsection{Endpoint mixtures and scalar corrections}

\begin{remark}[Scalar corrections and endpoint mixtures]
\label{rem:mixtures}
Multiplying an averaged direction by a positive deterministic scalar leaves
its ray loss unchanged. Scalar shrinkage or bias correction therefore
cannot eliminate a nonconstant relative response.

The same conclusion holds for positive mixtures of stable endpoint means.
Suppose
\[
    \overline M
    =
    \sum_{k}a_k(H+\kappa_kI)^{-1},
    \qquad
    a_k>0,
    \qquad
    \kappa_k>\mu_0>\lambda.
\]
Its relative response at eigenvalue \(h\) is
\[
    r(h)
    =
    \sum_k a_k\frac{h+\lambda}{h+\kappa_k}.
\]
Since
\[
    r'(h)
    =
    \sum_k a_k
    \frac{\kappa_k-\lambda}{(h+\kappa_k)^2}
    >0,
\]
the response is nonconstant across distinct source-bearing eigenvalues.
Positive averaging over shifts, regularizations, or sketch sizes therefore
retains positive mean-direction loss below the fold.
\end{remark}

\subsection{Finite-worker theorem}

\begin{proof}[Proof of Theorem~\ref{thm:calibrated-workers}]
Let
\[
    v=\frac{A^{-1/2}g}{\sqrt{g^\top A^{-1}g}},
    \qquad
    u_j=T_jv,
    \qquad
    T_j=A^{1/2}M_jA^{1/2},
\]
and define
\[
    \mu=\mathbb Eu_j,
    \qquad
    \sigma^2=\mathbb E\|u_j-\mu\|^2,
    \qquad
    \overline u_q=\frac1q\sum_{j=1}^qu_j.
\]
Positive semidefiniteness and \(\mu\ne0\) imply
\(a:=v^\top\mu>0\). Independence gives
\[
    \mathbb E\overline u_q=\mu,
    \qquad
    \mathbb E\|\overline u_q\|^2
    =
    \|\mu\|^2+\frac{\sigma^2}{q}.
\]
The realization-wise optimal scalar performs no worse in expectation than
the deterministic scalar
\[
    c_0=
    \frac{a}{\|\mu\|^2+\sigma^2/q}.
\]
Expanding at \(c_0\) yields
\[
    \mathbb ER_q
    \le
    1-
    \frac{a^2}{\|\mu\|^2+\sigma^2/q}.
\]
With
\[
    R_\infty
    =
    1-\frac{a^2}{\|\mu\|^2},
    \qquad
    \omega=\frac{\sigma^2}{\|\mu\|^2},
\]
we obtain
\begin{equation}
    \mathbb ER_q
    \le
    \frac{R_\infty+\omega/q}{1+\omega/q}
    \le
    R_\infty+\frac{\omega}{q}.
    \label{eq:worker-upper-appendix}
\end{equation}

For the two-sided estimate, define
\[
    \Phi(u)
    =
    \begin{cases}
        (v^\top u)^2/\|u\|^2, & u\ne0,\\
        0, & u=0.
    \end{cases}
\]
At a nonzero point, \(\|\nabla\Phi(u)\|\le1/\|u\|\) and
\(\|\nabla^2\Phi(u)\|\le2/\|u\|^2\). To verify the latter, write
\(u=\rho n\) with \(\|n\|=1\) and \(v=an+bw\) with \(w\perp n\) and
\(a^2+b^2=1\). On the span of \(n\) and \(w\), the Hessian of \(\Phi\) is
\[
    \frac{2}{\rho^2}
    \begin{pmatrix}
        0 & -ab\\
        -ab & b^2-a^2
    \end{pmatrix},
\]
with eigenvalues \(2b^2/\rho^2\) and \(-2a^2/\rho^2\); directions
orthogonal to this span have eigenvalue \(-2a^2/\rho^2\), and degenerate
spans obey the same bound. If \(\|u-\mu\|<\|\mu\|/2\), the segment from
\(\mu\) to \(u\) stays at norm at least \(\|\mu\|/2\), so the Taylor
remainder is at most \(4\|u-\mu\|^2/\|\mu\|^2\). Otherwise, with
\(s=\|u-\mu\|/\|\mu\|\ge1/2\), the bounds \(0\le\Phi\le1\) and
\(\|\nabla\Phi(\mu)\|\le1/\|\mu\|\) bound the remainder by
\(1+s\le6s^2\). Hence, for every \(u\), including \(u=0\),
\[
    \left|
        \Phi(u)-\Phi(\mu)
        -\nabla\Phi(\mu)^\top(u-\mu)
    \right|
    \le
    6\frac{\|u-\mu\|^2}{\|\mu\|^2}.
\]
Since \(v^\top\overline u_q\ge0\), we have
\(R_q=1-\Phi(\overline u_q)\) and \(R_\infty=1-\Phi(\mu)\). Applying the
estimate to \(u=\overline u_q\), taking expectations, in which the linear
term vanishes, and using
\[
    \mathbb E\|\overline u_q-\mu\|^2
    =
    \frac{\sigma^2}{q}
\]
gives
\begin{equation}
    \left|\mathbb ER_q-R_\infty\right|
    \le
    \frac{6\omega}{q}.
    \label{eq:worker-twosided-appendix}
\end{equation}
\end{proof}

\subsection{Worker crossover and fixed-budget consequences}
\label{app:worker-consequences}

\begin{corollary}[Sufficient worker crossover]
\label{cor:calibrated-crossover}
For fixed FT and endpoint policies, suppose
\[
    \Delta
    =
    R_{\infty,\mathrm{end}}
    -
    R_{\infty,\FT}
    >0.
\]
Then FT has lower expected ray loss whenever
\begin{equation}
    q>
    \frac{\omega_{\FT}+6\omega_{\mathrm{end}}}{\Delta}.
    \label{eq:crossover-appendix}
\end{equation}
\end{corollary}

\begin{proof}
The upper half of Theorem~\ref{thm:calibrated-workers} gives
\[
    \mathbb ER_{q,\FT}
    \le
    R_{\infty,\FT}
    +
    \frac{\omega_{\FT}}{q},
\]
while the two-sided estimate gives
\[
    \mathbb ER_{q,\mathrm{end}}
    \ge
    R_{\infty,\mathrm{end}}
    -
    \frac{6\omega_{\mathrm{end}}}{q}.
\]
The claimed condition follows by subtraction.
\end{proof}

\begin{proposition}[Threshold-free fixed-budget bound]
\label{prop:budget}
Fix \(N\) and use \(q=N/m\) workers. Suppose
\[
    R_{\infty,\FT}(m)\le\varepsilon,
    \qquad
    \omega_{\FT}(m)\le\overline\omega.
\]
Then
\begin{equation}
    \mathbb ER_{N/m,\FT}(m)
    \le
    \varepsilon+\overline\omega\frac{m}{N}.
    \label{eq:budget-ft}
\end{equation}
If \(m<d_2(\lambda)\) and an endpoint policy satisfies
\[
    R_{\infty,\mathrm{end}}(m)
    \ge
    J_{\mathrm{end}}(\mu_0(m))-\delta_m,
\]
then
\begin{equation}
    \mathbb ER_{N/m,\mathrm{end}}(m)
    \ge
    J_{\mathrm{end}}(\mu_0(m))
    -
    \delta_m
    -
    6\omega_{\mathrm{end}}(m)\frac{m}{N}.
    \label{eq:budget-endpoint}
\end{equation}
\end{proposition}

The allowance \(\delta_m\ge0\) bounds the finite-dimensional endpoint's
possible shortfall below the limiting mean-response floor, as required by
the displayed premise.

\begin{proof}
Substitute \(q=N/m\) into
\eqref{eq:worker-upper-appendix} and
\eqref{eq:worker-twosided-appendix}. The endpoint floor follows from
Proposition~\ref{prop:negative-endpoint-floor}. No condition of the form
\(m>d_1(\lambda)\) is needed for the FT upper bound.
\end{proof}

\subsection{Quadratic contraction}

\begin{corollary}[Worker-improving contraction on quadratics]
\label{cor:rate}
Let \(F\) be quadratic with Hessian \(A\), and let
\[
    \Gamma_k=F(x_k)-F(x^\star).
\]
At round \(k\), select a positive semidefinite worker policy independently
of the current sketches, average \(q\) worker directions, and apply the
ray-optimal scalar. Then
\begin{equation}
    \mathbb E[\Gamma_{k+1}\mid x_k]
    \le
    \frac{
        R_\infty(w^{(k)})+\omega(w^{(k)})/q
    }{
        1+\omega(w^{(k)})/q
    }
    \Gamma_k.
    \label{eq:quadratic-contraction}
\end{equation}
If \(R_\infty\le\overline R<1\) and
\(\omega\le\overline\omega<\infty\) uniformly along the iterates, then
\[
    \mathbb E\Gamma_K
    \le
    \left(
        \frac{\overline R+\overline\omega/q}
             {1+\overline\omega/q}
    \right)^K
    \Gamma_0.
\]
\end{corollary}

\begin{proof}
For a quadratic objective,
\[
    \Gamma_k
    =
    \frac12g_k^\top A^{-1}g_k.
\]
Completing the square gives \(Q(d)-Q(d_\star)=\tfrac12\|d-d_\star\|_A^2\), so the
relative next-step gap after ray calibration is exactly the realized ray loss:
\[
    \Gamma_{k+1}
    =
    R_q\,\Gamma_k.
\]
Conditionally on \(x_k\), the workers are iid under the selected fixed
policy. Applying Theorem~\ref{thm:calibrated-workers} gives
\eqref{eq:quadratic-contraction}; the uniform bound then follows by the
tower property.
\end{proof}

\subsection{Selection with a retained reference}
\label{app:retained-reference}

Theorem~\ref{thm:calibrated-workers} needs a policy fixed independently of
the sketches it is applied to, while the implemented method selects
\((\alpha,t)\) on the workers it averages. On a quadratic, exact calibrated
selection inherits the bound of any reference policy fixed before the
current workers are drawn, provided the reference direction stays among the
candidates. Let \(F(x)=\tfrac12(x-x_\star)^\top A(x-x_\star)+F(x_\star)\) with
\(A\succ0\), \(g_k=A(x_k-x_\star)\), \(\Gamma_k=F(x_k)-F(x_\star)\),
\(Q_k(z)=\tfrac12z^\top Az-g_k^\top z\), and
\[
    c_k(D)=\frac{[g_k^\top D]_+}{D^\top AD}\ \ (D\ne0),
    \qquad c_k(0)=0,
    \qquad
    \mathcal R_k(D)=\min_{c\ge0}\frac{\|cD-A^{-1}g_k\|_A^2}{g_k^\top A^{-1}g_k}.
\]
Let \(\mathcal F_k\) contain the history, \(x_k\) and a reference policy
chosen before round \(k\)'s sketches are drawn. Given \(\mathcal F_k\), let
its worker matrices \(M_{k,1}^{\rm ref},\ldots,M_{k,q}^{\rm ref}\) be iid and
positive semidefinite, with finite second moment and nonzero mean action on
\(g_k\); let \(R_{\infty,k}\) and \(\omega_k\) be the quantities of
Theorem~\ref{thm:calibrated-workers} for these matrices, and
\(B_k=(R_{\infty,k}+\omega_k/q)/(1+\omega_k/q)\). The server minimizes
\(Q_k(c_k(D)D)\) over finitely many candidate directions that may depend in
any measurable way on the current workers, and for the minimizer
\(D_k^{\rm sel}\) it sets \(x_{k+1}=x_k-c_k(D_k^{\rm sel})D_k^{\rm sel}\).

\begin{proposition}[Selection with a retained reference]
\label{prop:retained-reference}
Suppose \(g_k\ne0\).
\begin{enumerate}[leftmargin=*,itemsep=1pt,topsep=2pt,label=(\roman*)]
    \item If the reference average
    \(D_k^{\rm ref}=q^{-1}\sum_jM_{k,j}^{\rm ref}g_k\), or a positive multiple
    of it, is among the candidates, then
    \(\Gamma_{k+1}\le\mathcal R_k(D_k^{\rm ref})\,\Gamma_k\) on every draw and
    \(\mathbb E[\Gamma_{k+1}\mid\mathcal F_k]\le B_k\Gamma_k\).
    \item If the reference is among the candidates on an event \(E_k\),
    and the zero step is available otherwise, then
    \(\mathbb E[\Gamma_{k+1}\mid\mathcal F_k]\le\min\{1,B_k+\delta_k\}\,\Gamma_k\)
    with \(\delta_k=\Pr(E_k^c\mid\mathcal F_k)\).
    \item Under (i), if \(R_{\infty,k}\le\overline R<1\) and
    \(\omega_k\le\overline\omega<\infty\) for every \(k\), then
    \(\mathbb E\Gamma_K\le\{(\overline R+\overline\omega/q)/(1+\overline\omega/q)\}^K\Gamma_0\).
\end{enumerate}
\end{proposition}

\begin{proof}
\emph{Quadratic identity.} For every \(z\),
\(F(x_k-z)-F(x_\star)=\Gamma_k+Q_k(z)=\tfrac12\|z-A^{-1}g_k\|_A^2\) and
\(\Gamma_k=\tfrac12g_k^\top A^{-1}g_k\). Minimizing over the nonnegative
scalar gives \(F(x_k-c_k(D)D)-F(x_\star)=\Gamma_k\,\mathcal R_k(D)\) for every
candidate \(D\).

\emph{Selection.} The selected step minimizes \(Q_k(c_k(D)D)\), so its model
value is at most that of the calibrated reference step, and the identity
gives \(\Gamma_{k+1}\le\Gamma_k\,\mathcal R_k(D_k^{\rm ref})\) on every draw. No
independence between the reference and the other candidates, or between the
candidates and the selection rule, is used.

\emph{Reference moments.} Condition on \(\mathcal F_k\) and write
\(v=A^{-1/2}g_k/\sqrt{g_k^\top A^{-1}g_k}\),
\(u_j=A^{1/2}M_{k,j}^{\rm ref}A^{1/2}v\), \(\mu=\mathbb Eu_1\),
\(\sigma^2=\mathbb E\|u_1-\mu\|^2\) and \(\overline u=q^{-1}\sum_ju_j\), so that
\(\mathcal R_k(D_k^{\rm ref})=\min_{c\ge0}\|v-c\overline u\|^2\). Each \(u_j\)
is the image of \(v\) under a positive semidefinite matrix, so
\(a=v^\top\mu\ge0\), and \(a=0\) would force \(u_j=0\) almost surely,
contradicting \(\mu\ne0\); hence \(a>0\). With \(\mathbb E\overline u=\mu\) and
\(\mathbb E\|\overline u\|^2=\|\mu\|^2+\sigma^2/q\), the deterministic scalar
\(c_0=a/(\|\mu\|^2+\sigma^2/q)\) gives
\[
    \mathbb E\,\mathcal R_k(D_k^{\rm ref})
    \le
    \mathbb E\|v-c_0\overline u\|^2
    =
    1-\frac{a^2}{\|\mu\|^2+\sigma^2/q}
    =
    \frac{R_{\infty,k}+\omega_k/q}{1+\omega_k/q}.
\]
Multiplying by the \(\mathcal F_k\)-measurable gap proves (i).

\emph{Availability.} On \(E_k\) the selection step applies; otherwise the
zero step is available, so the relative gap is at most one. Hence
\(\Gamma_{k+1}/\Gamma_k\le\mathcal R_k(D_k^{\rm ref})+\mathbf 1_{E_k^c}\), and
conditional expectations give (ii), with no independence between \(E_k\) and
the reference.

\emph{Iteration.} The map \((R,s)\mapsto(R+s)/(1+s)\) increases in both
arguments, so the uniform bounds give a deterministic factor below one, and
the tower property gives (iii).
\end{proof}

A finite-time reference at a pair \((\alpha_k,t_k)\) fixed given
\(\mathcal F_k\) meets these assumptions: its worker operators are iid and
positive semidefinite,
\(0\preceq M_{k,j}^{\rm ref}\preceq t_ke^{t_k[-\alpha_k]_+}S_j^\top S_j\) gives
finite second moments, and \(g_k^\top M_{k,j}^{\rm ref}g_k>0\) almost surely.
The previous round's pair qualifies from the second round on. In the
implementation the reference adds one candidate, evaluated from the cached
factors of Section~\ref{sec:method} without HVPs. If it is exempted from the
exposure screen, a common positive rescaling of all workers' reference
contributions avoids overflow without changing its averaged ray. The
guarantee compares directions at the current iterate on the same draw. Appendix~\ref{app:retained-run} runs full retuning
with the previous pair always retained; it needs the same rounds as full
retuning without the retained pair in all 42 paired closed loops.

\section{Rate Separation over a High-Effective-Rank Tail}
\label{app:spiked-proof}

\subsection{Setting and limiting quantities}
\label{app:general-setting}

Throughout this appendix \(H_d\succeq0\) is a sequence of \(d\times d\)
Hessians and \(S\) has iid \(\mathcal N(0,1/m)\) entries; the sketches for
different \(d\) are defined on one probability space. We assume:

\begin{description}[leftmargin=1.2cm,style=nextline]
    \item[\textbf{(G1)}]
    \(\|H_d\|\le C_H\), and the nonzero eigenvalues of \(H_d\) are at least
    \(c_H>0\), uniformly in \(d\).

    \item[\textbf{(G2)}]
    \(d/m\to\gamma\in(1,\infty)\).

    \item[\textbf{(G3)}]
    The empirical spectral distribution of \(H_d\) converges weakly to a
    probability measure \(\tau_H\) with \(\gamma\,\tau_H((0,\infty))>1\).
\end{description}
Conditions (G1) and (G2) are the hypotheses of the imported equivalent
(Theorem~\ref{thm:lejeune-import}), and (G3) fixes the limit; its inequality
says that the limiting rank exceeds the sketch size. The \emph{tail} is
\(\tau_H\). The \emph{head} consists of finitely many eigenvalues of \(H_d\)
outside the support of \(\tau_H\), with limits in
\([\theta_{\min},\theta_{\max}]\); they do not change any limit below. For
\(u>0\) and \(k=1,2,3\) let
\begin{equation}
    D_k(u)
    =
    \gamma\int\Bigl(\frac{h}{h+u}\Bigr)^k\,d\tau_H(h)
    =
    \lim_{d\to\infty}\frac{d_k(u)}{m},
    \qquad
    \ell_\infty(u)=u\{1-D_1(u)\}.
    \label{eq:appendix-limits}
\end{equation}
The limit holds by (G2) and (G3) because the integrand is bounded and
continuous. The limiting fold is the unique \(\mu_0>0\) with \(D_2(\mu_0)=1\):
it exists because \(D_2\) decreases strictly from
\(\gamma\,\tau_H((0,\infty))>1\) to zero. The finite-\(d\) folds of
Section~\ref{sec:setup} converge to it, because \(d_2(u)/m\to D_2(u)\)
pointwise, both sides decrease in \(u\), and \(D_2\) is continuous and strictly
decreasing. Put
\begin{equation}
    a_-
    =
    -\ell_\infty(\mu_0)
    =
    \mu_0\{D_1(\mu_0)-1\},
    \qquad
    Z(v)
    =
    -\frac1v+\gamma\int\frac{h}{1+hv}\,d\tau_H(h).
    \label{eq:appendix-general-edge}
\end{equation}
Since \(0<h/(h+\mu_0)<1\) on the positive part of the support,
\(D_1(\mu_0)>D_2(\mu_0)=1\), so \(a_->0\). The function \(Z\) is analytic away
from \(0\) and the points \(-1/h\) with \(h\in\operatorname{supp}\tau_H\),
\(h>0\); \(Z(1/u)=-\ell_\infty(u)\); and, for \(v>0\),
\begin{equation}
    Z'(v)=v^{-2}\{1-D_2(1/v)\}.
    \label{eq:appendix-Z-derivatives}
\end{equation}
The quantities of the rate theorem are the tail floor, the largest tail
eigenvalue, and the mass and the displacement defects of a head eigenvalue
\(\theta>\bar h\):
\begin{equation}
\begin{gathered}
    a=\gamma\int h\,d\tau_H(h),
    \qquad
    \bar h=\sup\operatorname{supp}\tau_H,
    \\
    m_\theta=\gamma\int\frac{h^2}{(\theta-h)^2}\,d\tau_H(h),
    \qquad
    \varepsilon_\theta=\gamma\int\frac{h^2}{\theta-h}\,d\tau_H(h).
\end{gathered}
    \label{eq:appendix-head-quantities}
\end{equation}
The tail floor \(a\) is the limit of \(\operatorname{tr}(H_d)/m\). Since
\(D_2(\mu_0)=1\) and \(\mu_0\le h+\mu_0\le\bar h+\mu_0\),
\begin{equation}
    \mu_0^2\le\gamma\int h^2\,d\tau_H(h)\le(\mu_0+\bar h)^2.
    \label{eq:appendix-width}
\end{equation}
The middle term is the variance of the limiting spectrum \(\mu_B\) of the
sketched tail, whose mean is \(a\) and whose second moment is
\(\gamma\int h^2d\tau_H+a^2\). Thus \(\mu_0\) measures the spread of the
sketched tail around the floor.

\paragraph{Flat tail.}
For \(H_d=\operatorname{diag}(\theta_1,\ldots,\theta_n,b,\ldots,b)\) with
fixed \(n\) and \(b>0\), \(\tau_H=\delta_b\), \(a=\gamma b\) and
\(D_k(u)=\gamma\{b/(b+u)\}^k\), so that
\begin{equation}
    \mu_0=b(\sqrt\gamma-1),
    \qquad
    a_-=b(\sqrt\gamma-1)^2,
    \label{eq:appendix-fold}
\end{equation}
and \(\bar h\le\mu_0\) holds for \(\gamma\ge4\). This is the model of the
two-spike experiment of Section~\ref{sec:spiked-experiment}.

\paragraph{Mean responses.}
For a signed level \(\nu\) and a stopping time \(t\) let
\(h_{-\nu,t}(x)=\int_0^te^{-s(x-\nu)}\,ds\). For an eigenvalue
\(\theta_d\to\theta\ge0\) of \(H_d\) with unit eigenvector \(e_\theta\), define
\begin{equation}
    L_\theta(\nu,t)
    =
    \lim_{d\to\infty}
    \mathbb E
    \left[
        e_\theta^\top
        S^\top h_{-\nu,t}(SH_dS^\top)S
        e_\theta
    \right],
    \qquad
    r_\theta(t)
    =
    (\theta+\lambda)L_\theta(\nu,t).
    \label{eq:appendix-spike-response}
\end{equation}
The limit exists by Lemma~\ref{lem:spike-measure}, and the dependence of
\(r_\theta(t)\) on \(\nu\) is suppressed. By orthogonal invariance
the mean worker operator is a multiple of the identity on every eigenspace of
\(H_d\) (proof of Proposition~\ref{prop:mean-shape}), so the choice of
\(e_\theta\) within an eigenspace is immaterial, and \(r_\theta(t)\) is the
limiting relative Newton response on the eigenvalue \(\theta\). Sources are
taken with finitely many source-bearing eigenvalues whose limits and
Newton-energy weights do not depend on \(d\), and
\(R_{\infty,\FT}(\nu,t)\) denotes the mean-direction loss
\eqref{eq:mean-shape-appendix} of the responses \(r_\theta(t)\) under these
weights.

\subsection{Imported stable-endpoint equivalent}

The stable endpoint branch used in the comparison is due to
\citet{lejeune2024asymptotics}. We restate the two results we use in our
notation: their \((p,q,\mathbf A,\mathbf S,\lambda,\mu,\lambda_0,\mu_0)\) are
our \((d,m,H,S^\top,\alpha,\kappa,\alpha_0,\mu_0)\), and their worker-sized
symbol \(q\) is not our number of workers.

\begin{theorem}[{Imported: isotropic sketching equivalence and monotonicity;
\citet[Theorem~4.1 and Proposition~5.3]{lejeune2024asymptotics}}]
\label{thm:lejeune-import}
Let \(H\succeq0\) have \(\|H\|_{\rm op}\) uniformly bounded in \(d\) and
\(\liminf\lambda^+_{\min}(H)>0\), and let
\(\sqrt m\,S^\top\in\mathbb R^{d\times m}\) have iid entries with mean zero,
variance one and a finite \(8+\delta\) moment. Let
\(\mu_0>-\lambda^+_{\min}(H)\) and \(\alpha_0\) be the unique solutions of
\(d_2(\mu_0)=m\) and \(\alpha_0=\ell(\mu_0)\). As \(d,m\to\infty\) with
\(0<\liminf m/d\le\limsup m/d<\infty\):
\begin{enumerate}[leftmargin=*,itemsep=1pt,topsep=2pt,label=(\roman*)]
    \item for every \(\alpha>\limsup\alpha_0\),
    \(H^{1/2}S^\top(SHS^\top+\alpha I_m)^{-1}S\simeq
    H^{1/2}(H+\kappa I_d)^{-1}\);
    \item if in addition \(\alpha\ne0\) or
    \(\limsup m/d<\liminf\operatorname{rank}(H)/d\), then
    \(S^\top(SHS^\top+\alpha I_m)^{-1}S\simeq(H+\kappa I_d)^{-1}\), where
    \(\kappa\) is the unique solution in \((\mu_0,\infty)\) of
    \(\alpha=\ell(\kappa)\); moreover \(\kappa\simeq1/\tilde v(\alpha)\) with
    \(\tilde v(\alpha)=m^{-1}\operatorname{tr}[(SHS^\top+\alpha I_m)^{-1}]\),
    and \(\alpha_0\simeq-\lambda^+_{\min}(SHS^\top)\);
    \item for a fixed aspect ratio, \(\alpha\mapsto\kappa(\alpha)\) is
    increasing on \((\alpha_0,\infty)\), with \(\kappa(\alpha)\to\mu_0\) as
    \(\alpha\downarrow\alpha_0\) and \(\kappa(\alpha)\to\infty\) as
    \(\alpha\to\infty\).
\end{enumerate}
\end{theorem}

Here \(\simeq\) is their asymptotic equivalence: for deterministic test
matrices \(\Theta_d\) of bounded trace norm,
\[
    A_d\simeq B_d
    \quad\Longleftrightarrow\quad
    \operatorname{tr}[\Theta_d(A_d-B_d)]\to0
    \ \text{ almost surely for every such }\Theta_d .
\]
In the theorem, \(\mu_0\), \(\alpha_0\) and \(\kappa\) are the finite-\(d\)
quantities of Section~\ref{sec:setup}; under (G2) and (G3) they converge to
the limits denoted by the same symbols, the limiting fold \(\mu_0\) above and
\(\kappa(\alpha)\) of Lemma~\ref{lem:lower-edge}, with \(\alpha_0\to-a_-\).

\paragraph{Correspondence of the defining equations.}
Their defining equations for the fold and the pole,
\[
    1=\frac1q\operatorname{tr}\bigl[\mathbf A^2(\mathbf A+\mu_0\mathbf I)^{-2}\bigr],
    \qquad
    \lambda_0=\mu_0\Bigl(1-\frac1q\operatorname{tr}\bigl[\mathbf A(\mathbf A+\mu_0\mathbf I)^{-1}\bigr]\Bigr),
\]
read \(d_2(\mu_0)=m\) and \(\alpha_0=\ell(\mu_0)\) in our notation, and their
fixed-point equation reads \(\alpha=\ell(\kappa)\). Part (i) is their (4.2),
part (ii) their (4.3)--(4.4), and part (iii) the first clause of their
Proposition~5.3. Gaussian entries have moments of every order, and (G1) is
their spectral hypothesis.

The imported result identifies the endpoint response family. The
scale-free loss, its minimization over this family, and the
finite-time crossing are derived in this paper. The equivalent is a
statement about bilinear forms; it has no operator-norm or unguarded
finite-sample counterpart, and it does not interchange a finite-dimensional
infimum over data-dependent shifts with the high-dimensional limit.

\paragraph{Gaussian bounds used below.}
Let \(G=\sqrt m\,S\) and \(d/m\le C_\gamma\). Quarter-nets of the two unit
spheres have at most \(9^m\) and \(9^d\) points, and approximating both
vectors in the variational expression for \(\|G\|\) gives
\[
    \|G\|\le2\max_{u,v}|u^\top Gv|
\]
over these nets. Each tested scalar is standard normal, so the Gaussian tail
and a union bound yield
\[
    \Pr\!\left\{
        \|S\|>2\sqrt{2(1+C_\gamma)\log 9}+2s
    \right\}
    \le
    2e^{-ms^2/2},
    \qquad
    s\ge0.
\]
Three consequences are used below:
\[
    \sup_d\mathbb E\|S\|^4<\infty,
    \qquad
    \|S\|=O(1)\ \text{almost surely},
    \qquad
    \|Se_j\|^2\to1\ \text{almost surely}.
\]
The first follows by tail integration, with a constant depending only on
\(C_\gamma\); the second from Borel--Cantelli, because for fixed positive
\(s\) the probabilities are summable along the sequence \(m\asymp d\); the
third in the same way from chi-square Chernoff tails.

\subsection{The sketched spectrum below its lower edge}

\begin{lemma}[Sketched spectrum and its lower edge]
\label{lem:lower-edge}
Assume (G1)--(G3). The empirical spectral distribution of \(SH_dS^\top\)
converges almost surely to a probability measure \(\mu_B\) with compact
support, whose Stieltjes transform \(v(z)=\int d\mu_B(x)/(x-z)\) is, for
every \(z\) in the upper half-plane, the unique solution of \(Z(v)=z\) in the
upper half-plane. Moreover \(a_-=\inf\operatorname{supp}\mu_B\); on
\((-\infty,a_-)\), \(v\) is real and increasing with values in
\((0,1/\mu_0)\), \(Z(v(x))=x\), and \(v(x)\uparrow1/\mu_0\) as
\(x\uparrow a_-\); and for \(\alpha>0\), \(v(-\alpha)=1/\kappa(\alpha)\), where
\(\kappa(\alpha)>\mu_0\) solves \(\alpha=\ell_\infty(\kappa)\).
\end{lemma}

\begin{proof}
\emph{Limit law.} The matrix \(SH_dS^\top=m^{-1}GH_dG^\top\), with \(G\) an
\(m\times d\) standard Gaussian matrix, is a sample covariance matrix in
companion form. Under (G2) and (G3) its empirical spectral distribution
converges almost surely to a probability measure \(\mu_B\) whose Stieltjes
transform is the unique solution in the upper half-plane of the equation
\(Z(v)=z\) of \citet{marchenko1967distribution}
\citep{silverstein1995strong}. This uses only the weak limit of the spectrum
of \(H_d\), so the head does not matter. The support is compact because
\(\|SH_dS^\top\|\le C_H\|S\|^2\).

\emph{The negative axis.} For \(x<0\), \(v(x)>0\) because \(\mu_B\) is
carried by \([0,\infty)\), and \(Z(v(x))=x\) by analytic continuation. By
\eqref{eq:appendix-Z-derivatives},
\[
    Z'>0\ \text{on }(0,1/\mu_0),
    \qquad
    Z'(1/\mu_0)=0,
    \qquad
    Z(v)\to-\infty\ \text{as }v\downarrow0,
\]
where \(D_2(1/v)<1\) on \((0,1/\mu_0)\), and \(Z(1/\mu_0)=-\ell_\infty(\mu_0)=a_-\);
hence \(Z\) is an increasing bijection from \((0,1/\mu_0)\) onto
\((-\infty,a_-)\). The map
\(x\mapsto v(x)\) is continuous on \((-\infty,0)\) and tends to zero at
\(-\infty\). If it reached \(1/\mu_0\) at some \(x<0\), then
\(x=Z(1/\mu_0)=a_->0\), a contradiction; hence \(v(x)\in(0,1/\mu_0)\) and
\[
    v=Z^{-1}\quad\text{on }(-\infty,0).
\]

\emph{Continuation to the edge.} This inverse is real-analytic on
\((-\infty,a_-)\), so it extends to an analytic function \(\hat v\) with
\(Z(\hat v(z))=z\) on a complex neighbourhood of \((-\infty,a_-)\), which we
take of the form \(U=\{x+iy:x<a_-,\ |y|<r(x)\}\) with \(r>0\) continuous. The
functions \(v\) and \(\hat v\) agree on the negative axis, hence on the
connected set \(U\cap\{\operatorname{Re}z<0\}\), hence on the connected set
\(U\cap\{\operatorname{Im}z>0\}\). Therefore \(v\) continues analytically to
\(U\) with real values on \((-\infty,a_-)\), and the Stieltjes inversion
formula gives
\[
    \mu_B\bigl((-\infty,a_-)\bigr)=0 .
\]
If \(a_-\) were not in the support, \(v\) would be analytic and real near
\(a_-\) with \(v(a_-)=1/\mu_0\) and \(Z(v(x))=x\), and differentiation would
give \(Z'(1/\mu_0)v'(a_-)=1\), which contradicts \(Z'(1/\mu_0)=0\). Hence
\(a_-=\inf\operatorname{supp}\mu_B\).

\emph{The stable branch.} The identity
\[
    v(-\alpha)=\frac1{\kappa(\alpha)},\qquad\alpha>0,
\]
is \(Z(1/u)=-\ell_\infty(u)\) read on this branch, on which \(\ell_\infty\) is
increasing because \(\ell_\infty'=1-D_2>0\) on \((\mu_0,\infty)\).
\end{proof}

\subsection{Lifted spectral measure of an eigen-direction}

Let \(e_\theta\) be a unit eigenvector of \(H_d\) for the eigenvalue
\(\theta_d\to\theta\ge0\), put \(s_\theta=Se_\theta\), let \(E_B\) be the
projection-valued spectral measure of \(B=SH_dS^\top\), and define the
positive measure
\(\omega_\theta^{(d)}(dx)=s_\theta^\top E_B(dx)s_\theta\). Its total mass is
\(\|s_\theta\|^2\), a random quantity with mean one.

\begin{lemma}[Lifted measure]
\label{lem:spike-measure}
Assume (G1)--(G3). For every real \(\theta\ge0\) there is a probability
measure \(\omega_\theta\) with compact support in \([a_-,\infty)\) such that
\begin{equation}
    \int\frac{d\omega_\theta(x)}{x-z}
    =
    F_\theta(z)
    :=
    \frac{v(z)}{1+\theta v(z)},
    \quad z\in\mathbb C\setminus[a_-,\infty),
    \qquad
    L_\theta(\nu,t)
    =
    \int h_{-\nu,t}(x)\,d\omega_\theta(x).
    \label{eq:appendix-spike-measure}
\end{equation}
If \(\theta\) is the limit of eigenvalues \(\theta_d\) of \(H_d\), the limit in
\eqref{eq:appendix-spike-response} exists for every \(\nu\in\mathbb R\) and
\(t>0\) and is given by the second identity; for every other
\(\theta\ge0\) the second identity defines \(L_\theta\). For an eigenvalue
limit, \(\omega_\theta\) is the limit of the spectral measure of \(B\) at the
vector \(Se_\theta\).
\end{lemma}

\begin{proof}
\emph{Eigenvalue limits.} Let first \(\theta\) be the limit of eigenvalues
\(\theta_d\) of \(H_d\). The coupling of the sketches across \(d\) is
immaterial for \(L_\theta\), which is a limit of expectations. For each fixed
\(\alpha>0\), Theorem~\ref{thm:lejeune-import}(ii), tested against the
deterministic matrix \(e_\theta e_\theta^\top\) of trace norm one, gives
\[
    \int\frac{d\omega_\theta^{(d)}(x)}{x+\alpha}
    -
    \frac1{\theta_d+\kappa_d(\alpha)}
    \longrightarrow0
    \quad\text{almost surely},
\]
where \(\kappa_d(\alpha)\) solves \(\alpha=\kappa\{1-d_1(\kappa)/m\}\) on the
stable branch. For \(\alpha>0\) this is the only positive root, because the
map \(\kappa\mapsto\kappa\{1-d_1(\kappa)/m\}\) is negative up to the
finite-\(d\) fold and increasing beyond it.

\emph{Identification of the limit transform.} By \eqref{eq:appendix-limits}
these maps converge to \(\ell_\infty\), locally uniformly because their
derivatives \(1-d_2(\kappa)/m\) lie in \([1-d/m,1]\), and \(\ell_\infty\) is
strictly increasing on \((\mu_0,\infty)\), so \(\kappa_d(\alpha)\to\kappa(\alpha)\).
With Lemma~\ref{lem:lower-edge},
\[
    \int\frac{d\omega_\theta^{(d)}(x)}{x+\alpha}
    \longrightarrow
    \frac1{\theta+\kappa(\alpha)}
    =
    F_\theta(-\alpha)
    \quad\text{almost surely, for every positive rational }\alpha,
\]
on the intersection of these probability-one events.

\emph{Tightness and uniqueness.} The total mass \(\|s_\theta\|^2\to1\) almost
surely, and the Gaussian bounds above give \(\|S\|=O(1)\) almost surely, so
\(\|B\|\le C_H\|S\|^2\) is eventually bounded and the measures are tight.
Every subsequential weak limit has the Stieltjes transform \(F_\theta\) on
the negative rationals. The function \(F_\theta\) is analytic on
\(\mathbb C\setminus[a_-,\infty)\): off the real axis
\(\operatorname{Im}v\ne0\), and on \((-\infty,a_-)\) we have \(v>0\), so
\(1+\theta v\) does not vanish. The transform of a limit point is analytic off
\([0,\infty)\), so by the identity theorem it equals \(F_\theta\) there; since
\(F_\theta\) is real and analytic on \((0,a_-)\), Stieltjes inversion shows
that the limit point is carried by \([a_-,\infty)\), and Stieltjes uniqueness
identifies a single limit \(\omega_\theta\), a probability measure.

\emph{Convergence of the response.} For fixed \(\nu\) and \(t\), the filter
\(h_{-\nu,t}\) is continuous on \([0,\infty)\) and
\[
    0<h_{-\nu,t}(x)\le te^{\nu_+t},
    \qquad
    \nu_+=\max\{\nu,0\},
\]
so its integral against \(\omega_\theta^{(d)}\) converges almost surely. The
bound \(te^{\nu_+t}\|s_\theta\|^2\) has a uniformly bounded second moment,
because \(m\|s_\theta\|^2\) is chi-square with \(m\) degrees of freedom, which
gives uniform integrability and the convergence of expectations.

\emph{General \(\theta\).} For a general real \(\theta\ge0\), replace one
eigenvalue of \(H_d\) by \(\theta\). This preserves (G1)--(G3) and the limit of the spectrum, hence
\(\mu_B\), \(v\) and \(F_\theta\), and the argument above applied to the
modified sequence produces \(\omega_\theta\).
\end{proof}

\subsection{The head above the sketched tail}

\begin{lemma}[Tail below the fold]
\label{lem:tail-fold}
Assume (G1)--(G3). Then \(a-a_-\ge2\mu_0\). If \(\bar h\le\mu_0\), then
\(a-a_-\le3\mu_0\) and, for \(\theta\ge4\mu_0\),
\[
    m_\theta\le\frac{64}{9}\Bigl(\frac{\mu_0}{\theta}\Bigr)^2\le\frac49,
    \qquad
    \varepsilon_\theta\le\frac{16}{3}\,\frac{\mu_0^2}{\theta}.
\]
\end{lemma}

\begin{proof}
Since \(\mu_0D_1(\mu_0)=\gamma\int h\mu_0/(h+\mu_0)\,d\tau_H
=a-\gamma\int h^2/(h+\mu_0)\,d\tau_H\),
\[
    a-a_-
    =
    \mu_0+\gamma\int\frac{h^2}{h+\mu_0}\,d\tau_H
    =
    \mu_0+\gamma\int\Bigl(\frac{h}{h+\mu_0}\Bigr)^2(h+\mu_0)\,d\tau_H .
\]
Since \(h+\mu_0\ge\mu_0\) and \(D_2(\mu_0)=1\), the last integral is at least
\(\mu_0\); if \(\bar h\le\mu_0\), then \(h+\mu_0\le2\mu_0\) and it is at most
\(2\mu_0\). In the same way, if \(\bar h\le\mu_0\),
\[
    m_\theta
    =
    \gamma\int\Bigl(\frac{h}{h+\mu_0}\Bigr)^2
    \Bigl(\frac{h+\mu_0}{\theta-h}\Bigr)^2d\tau_H
    \le
    \Bigl(\frac{2\mu_0}{\theta-\mu_0}\Bigr)^2,
    \qquad
    \varepsilon_\theta\le\frac{4\mu_0^2}{\theta-\mu_0},
\]
and \(\theta-\mu_0\ge\tfrac34\theta\).
\end{proof}

\begin{lemma}[Atom of the lifted measure]
\label{lem:atom}
Assume (G1)--(G3), and let \(\theta>\bar h\) with \(m_\theta<1\). Put
\(x_\theta=\theta+a+\varepsilon_\theta\). Then
\(x_\theta\notin\operatorname{supp}\mu_B\), \(v(x_\theta)=-1/\theta\), and
\[
    \omega_\theta=(1-m_\theta)\,\delta_{x_\theta}+\omega_\theta^{\rm rest},
\]
where \(\omega_\theta^{\rm rest}\) is a positive measure of mass \(m_\theta\)
carried by \([a_-,\infty)\).
\end{lemma}

\begin{proof}
Put \(v_\theta=-1/\theta\in(-1/\bar h,0)\). The function \(Z\) is analytic near
\(v_\theta\), and a direct computation gives
\begin{gather*}
    Z(v_\theta)
    =
    \theta+\gamma\int\frac{h\theta}{\theta-h}\,d\tau_H
    =
    \theta+a+\varepsilon_\theta
    =
    x_\theta,
    \\
    Z'(v_\theta)
    =
    \theta^2-\gamma\int\frac{h^2\theta^2}{(\theta-h)^2}\,d\tau_H
    =
    \theta^2(1-m_\theta)>0 .
\end{gather*}
By the inverse function theorem there is an analytic \(\hat v\) near
\(x_\theta\) with \(Z(\hat v(z))=z\), \(\hat v(x_\theta)=v_\theta\), real on
the real axis, and \(\hat v'(x_\theta)=1/Z'(v_\theta)>0\). Hence
\(\operatorname{Im}\hat v(x+iy)=y\,\hat v'(x)+O(y^2)>0\) for small \(y>0\)
and \(x\) near \(x_\theta\). By the uniqueness in
Lemma~\ref{lem:lower-edge}, \(v=\hat v\) there. Thus \(v\) continues
analytically across the real axis near \(x_\theta\) with real values; by
Stieltjes inversion \(\mu_B\) has no mass near \(x_\theta\), and
\(v(x_\theta)=v_\theta\). Near \(x_\theta\),
\(1+\theta v(z)=\theta\hat v'(x_\theta)(z-x_\theta)+O((z-x_\theta)^2)\), so
\[
    F_\theta(z)
    =
    \frac{v_\theta}{\theta\hat v'(x_\theta)}\,\frac1{z-x_\theta}+O(1)
    =
    \frac{1-m_\theta}{x_\theta-z}+O(1),
\]
which is an atom of mass \(1-m_\theta\) at \(x_\theta\). Since \(\omega_\theta\)
is a probability measure carried by \([a_-,\infty)\)
(Lemma~\ref{lem:spike-measure}), the rest has mass \(m_\theta\) and the same
carrier.
\end{proof}

\subsection{Proof of the rate-separation theorem}

\begin{proof}[Proof of Theorem~\ref{thm:rate-separation}]
\emph{Step 1: endpoints.} For \(\kappa>\mu_0\) the endpoint response is
\[
    r(\theta;\kappa)=\frac{\theta+\lambda}{\theta+\kappa},
\]
and \(\inf_{\kappa>\mu_0}J_{\mathrm{end}}(\kappa)=J_{\mathrm{end}}(\mu_0)\) by
Proposition~\ref{prop:negative-endpoint-floor}\textup{(ii)}, applied with the
limiting fold to the limiting mean action \((H+\kappa I)^{-1}\) of
Proposition~\ref{prop:threshold}\textup{(i)}; for a negative shift this is the limit of
the guarded mean of Section~\ref{app:negative-safety}, because the unguarded
mean does not exist at finite \(d\). At \(\kappa=\mu_0\),
\[
    r_0(\theta)=1-\frac{\mu_0-\lambda}{\theta+\mu_0}\le1,
    \qquad\text{so}\qquad
    \mathbb E_wr_0^2\le1,
\]
and therefore
\[
    J_{\mathrm{end}}(\mu_0)
    \ge
    \operatorname{Var}_w(r_0)
    =
    (\mu_0-\lambda)^2\operatorname{Var}_w\Bigl(\frac1{\theta+\mu_0}\Bigr)
    \ge
    (1-\rho)^2\zeta^2V ,
\]
which is \eqref{eq:rate-endpoint}.

\emph{Step 2: the finite-time level.} By Lemma~\ref{lem:tail-fold},
\[
    \nu-a_-=(a-a_-)-\lambda\ge2\mu_0-\lambda>0,
\]
so the level \(\nu=a-\lambda\) lies above the lower edge \(a_-\) of the
sketched spectrum and is available to no stable endpoint.

\emph{Step 3: atom and remainder.} Every head eigenvalue satisfies
\(\theta>\bar h\) and \(m_\theta<1\) by hypothesis, so
Lemma~\ref{lem:atom} applies. Integrating the filter against
\(\omega_\theta=(1-m_\theta)\delta_{x_\theta}+\omega_\theta^{\rm rest}\), with
\(x_\theta-\nu=\theta+\lambda+\varepsilon_\theta\), gives
\begin{equation}
    r_\theta(t)
    =
    (1-m_\theta)\,\frac{\theta+\lambda}{\theta+\lambda+\varepsilon_\theta}\,
    \bigl(1-e^{-(\theta+\lambda+\varepsilon_\theta)t}\bigr)
    +(\theta+\lambda)\int h_{-\nu,t}\,d\omega_\theta^{\rm rest}.
    \label{eq:appendix-rate-split}
\end{equation}

\emph{Step 4: the sandwich.} The first term of \eqref{eq:appendix-rate-split}
is a product of three factors in \([0,1]\), so
\[
    1-m_\theta-\frac{\varepsilon_\theta}{\theta}-e^{-\theta t}
    \le
    (1-m_\theta)\,\frac{\theta+\lambda}{\theta+\lambda+\varepsilon_\theta}\,
    \bigl(1-e^{-(\theta+\lambda+\varepsilon_\theta)t}\bigr)
    \le
    1 .
\]
The second term is nonnegative, and on the carrier \([a_-,\infty)\) of
\(\omega_\theta^{\rm rest}\) the filter is bounded by
\[
    0\le h_{-\nu,t}(x)
    =\int_0^te^{-(x-\nu)s}\,ds
    \le\int_0^te^{(\nu-a_-)s}\,ds
    \le t\,e^{(\nu-a_-)t},
    \qquad x\ge a_-,
\]
so, since \(\omega_\theta^{\rm rest}\) has mass \(m_\theta\), the second term
is at most \((\theta+\lambda)m_\theta te^{(\nu-a_-)t}\). Hence, for every
\(t>0\),
\begin{equation}
    -\bigl(m_\theta+\varepsilon_\theta/\theta+e^{-\theta t}\bigr)
    \le
    r_\theta(t)-1
    \le
    (\theta+\lambda)\,m_\theta\,t\,e^{(\nu-a_-)t},
    \label{eq:appendix-rate-sandwich}
\end{equation}
which is \eqref{eq:rate-sandwich}.

\emph{Step 5: rates.} Let now \(\bar h\le\mu_0\) and \(\zeta\le1/4\), so that
every head eigenvalue has \(\theta\ge4\mu_0\) and, by
Lemma~\ref{lem:tail-fold}, \(\nu-a_-\le3\mu_0\). The same lemma bounds the
two defects in \eqref{eq:appendix-rate-sandwich}: since
\(\lambda/\theta\le\tfrac14\),
\[
    m_\theta+\frac{\varepsilon_\theta}{\theta}
    \le\frac{112}{9}\Bigl(\frac{\mu_0}{\theta}\Bigr)^2
    \le13\zeta^2,
    \qquad
    (\theta+\lambda)\,m_\theta\,t
    \le\frac54\cdot\frac{64}{9}\,\frac{\mu_0^2}{\theta}\,t
    \le9\zeta^2\,\theta_{\min}t .
\]
At the stopping time \(\theta_{\min}t=2\log(1/\zeta)\),
\[
    e^{-\theta t}\le e^{-\theta_{\min}t}=\zeta^2,
    \qquad
    (\nu-a_-)t\le3\mu_0t=6\zeta\log(1/\zeta),
\]
and \eqref{eq:appendix-rate-sandwich} gives
\[
    \sup_\theta|r_\theta(t)-1|
    \le
    14\zeta^2+18\zeta^2\log(1/\zeta)\,e^{6\zeta\log(1/\zeta)}
    =:
    \delta_\zeta ,
\]
which is the explicit constant of part (iii), of order
\(\zeta^2\log(1/\zeta)\). Finally, when \(\delta_\zeta<1\),
\[
    \operatorname{Var}_w(r)\le\mathbb E_w(r-1)^2\le\delta_\zeta^2,
    \qquad
    \mathbb E_wr^2\ge(1-\delta_\zeta)^2,
\]
and Proposition~\ref{prop:mean-shape} gives \eqref{eq:rate-ft}.

\emph{Step 6: expected ray loss.} Column-sign symmetry makes \(\mathbb EM\)
exactly diagonal in the eigenbasis of \(H_d\) for every finite \(d\), so a
source on the head has no mean leakage into the rest of the spectrum. Put
\(A=H_d+\lambda I\), normalize \(\xi_d=A^{-1/2}g\) to unit norm and put
\(u_d=A^{1/2}MA^{1/2}\xi_d\). The Gaussian bounds give
\(\sup_d\mathbb E\|S\|^4<\infty\), and Proposition~\ref{prop:removable} gives
\[
    \|u_d\|\le\|A\|\,te^{\nu t}\|S\|^2,
    \qquad\text{hence}\qquad
    \sup_d\mathbb E\|u_d\|^2<\infty .
\]
Moreover
\[
    \|\mathbb Eu_d\|^2\longrightarrow\sum_jw_jr_{\theta_j}(t)^2>0,
\]
because every \(L_\theta(\nu,t)\) is positive, so the variance ratio
\(\omega_d=\mathbb E\|u_d-\mathbb Eu_d\|^2/\|\mathbb Eu_d\|^2\) of
Theorem~\ref{thm:calibrated-workers} (not the lifted measure) is eventually
bounded. The two-sided bound of that theorem and the convergence of the
mean-direction loss,
\[
    |\mathbb ER_{d,q}-R_{d,\infty}|\le\frac{6\omega_d}{q},
    \qquad
    R_{d,\infty}\longrightarrow R_{\infty,\FT}(\nu,t),
\]
give the convergence for every \(q(d)\to\infty\). This variance bound is
numerically loose and gives no useful value of \(q\).
\end{proof}

Each side of \eqref{eq:appendix-rate-sandwich} drops one of two terms of
opposite signs, the mass defect and the remainder, which partly cancel at
moderate \(\zeta\). The passage to \eqref{eq:rate-ft} further bounds a
variance by a squared sup norm and uses the crude constants of
Lemma~\ref{lem:tail-fold}. The theorem is therefore a rate statement: with
these constants \eqref{eq:rate-ft} falls below \eqref{eq:rate-endpoint} only
for \(\zeta\) of the order of \(10^{-3}\) on the sources of
Appendix~\ref{app:general-tail}, which reports the exact limiting values.

\subsection{Sources with tail energy}

\begin{corollary}[Source with tail energy]
\label{cor:tail-energy}
In the setting of Theorem~\ref{thm:rate-separation}, let the source put
Newton-energy weight \(1-\rho_T\) on the head, with conditional weights \(w\),
and \(\rho_T<1\) on finitely many eigenvalues \(h\le\mu_0\). If
\(4\zeta\log(1/\zeta)e^{6\zeta\log(1/\zeta)}\le1\), which holds for
\(\zeta\le0.036\) and implies \(\delta_\zeta<1\), then
\[
    R_{\infty,\FT}(\nu,t)
    \le
    \frac{\delta_\zeta^2+\rho_T}{(1-\rho_T)(1-\delta_\zeta)^2},
    \qquad
    \inf_{\kappa>\mu_0}J_{\mathrm{end}}(\kappa)
    \ge
    (1-\rho_T)(1-\rho)^2\zeta^2V .
\]
The separation persists when \(\rho_T\) is small relative to \(\zeta^2\).
\end{corollary}

\begin{proof}
\emph{Tail responses stay in \([0,1]\).} For \(h\le\mu_0\) the measure
\(\omega_h\) is a probability measure carried by \([a_-,\infty)\)
(Lemma~\ref{lem:spike-measure}), so the filter bound of Step~4 in the proof
of Theorem~\ref{thm:rate-separation} gives
\[
    0\le r_h(t)
    \le(h+\lambda)\,t\,e^{(\nu-a_-)t}
    \le2\mu_0t\,e^{3\mu_0t}
    =4\zeta\log(1/\zeta)\,e^{6\zeta\log(1/\zeta)}
    \le1,
\]
hence \(|r_h(t)-1|\le1\) on the tail, while \(|r_\theta(t)-1|\le\delta_\zeta\)
on the head by the theorem.

\emph{Finite time.} Splitting the source into a head part of weight
\(1-\rho_T\) and a tail part of weight \(\rho_T\),
\[
    \operatorname{Var}(r)\le\mathbb E(r-1)^2\le(1-\rho_T)\delta_\zeta^2+\rho_T,
    \qquad
    \mathbb Er^2\ge(1-\rho_T)(1-\delta_\zeta)^2,
\]
and the ratio of the two bounds is the first claim.

\emph{Endpoints.} Proposition~\ref{prop:negative-endpoint-floor} applies to
the full source, all endpoint responses at \(\kappa=\mu_0\) are at most one,
and the variance of a mixture is at least the weighted variance within the
head, so
\[
    \inf_{\kappa>\mu_0}J_{\mathrm{end}}(\kappa)
    \ge\operatorname{Var}(r_0)
    \ge(1-\rho_T)\operatorname{Var}_w(r_0)
    \ge(1-\rho_T)(1-\rho)^2\zeta^2V ,
\]
the last step being Step~1 of the proof of Theorem~\ref{thm:rate-separation}.
\end{proof}

\subsection{Negative-endpoint safety and limit boundaries}
\label{app:negative-safety}

A fixed negative endpoint may approach a random finite-dimensional
eigenvalue. To define a safe fixed policy, choose a denominator margin
\(\eta>0\) and use the negative endpoint only when
\[
    \lambda_{\min}(B)+\alpha\ge\eta.
\]
Otherwise, use the positive shift \(\lambda\) as a fallback. The resulting worker
operator is positive semidefinite and satisfies
\[
    \|M\|
    \le
    \max\{\eta^{-1},\lambda^{-1}\}\|S\|^2.
\]
For a fixed shift \(\alpha>-a_-\) and a margin \(\eta<a_-+\alpha\), the
fallback probability vanishes, because
\(\lambda_{\min}(B)\to a_-\) almost surely by
Theorem~\ref{thm:lejeune-import}(ii). On the safe event the bilinear forms of
the guarded operator converge almost surely to those of
\((H+\kappa(\alpha)I)^{-1}\) by the same theorem, and the norm bound with
\(\sup_d\mathbb E\|S\|^4<\infty\) makes them uniformly integrable, so the
guarded mean converges to the stable endpoint equivalent.

This argument applies to each fixed safe endpoint. It is not uniform over
shifts approaching the random edge and does not cover a shift selected on
the assessment pool. In particular, for every finite Gaussian sketch and
fixed \(\nu>0\),
\[
    \Pr\{\lambda_{\min}(B)\le\nu\}>0.
\]
Consequently, an all-workers-safe event can vanish as \(q\to\infty\) unless
one controls the tail probability or specifies a worker-local fallback.

\subsection{Scope of the rate-separation theorem}
\label{app:rate-scope}

Parts (i)--(ii) of Theorem~\ref{thm:rate-separation} apply to outlying heads
over tails satisfying (G1)--(G3). Its explicit rate in part (iii) also uses
\(\bar h\le\mu_0\) and \(\zeta\le1/4\). Extensions beyond these results
include:

\begin{itemize}[leftmargin=*,itemsep=1pt,topsep=2pt]
    \item fixed \(m\) with \(d\to\infty\), measured in
    Appendix~\ref{app:fixed-m};
    \item tails whose nonzero eigenvalues are not bounded away from zero,
    such as an infinite power law, for which the imported equivalent is not
    available;
    \item explicit rates for a head close to the spread of the sketched tail
    (\(\zeta>1/4\)), where part (ii) still holds; a head whose size grows with
    \(d\); a regularization above the fold, where a stable endpoint
    reaches the target;
    \item sharp constants: the explicit bound \eqref{eq:rate-ft} is below one
    for \(\zeta<0.057\) and falls below the endpoint bound
    \eqref{eq:rate-endpoint} only for \(\zeta\) of the order of \(10^{-3}\);
    \item filters selected adaptively on the assessment workers, covered
    on quadratics when a reference pair fixed in advance stays among the
    candidates (Proposition~\ref{prop:retained-reference});
    \item unrestricted exposure-capped policies without fallback analysis;
    \item a uniform finite-dimensional comparison over near-edge shifts; or
    \item distributed wall-clock complexity.
\end{itemize}

The theorem concerns limiting mean responses. The experiments of
Appendix~\ref{app:experiments} check the limit against finite sketches and
report exact limiting values, starting with the two-spike instance of
Section~\ref{sec:spiked-experiment}.

\subsection{Sources beyond the head}
\label{app:beyond-head}

This subsection proves Proposition~\ref{prop:any-source} and a stronger
statement for sources in a low band of the tail. Throughout, (G1)--(G3)
hold and the sketch has iid \(N(0,1/m)\) entries. For \(h\ge0\),
Lemma~\ref{lem:spike-measure} gives a probability measure \(\omega_h\) on
\([a_-,\infty)\) with Stieltjes transform \(v/(1+hv)\); write
\[
    L_h(-\alpha,t)=\int h_{\alpha,t}(x)\,d\omega_h(x),
    \qquad
    r(h)=(h+\lambda)L_h(-\alpha,t),
\]
and, for a probability law \(w\) and a positive function \(f\) on its
support, \(J_w(f)=1-(\mathbb E_wf)^2/\mathbb E_wf^2=\min_c\mathbb E_w(1-cf)^2\).
With \(X(h)=(h+\lambda)/(h+\mu_0)\), Proposition~\ref{prop:threshold}(ii) gives
\(\inf_{\kappa>\mu_0}J_{\rm end}(\kappa)=J_{\rm end}(\mu_0)=J_w(X)\).

\paragraph{Limits for general sources.} Let the Newton-energy weights \(w_d\)
of the Hessian sequence converge weakly to a compactly supported law \(w\),
and fix \((\alpha,t)\). By Gaussian sign symmetry the mean worker operator is
diagonal in the eigenbasis of \(H_d\); by Lemma~\ref{lem:spike-measure} its
diagonal entry at an eigenvalue \(h_{d,i}\to h\) converges to
\(L_h(-\alpha,t)\); and \(h\mapsto\omega_h\) is weakly continuous while the
filter is bounded and continuous on the support, so \(h\mapsto L_h\) is
continuous and the convergence is uniform on compact sets. Both
energy-weighted moments of the responses therefore converge, and the
mean-direction loss converges to \(J_w(r)\). The dimension limit is taken
first, at each fixed pair, and \(t\) grows afterwards.

\begin{proposition}[Tail-band sources]
\label{prop:tail-band}
Let \(0<\lambda<\mu_0/2\), let \(w\) be a source law on
\([0,\mu_0-2\lambda]\) that is not a point mass, and fix \(\alpha<-a_-\). Then
\[
    \lim_{t\to\infty}J_w\bigl(r(\alpha,t)\bigr)=J_w(r_e),
    \qquad
    r_e(h)=(h+\lambda)(1+h/\mu_0)^{-2},
\]
and \(J_w(r_e)<J_{\rm end}(\mu_0)\). Hence for every large enough finite
\(t\), FT at \((\alpha,t)\) has a smaller limiting mean-direction loss than
every stable endpoint.
\end{proposition}

\begin{lemma}[Tilting a monotone response]
\label{lem:tilt}
Let \(I\) be a compact interval, \(X\) continuous, positive and strictly
increasing on \(I\), \(s\) positive and strictly decreasing on \(I\), and
\(Y=sX\) nondecreasing on \(I\). If \(w\) is a probability law on \(I\) that
is not a point mass, then \(J_w(Y)<J_w(X)\).
\end{lemma}

\begin{proof}
Let \(c^*=\mathbb E_wX/\mathbb E_wX^2\), so \(J_w(X)=\mathbb E_w(1-c^*X)^2\) and
\(\mathbb E_w[(1-c^*X)X]=0\). Since \(X>0\) is strictly increasing and \(w\) is
not a point mass, \(1-c^*X\) is positive on a set of positive \(w\)-measure
and negative on another, so there are \(h_1<h_2\) with
\(c^*X(h_1)<1<c^*X(h_2)\), and by continuity some \(h^*\in(h_1,h_2)\) with
\(c^*X(h^*)=1\). Put \(c'=c^*/s(h^*)\), so \(c'Y(h^*)=1\). For \(h<h^*\),
\(Y(h)\le Y(h^*)\) and \(s(h)>s(h^*)\) give \(0\le1-c'Y(h)<1-c^*X(h)\); for
\(h>h^*\), likewise \(0\le c'Y(h)-1<c^*X(h)-1\). Thus
\((1-c'Y)^2<(1-c^*X)^2\) at every \(h\ne h^*\), and \(w(I\setminus\{h^*\})>0\)
because \(w\) is not a point mass. Hence
\(J_w(Y)\le\mathbb E_w(1-c'Y)^2<\mathbb E_w(1-c^*X)^2=J_w(X)\).
\end{proof}

\begin{lemma}[Responses past the edge]
\label{lem:edge-limit}
Fix \(\alpha<-a_-\) and put \(\beta=-\alpha-a_->0\). Then, uniformly for \(h\)
in compact subsets of \([0,\infty)\),
\[
    L_h(-\alpha,t)
    =
    \frac{C_e\,\Gamma(3/2)}{\beta}\,(1+h/\mu_0)^{-2}\,e^{\beta t}t^{-3/2}
    \bigl(1+o(1)\bigr),
    \qquad
    C_e=\frac{1}{\pi\sqrt{\mu_0^3\{1-D_3(\mu_0)\}}}.
\]
In particular \(L_h/L_0\to(1+h/\mu_0)^{-2}\).
\end{lemma}

\begin{proof}
By Lemma~\ref{lem:spike-measure}, \(\omega_h\) has no mass below \(a_-\), and
\(\int d\omega_h(x)/(x-a_-)=v(a_-)/\{1+hv(a_-)\}=1/(h+\mu_0)\) is finite, so
\(\omega_h\) has no atom at \(a_-\). By~\eqref{eq:appendix-Z-derivatives},
\(Z'(1/\mu_0)=0\), and differentiating once more gives
\(Z''(1/\mu_0)=-2\mu_0^3\{1-D_3(\mu_0)\}<0\), so inverting \(Z\) near \(1/\mu_0\)
gives \(\operatorname{Im}v(a_-+y+i0)=\sqrt{y/[\mu_0^3\{1-D_3(\mu_0)\}]}\,\{1+o(1)\}\)
as \(y\downarrow0\); the boundary values \(v(x+i0)\) exist and are continuous
for \(x>0\) \citep{silverstein1995analysis}. With
\(\operatorname{Im}\{v/(1+hv)\}=\operatorname{Im}v/|1+hv|^2\) and
\(v(a_-)=1/\mu_0\), the density of \(\omega_h\) at \(a_-+y\) is
\(C_e(1+h/\mu_0)^{-2}\sqrt y\,\{1+o(1)\}\), uniformly on compact \(h\)-sets.
On \([a_-,a_-+\delta]\) with \(\delta<\beta\), write
\(h_{\alpha,t}(a_-+y)=\{e^{(\beta-y)t}-1\}/(\beta-y)\); the substitution
\(y=u/t\) and dominated convergence with the dominator \(Ke^{-u}\sqrt u\)
give the stated leading term, and the bounded part \(-1/(\beta-y)\) is of
smaller order. For \(x\ge a_-+\delta\) the filter is at most
\(te^{(\beta-\delta)t}\) and \(\omega_h\) has mass one, which covers every
remaining bulk or atom contribution.
\end{proof}

\begin{proof}[Proof of Proposition~\ref{prop:tail-band}]
\(J_w\) is invariant under scaling, and by Lemma~\ref{lem:edge-limit} the
normalized response \(r/L_0\) converges to \(r_e\) uniformly on the band, with
\(\mathbb E_wr_e^2>0\); this gives the limit. For the inequality, apply
Lemma~\ref{lem:tilt} on \(I=[0,\mu_0-2\lambda]\) with \(X\), which is strictly
increasing because \(\mu_0>\lambda\); \(s=r_e/X=\mu_0/(1+h/\mu_0)\), which is
strictly decreasing; and \(Y=r_e\), which is nondecreasing on \(I\) because
\((\log r_e)'(h)=1/(h+\lambda)-2/(h+\mu_0)\ge0\) exactly when
\(h\le\mu_0-2\lambda\). Then \(J_w(r_e)<J_w(X)=J_{\rm end}(\mu_0)\), and the
limit gives the last claim.
\end{proof}

\begin{proof}[Proof of Proposition~\ref{prop:any-source}]
\emph{A Laplace representation.} Let
\(k_h(s)=\int e^{-s(x-a_-)}\,d\omega_h(x)\). Tonelli's theorem gives
\(\int_0^\infty k_h(s)\,ds=\int d\omega_h(x)/(x-a_-)=1/(h+\mu_0)\). For
\(\alpha_t=-a_--1/t\), \(h_{\alpha_t,t}(x)=\int_0^te^{s/t}e^{-s(x-a_-)}\,ds\),
so
\[
    L_h(-\alpha_t,t)-\frac{1}{h+\mu_0}
    =
    \int_0^t(e^{s/t}-1)\,k_h(s)\,ds-\int_t^\infty k_h(s)\,ds .
\]
\emph{Asymptotics.} The edge density in the proof of
Lemma~\ref{lem:edge-limit} gives \(k_h(s)=A_hs^{-3/2}\{1+o(1)\}\) as
\(s\to\infty\), with \(A_h=C_e\Gamma(3/2)(1+h/\mu_0)^{-2}\), and
\(k_h(s)\le K(1+s)^{-3/2}\) for a constant \(K\), uniformly on compact \(h\)-sets; atoms above the
bulk contribute exponentially small terms. The substitution \(s=tu\) and
dominated convergence, with the dominators \((e^u-1)u^{-3/2}\) on \((0,1)\)
and \(u^{-3/2}\) on \((1,\infty)\), give
\[
    \sqrt t\Bigl\{L_h(-\alpha_t,t)-\frac1{h+\mu_0}\Bigr\}\to A_h\,\mathsf H,
    \qquad
    \mathsf H=\int_0^1\frac{e^u-1}{u^{3/2}}\,du-2\approx0.414,
\]
uniformly in \(h\), and \(\mathsf H>0\) because \(e^u-1>u\).

\emph{An endpoint below the fold.} Hence \(r=X+\varepsilon Y+o(\varepsilon)\)
uniformly on the support, with
\(\varepsilon=C_e\Gamma(3/2)\mathsf H\,t^{-1/2}\) and
\(Y(h)=(h+\lambda)(1+h/\mu_0)^{-2}\). Since \(r_\kappa(h)=(h+\lambda)/(h+\kappa)\)
has \(\partial_\kappa r_\kappa|_{\kappa=\mu_0}=-Y/\mu_0^2\), to first order FT
acts like the endpoint response with \(\kappa=\mu_0-\varepsilon\mu_0^2\),
below the fold.

\emph{The loss decreases.} With \(m_j=\mathbb E_wr_\kappa^j\) and
\(\partial_\kappa r_\kappa=-r_\kappa(1-r_\kappa)/(\kappa-\lambda)\),
\[
    J_{\rm end}'(\kappa)=\frac{2m_1(m_1m_3-m_2^2)}{(\kappa-\lambda)\,m_2^2}>0
\]
at \(\kappa=\mu_0>\lambda\), by the strict Cauchy--Schwarz inequality, since
\(r_\kappa\) is strictly monotone in \(h\) and \(w\) is not a point mass. As
\(J_w\) is smooth in the moments and \(r\) is bounded away from zero on the
support,
\(J_w(r(\alpha_t,t))=J_{\rm end}(\mu_0)-\varepsilon\mu_0^2J_{\rm end}'(\mu_0)+o(\varepsilon)\),
which is the expansion with
\(c_w=C\mu_0^2J_{\rm end}'(\mu_0)\) and \(C=C_e\Gamma(3/2)\mathsf H\).

\emph{A fixed fraction of the floor.} Let \(X=r_{\mu_0}\), so that
\(X\ge\psi\) on the support of \(w\) and \(X<1\). With the tilted law
\(d\nu=X\,dw/m_1\), \(m_1m_3-m_2^2=m_1^2\operatorname{Var}_\nu(X)\), and
\(\operatorname{Var}_\nu(X)=\min_c\mathbb E_w[(X/m_1)(X-c)^2]\ge
(\psi/m_1)\operatorname{Var}_w(X)\). Since
\(\operatorname{Var}_w(X)=m_2J_{\rm end}(\mu_0)\),
\[
    J_{\rm end}'(\mu_0)\ge
    \frac{2\psi\,\{1-J_{\rm end}(\mu_0)\}\,J_{\rm end}(\mu_0)}{\mu_0-\lambda},
\]
and the Kantorovich inequality for \(X\in[\psi,1]\) gives
\(1-J_{\rm end}(\mu_0)=m_1^2/m_2\ge4\psi/(1+\psi)^2\). Hence
\(c_w=C\mu_0^2J_{\rm end}'(\mu_0)\ge\varphi\,J_{\rm end}(\mu_0)\), which is positive
because \(J_{\rm end}(\mu_0)>0\) for a source that is not a point mass.

\emph{The scale-free bound.} With \(C_e\) from Lemma~\ref{lem:edge-limit},
\(8C\mu_0^{3/2}=\bar c/\sqrt{1-D_3(\mu_0)}\) with
\(\bar c=8\Gamma(3/2)\mathsf H/\pi\approx0.934\), so
\[
    \varphi\,t^{-1/2}
    =\frac{\bar c\,\mu_0}{(\mu_0-\lambda)\sqrt{1-D_3(\mu_0)}}\,
    \frac{\psi^2}{(1+\psi)^2}\,(\mu_0t)^{-1/2}
    \ge0.23\,\psi^2(\mu_0t)^{-1/2},
\]
because \(\mu_0/(\mu_0-\lambda)>1\), \(0\le D_3(\mu_0)<D_2(\mu_0)=1\),
\((1+\psi)^2<4\) and \(\bar c/4>0.23\).
\end{proof}

\paragraph{Remarks.} In Proposition~\ref{prop:any-source}, \(\psi\) is close to one
when the gradient lies well above \(\mu_0\) and decreases to \(\lambda/\mu_0\) as
\(h_{\min}\) goes to zero, and the constant \(C\) is set by the square-root lower
edge of the sketched spectrum (Lemma~\ref{lem:edge-limit}). Along the pair
\(\alpha_t\) the stopping time sets a trade-off: a larger \(t\) brings the pair
closer to the boundary endpoint and shrinks the gain \(c_wt^{-1/2}\), while a
smaller \(t\) takes the response away from that endpoint.
Proposition~\ref{prop:tail-band} shows that a shift held fixed past the edge
keeps the gain as \(t\) grows for sources in its band, because the flatter
response \(r_e\) replaces the endpoint's. Both propositions compare limiting mean-direction losses
of a fixed pair with the stable-endpoint infimum.
Exposure is measured here from the limiting edge \(a_-\); the implementation
measures it from the smallest realized worker eigenvalue and caps it at 12.
For a fixed shift past the edge, the exposure and the amplification
bound~\eqref{eq:exposure-bound} grow with \(t\). We checked the expansion of
Proposition~\ref{prop:any-source} with two tail levels, \(\gamma=4\) and
\(\lambda=\mu_0/2\), where the band of Proposition~\ref{prop:tail-band}
reduces to a point. At \(t=10^4\), \(\sqrt t\{J_{\rm end}(\mu_0)-J_w(r)\}\) is \(0.0040\)
for a tail-only source and \(0.0086\) for a source with \(40\%\) of its energy
on a head direction; the predicted \(c_w\) are \(0.0043\) and \(0.0090\).
Both sources have \(h_{\min}=1\), so \(\psi=0.65\) and the bound of
Proposition~\ref{prop:any-source} gives \(c_w\ge\varphi\,J_{\rm end}(\mu_0)\) with \(\varphi\approx0.30\),
against the exact ratios \(c_w/J_{\rm end}(\mu_0)=0.34\) and \(0.36\). Along
the pair \(\alpha_t=-a_--1/t\) (here \(\mu_0\approx2.27\)), at the tested times \(t\in\{10,30,100,300,10^3,3\cdot10^3,10^4\}\), FT is above the floor
at \(t=10\) for both sources and at \(t=30\) for the tail-only one, below it for
every \(t\ge100\), and gains most at \(t=300\) and \(t=100\), by \(1.2\%\) and
\(2.1\%\) of the floor. On
the spectra of Appendix~\ref{app:power-law-head} with the head removed from
the source and \(8{,}192\) workers, the best stable endpoint's response varies
\(4.8\) to \(6.6\) times across the tail and FT's \(1.4\) to \(2.5\) times.
For the same tail-only gradients we computed the mean-direction losses on an
analog of the experiment's grid with exposure at most 12. In the finite-size
version that keeps the six head eigenvalues, which has the experiment's fold
and \(\lambda=\mu_0/4\), the best pair is \(2.4\) to \(3.8\) times below the
floor. In the proportional limit, where the head becomes vanishing spikes and
\(\lambda/\mu_0\) is \(0.29\) to \(0.36\), it is \(3.3\) to \(9.7\) times below
the floor. The best pair lies past the edge in every case.

\section{Algorithm and Resource Model}
\label{app:algorithm}

\subsection{Access model}

Workers access the same objective and Hessian--vector product oracle
\(v\mapsto Hv\). This is a shared-objective model rather than a data-sharded
local-Hessian model; a data-sharded implementation would need additional
communication to evaluate global HVPs. The
strict local-cap experiments fix \(m=16\) while increasing \(q\), and do not
retain an unrestricted \(qm\)-column basis at the server.

\subsection{Worker and server algorithms}

Algorithms~\ref{alg:worker-ft} and~\ref{alg:server-ft} give one outer round
as implemented. The candidate grid depends on two pooled summaries of the
current sketches, so each round has a summary stage, in which every worker
sends the \(m\) eigenvalues of its sketched Hessian, before the candidate
stage. The safety check, the probes and any refresh act in the current
round, before the direction is selected.

Near \(b+\alpha=0\), the filter is evaluated as
\(-\operatorname{expm1}(-(b+\alpha)t)/(b+\alpha)\), with limiting value
\(t\), to retain numerical accuracy.

\begin{algorithm}[t]
\caption{Worker \(j\): finite-time sketched directions}
\label{alg:worker-ft}
\begin{algorithmic}[1]
    \Require gradient \(g\), HVP oracle \(v\mapsto Hv\), sketch size \(m\)
    \State Draw \(S_j\in\mathbb R^{m\times d}\) with iid
    \(\mathcal N(0,1/m)\) entries
    \State Compute \(K_j=HS_j^\top\) with \(m\) HVPs and form \(B_j=S_jK_j\)
    \State Diagonalize
    \(B_j=U_j\operatorname{diag}(b_{j,i})U_j^\top\); cache
    \(L_j=S_j^\top U_j\) and \(\widetilde K_j=K_jU_j\)
    \State Send the eigenvalues \(\{b_{j,i}\}_{i\le m}\) to the server
    \Comment{summary stage}
    \State Receive a candidate set \(\mathcal C\) of pairs \((\alpha,t)\)
    \For{each \((\alpha,t)\in\mathcal C\)}
        \State \(a_j\gets
        (h_{\alpha,t}(b_{j,1}),\ldots,h_{\alpha,t}(b_{j,m}))^\top\)
        \State \(D_j(\alpha,t)\gets
        L_j\operatorname{diag}(a_j)L_j^\top g\) and
        \(HD_j(\alpha,t)\gets
        \widetilde K_j\operatorname{diag}(a_j)L_j^\top g\)
        \State Send \(D_j(\alpha,t)\) and \(HD_j(\alpha,t)\) to the server
        \Comment{candidate stage}
    \EndFor
\end{algorithmic}
\end{algorithm}

\begin{algorithm}[t]
\caption{Server: calibrated finite-time sketched Newton under one policy
(retune, safety reuse or quality-aware reuse)}
\label{alg:server-ft}
\begin{algorithmic}[1]
    \Require \(x_0\), \(q\) workers, grid rule \(\mathcal G(b_{\min},r_{\rm med})\) of
    Section~\ref{app:grid}, exposure cap \(E_{\max}\), policy
    \For{\(k=0,1,2,\ldots\)}
        \State \(g_k\gets\nabla F(x_k)\); broadcast \(g_k\); workers run
        lines 1--4 of Algorithm~\ref{alg:worker-ft} on fresh sketches
        \State \(b_{\min}\gets\min_{j,i}b_{j,i}\) and
        \(r_{\rm med}\gets\max\{\operatorname{median}_{j,i}b_{j,i},\lambda,10^{-12}\}\)
        \If{\(k=0\), or the policy is retune, or the stored pair
        \((\alpha,t)\) has exposure \(t[-b_{\min}-\alpha]_+>E_{\max}\)}
            \State \(\mathcal C\gets\mathcal G(b_{\min},r_{\rm med})\)
            \Comment{full grid; the last case is a safety refresh}
        \ElsIf{the policy is safety reuse}
            \State \(\mathcal C\gets\{(\alpha,t)\}\)
        \Else \Comment{quality-aware reuse}
            \State \(\mathcal C\gets\mathcal P\), the stored pair and its
            probes \((\alpha,t/2)\), \((\alpha,2t)\),
            \((\alpha\pm r_{\rm med}/4,t)\) and \((\lambda,1/r_{\rm med})\)
        \EndIf
        \State Broadcast \(\mathcal C\); average the returned directions,
        \(\overline D=q^{-1}\sum_jD_j\) and
        \(H\overline D=q^{-1}\sum_jHD_j\), for each candidate
        \State Score each candidate by \(Q(c_Q\overline D)\) with
        \(c_Q=[g_k^\top\overline D]_+/
        \{\overline D^\top(H\overline D+\lambda\overline D)\}\), or
        \(c_Q=1\) for FT without \(c_Q\)
        \If{this round evaluated \(\mathcal P\), and either the stored pair is invalid or
        the best feasible probe improves its score by more than \(10\%\) of its absolute value}
            \State Repeat the last two steps with
            \(\mathcal C\gets\mathcal G(b_{\min},r_{\rm med})\cup\mathcal P\), so that
            the scored probes stay eligible
            \Comment{quality refresh}
        \EndIf
        \State Select the candidate \((\alpha_k,t_k)\) with the smallest
        score among those with exposure at most \(E_{\max}\), and store it
        \State \(x_{k+1}\gets x_k-s\,c_Q\overline D(\alpha_k,t_k)\), with
        Armijo backtracking on \(F\) from \(s=1\)
    \EndFor
\end{algorithmic}
\end{algorithm}

\subsection{Candidate grid and reuse}
\label{app:grid}

Let \(b_{\min}\) be the smallest eigenvalue among the current worker small
matrices, and let
\(r_{\rm med}=\max\{\operatorname{median}_{j,i}(b_{j,i}),\lambda,10^{-12}\}\), the median
taken over the eigenvalues of all current workers. The sampled-covariance,
corn and power-law-tail head studies use 25 geometrically spaced stopping times
in \([0.03/r_{\rm med},128/r_{\rm med}]\), the nonnegative
shifts \(\{0,\lambda,0.1r_{\rm med},r_{\rm med},10r_{\rm med}\}\), and negative shifts parameterized through
the exposure \(E(\alpha,t)=t[-b_{\min}-\alpha]_+\in\{0,1.5,3,4.5,6,9,12\}\),
that is \(\alpha=-b_{\min}-E/t\). This gives at most 300 candidates with
\(E_{\max}=12\), for both retuning and reuse. The nonlinear,
broad-source fixed-Hessian and UCI studies use the 90-candidate
grid: nine times in \([0.03/r_{\rm med},16/r_{\rm med}]\), the same five nonnegative shifts,
and exposures through six. Duplicate and above-cap candidates are removed.

Full retuning scores this grid at every round. Safety reuse scores it at the
first round and keeps the selected pair while its exposure on the current
pool stays within the cap; otherwise the grid is refreshed in that round.
Between full searches, quality-aware reuse scores at most six candidates per round
(Algorithm~\ref{alg:server-ft}); probe times are clipped to the study's search interval,
duplicates and probes above the cap are removed, and every probe, duplicate
evaluation and candidate transmission is charged. Quality-aware reuse keeps the
previous shift and time, probes five nearby candidates, and searches the full
grid again when a probe improves the model score by more than \(10\%\) or the
stored pair exceeds the exposure cap. Full retuning and reuse are
same-pool adaptive procedures (Appendix~\ref{app:assumptions}).

\subsection{Calibration and line search}

The calibration \(c_Q\) and the step rules are those of Section~\ref{sec:method}
and Table~\ref{tab:methods}; Appendix~\ref{app:reproducibility} specifies the
Armijo backtracking.

\subsection{Methods compared}
\label{app:baselines}

The reference procedures retain their prescribed direction and step rules;
the two matched controls isolate finite stopping and outer calibration
(Section~\ref{sec:method}).

\paragraph{RZP, limited \(m\).}
The debiased sketch of \citet{romanov2025newton} at the same local
sketch size as FT. Each worker solves
\(\hat s(-\hat\lambda)=1/\lambda\) for a shift
\(\hat\lambda\in[5\lambda/12,\lambda]\), where
\(\hat s(-a)=m^{-1}\sum_i(b_{j,i}+a)^{-1}\) (their Algorithm~2).
As in that algorithm, a worker returns the fallback
\(\hat\lambda=5\lambda/12\) when \(\hat s(0)\le1/\lambda\); we use the same
value when the interval contains no root. At \(m=16\) every worker returns the fallback
at every round of every closed loop reported here. The step is their
backtracking line search (their Algorithm~3).

\paragraph{RZP, adaptive.}
\label{app:adaptive-rzp}
The code also implements their Algorithm~1, which doubles \(m\) until
\(\hat s(-5\lambda/12)>1/\lambda\) and then applies Algorithm~2 on an
independent sketch; all attempts are charged. Its resource-relaxed
comparisons are available with the code.

\paragraph{Undebiased endpoint.}
The fixed endpoint with local shift \(\alpha=\lambda\), with
backtracking from step one and halving as in the experiments of
\citet{derezinski2020debiasing}; the sufficient-decrease constant is the
\(10^{-4}\) used for every sketched method here.

\paragraph{Tuned stable endpoint.}
Our extension of the endpoint family to the stable branch of
\citet{lejeune2024asymptotics}: the best of 65 positive shifts and 65
admissible negative shifts \(\alpha=-b_{\min}+\delta\), with
\(\delta>0\) on a geometric grid so that every current worker
denominator stays positive. It scores 130 candidates per full search
and is calibrated by \(c_Q\) like FT,
which isolates finite stopping from shift tuning and common rescaling.

\paragraph{L-BFGS.}
SciPy L-BFGS-B \citep{liu1989lbfgs} without bounds, with ten correction
pairs and its own line search, one worker, no HVPs and no outer scalar.
Its history holds \(20d\) numbers, within the \(2md=32d\) numbers that a
sketched worker needs at \(m=16\), so it satisfies the same memory cap.
The code records gradient calls, HVP columns and candidate traffic
separately from accepted iterations.

\subsection{Complexity and communication}
\label{app:complexity}

For \(C\) candidates, each worker performs \(m\) HVP columns to form
\(HS^\top\), one \(O(m^3)\) eigendecomposition and \(O(Cmd)\)
candidate-application work, with \(O(md)\) principal storage. If each worker
returns both \(D_j\) and \(HD_j\) for every candidate, a double-precision
communication model is \(8qd(2C+1)\) bytes per round, including one gradient
broadcast; the summary stage adds \(8qm\) bytes, which is negligible.
Each worker sends a candidate's two vectors as soon as it has formed them
(Algorithm~\ref{alg:worker-ft}), so its storage stays \(O(md)\), and the
server keeps \(2C\) running sums of length \(d\), with \(O(qCd)\) additions per
round.
Candidate reuse reduces application and communication costs but not the
\(m\)-HVP sketch construction.

Workers could instead send their factors \(L_j\) and \(\widetilde K_j\)
(\(2md\) numbers) and let the server apply every candidate. This is less
traffic than \(2Cd\) numbers whenever \(C>m\), as under full retuning
(\(C=300\), \(m=16\)). This exchanges communication for \(2qmd\) server
storage and \(O(Cqmd)\) serial application work. Our implementation keeps
the factors and candidate application distributed across workers. Under
parameter reuse without a full refresh, \(C\le6<m\), so sending candidate
directions has the smaller payload.

Each Armijo trial costs one objective evaluation at the server and each
round one gradient evaluation. Both are recorded for every sketched method.

\paragraph{When the search cost matters.}
Let \(\rho\) be the ratio of the rounds a competing method needs to those FT
needs, measured to a target both attain. Let \(r\) be the average number of
sequential exchanges in an FT round (two, plus one with a quality refresh)
and \(v\) the average number of length-\(d\) vectors each worker moves per
round: \(2C+1\) for FT, with \(C\) candidates scored, and two for a method
that returns one direction. With latency \(L\)
per exchange and per-worker bandwidth \(B\) bytes per second, and ignoring
computation, FT reaches the target first when
\(\rho(L+16d/B)>rL+8vd/B\). This requires \(\rho>r\) in the latency limit and
\(\rho>v/2\) in the bandwidth limit. On the 15 sampled-model runs in which RZP
reaches the target, \(\rho=6.76\) and FT uses \(3.4\) times fewer round trips;
it moves \(45\) times RZP's data under full retuning and \(13.5\) times with
quality-aware reuse, against \(54.5\) and \(12.3\) times for the tuned endpoint. The positive-shift corrections of
\citet{derezinski2020debiasing} and \citet{romanov2025newton} need \(m\) above
the effective dimension, and at \(m=16\) every RZP worker returns its fallback
shift (Appendix~\ref{app:baselines}). The like-for-like comparison for cost
is therefore the tuned stable endpoint, which uses the same sketch size,
model score and calibration as FT. The table shows how the cost grows with
the number of workers in the power-law sweep of
Appendix~\ref{app:power-law-head}. Traffic is the mean cumulative payload
through the first hit or the 100-round cap; RZP is charged its published
protocol of one gradient broadcast and one returned direction.

\begin{center}
\scriptsize
\setlength{\tabcolsep}{3pt}
\begin{tabular}{@{}lccc@{}}
\toprule
Method & Hits, \(q=256\) / \(1{,}024\) & Mean rounds & Traffic (GiB) \\
\midrule
FT, full retuning & 24/24 / 24/24 & \(31.29\to13.25\) & \(358.7\to607.6\) \\
Tuned endpoint, full retuning & 24/24 / 24/24 & \(34.71\to18.29\) & \(172.8\to364.3\) \\
RZP, limited \(m\) & 0/24 / 0/24 & \(100\to100\) & \(3.81\to15.26\) \\
\bottomrule
\end{tabular}
\end{center}

Quadrupling the worker count reduced FT's mean rounds by \(58\%\) and the
tuned endpoint's by \(47\%\). FT sent more bytes than the tuned endpoint at
both worker counts.

\paragraph{Fixed candidate grid.}
To reduce communication, the candidate grid can be built once, in round~1, and
kept for all later rounds, which then need no summary stage: that stage serves
only the grid and its exposure cap, and the candidates are tuning parameters.
We reran the sampled models and the power-law sweep at
\(q=1{,}024\) in this way, with no candidate removed for its exposure or
stability on the current workers, so that the calibrated score alone selects
the pair. The seeds and sketches are those of the per-round-grid runs, and three of
these runs were first reproduced exactly. In all 42 runs, FT with full
retuning needs the same rounds as with the per-round grid, and with
quality-aware reuse it needs as many or fewer (table below). From round~2 on,
every pair of the fixed grid is set before the current sketches are drawn and
stays among the candidates of full retuning. On a quadratic,
Proposition~\ref{prop:retained-reference}(i) therefore applies to every grid
pair without the extra candidate of Appendix~\ref{app:retained-run}, and each
step keeps the smallest bound \(B_k\) over the grid pairs. Elsewhere in the
paper the grid is rebuilt each round from the pooled eigenvalues, but on a
quadratic objective its summary stage needs no exchange of its own. The Hessian is fixed and a worker's sketch does not depend on the
iterate, so a worker can draw the next round's sketch after sending its
candidate directions and send its \(m\) eigenvalues with them, within the same
\(2md\) storage, with the same sketches and iterates under full retuning and
safety reuse. Quality-aware reuse needs the fixed grid for this, because a
refresh reuses the current sketch after scoring.

\begin{center}
\scriptsize
\setlength{\tabcolsep}{3pt}
\begin{tabular}{@{}lrrcr@{}}
\toprule
& \multicolumn{2}{c}{Mean rounds} & Runs & Round trips, \\
\cmidrule(lr){2-3}
Method & Per-round grid & Fixed grid & fewer/equal/more & fixed grid \\
\midrule
\multicolumn{5}{@{}l}{Sampled models, 18 runs} \\
FT, full retuning & \(6.56\) & \(6.56\) & 0/18/0 & \(7.56\) \\
FT, quality-aware reuse & \(6.72\) & \(6.61\) & 2/16/0 & \(7.94\) \\
Tuned endpoint, full retuning & \(22.94\) & \(24.28\) & 4/7/7 & \(25.28\) \\
\midrule
\multicolumn{5}{@{}l}{Power-law sweep, 24 runs} \\
FT, full retuning & \(13.25\) & \(13.25\) & 0/24/0 & \(14.25\) \\
FT, quality-aware reuse & \(13.58\) & \(13.33\) & 4/20/0 & \(15.12\) \\
Tuned endpoint, full retuning & \(18.29\) & \(18.21\) & 3/20/1 & \(19.21\) \\
\bottomrule
\end{tabular}
\end{center}

The table gives mean rounds to relative gap \(10^{-4}\) at \(q=1{,}024\) on the
six non-multibulk sampled models and in the power-law sweep, and the number of
runs in which the fixed grid needs fewer, equal or more rounds. Round trips of
the fixed grid count one exchange per round, one at the start and one per
quality refresh (\(0.33\) refreshes per run on the sampled models and \(0.79\)
in the power-law sweep). Every method reaches the target in all 42 runs with
both grids, and FT needs fewer rounds than the tuned endpoint with either grid;
the endpoint needs \(6\%\) more rounds with the fixed grid on the sampled
models. Without the exposure screen, FT selected a pair with exposure above 12
on the current workers in \(17\) to \(53\%\) of the later rounds, with exposures
up to \(12.6\) under full retuning and \(73.8\) under quality-aware reuse.

\section{Controlled Spectral Experiments}
\label{app:experiments}

These experiments isolate the two parts of the proposed mechanism.
The two-spike and three-tail studies test whether finite time changes
the mean response left by stable endpoints; fixed-aspect-ratio scaling
checks the proportional prediction. Appendix~\ref{app:ensemble-experiments}
then asks how many independent workers are needed to offset variance.

\subsection{Two-spike protocol}

The two-spike experiment isolates response matching on two head eigenvalues.
It uses
\[
    b=1,
    \qquad
    \gamma=\frac dm=16,
    \qquad
    (\theta_1,\theta_2)=(7.5,15),
    \qquad
    \lambda=0.75,
    \qquad
    \nu=18.
\]
Equation~\eqref{eq:appendix-fold} gives \(\mu_0=3\), \(a_-=9\) and the tail
floor \(a=16\). A flat tail has full effective rank, the regularization is
weak, \(\lambda=\mu_0/4\), and both spikes are outliers of the sketched tail
(\(m_\theta=0.38\) and \(0.08\)). This configuration instantiates parts
(i)--(ii) of Theorem~\ref{thm:rate-separation} at \(\zeta=0.4\); the
smaller-\(\zeta\) experiment below tests its rate clause. The limiting
responses are computed from the lifted
measure of Lemma~\ref{lem:spike-measure}, and at the level \(\nu=18\) they
cross at
\[
    t_*=0.2654,
\]
where FT has zero limiting mean-direction loss on the two-spike source.

Every direction is
scored by its ray loss, the loss after the best common scalar; these
experiments take no optimization step.

\subsection{Response matching and source controls}
\label{app:matching-robustness}

The stable endpoint envelope retains limiting loss
\(0.00288\), while the positive-endpoint envelope has loss \(0.0306\) in
this configuration.

The matching improvement tolerates timing error. Evaluating the saved
limiting response path at \(t/t_*\in\{0.8,0.9,1.1,1.2\}\) gives losses
\(0.00180\), \(0.00041\), \(0.00035\) and \(0.00131\), all below
\(0.00288\). Positive semidefiniteness gives the uniform worker exposure
bound \(E_j\le\nu t\), ranging from \(3.82\) to \(5.73\) at these times.
More generally, smooth responses with a positive common value at \(t_*\)
give \(R_{\infty,\mathrm{FT}}(\nu,t)=O(|t-t_*|^2)\) locally by
\eqref{eq:mean-shape}: response differences are \(O(|t-t_*|)\), their
weighted variance is quadratic, and the denominator stays positive.

Mixed sources can penalize a
head-specific filter matched in the limit, although source-specific pilot
selection may
recover an advantage. The source
must expose variation in the endpoint's relative response.

\subsection{Rate separation over three tails}
\label{app:general-tail}

This study tests the rate separation of Theorem~\ref{thm:rate-separation}
across three tail shapes. The tail
floor is fixed at \(a=1\), with one of three shapes: flat, 16
levels spaced geometrically in \([0.25,2]\), and 32 levels proportional to
\(k^{-1/2}\), each level with the same multiplicity. The aspect ratio
\(\gamma\) is \(16\), \(64\), \(256\) or \(1024\), the head sources are
\((0.5,1,2,4)\) and \((1,3)\) with equal Newton-energy weights, and
\(\lambda/\mu_0\) is \(0.001\), \(0.25\) or \(0.9\). Of the 24 combinations of
tail, aspect ratio and source, 20 satisfy the hypotheses of part (iii) of the
theorem;
at \(\gamma=16\) the four-eigenvalue source has \(\zeta>1/4\), and the top
level of the power-law tail lies above the fold. The limiting quantities are
computed from the spectrum alone by \eqref{eq:appendix-general-edge},
\eqref{eq:appendix-head-quantities} and \eqref{eq:appendix-spike-measure}, at
the pair of the theorem, \(\nu=a-\lambda\) and
\(\theta_{\min}t=2\log(1/\zeta)\), and the mean responses are compared with
\(2{,}000\) Gaussian sketches at \(m=64\) (\(1{,}000\) at \(\gamma=1024\)) and
\(1{,}000\) at \(m=128\) for \(\gamma\le256\).

\begin{figure}[ht]
    \centering
    \includegraphics[width=\linewidth]{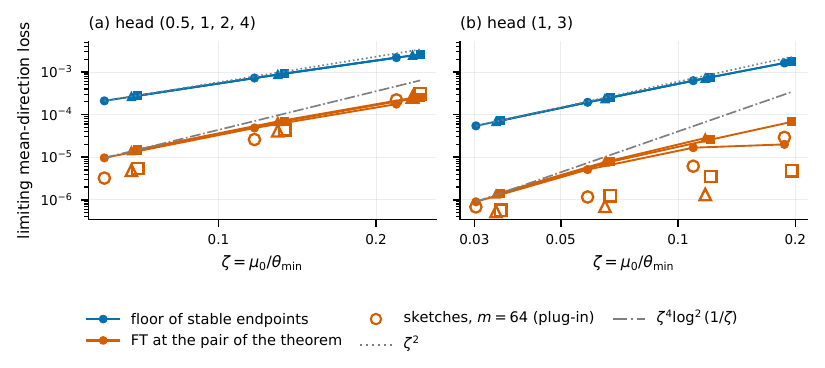}
    \caption{\textbf{Endpoint floor and FT loss against \(\zeta\)} at
    \(\lambda=\mu_0/4\), for the flat (circles), geometric (squares) and
    power-law (triangles) tails. Filled markers and lines are limits; open
    markers are the plug-in loss of the mean responses of Gaussian sketches
    at \(m=64\). The guides pass through the smallest \(\zeta\) of each
    panel.}
    \label{fig:rate-separation}
\end{figure}

\begin{figure}[ht]
    \centering
    \includegraphics[width=\linewidth]{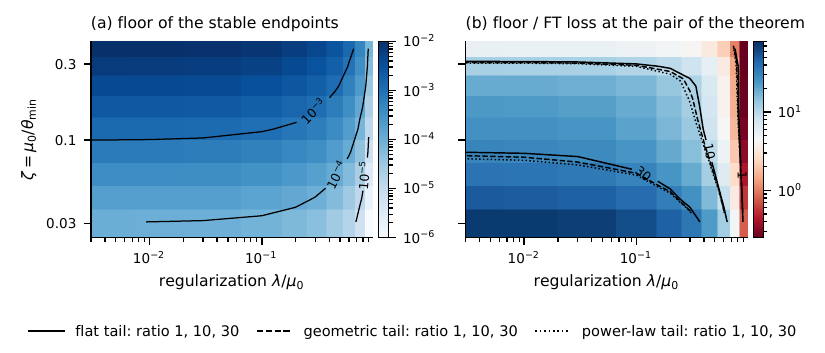}
    \caption{\textbf{Endpoint obstruction and FT's relative loss, in the limit.}
    Head \((0.5,1,2,4)\) over a tail with floor one, aspect ratios
    \(16\) to \(4096\). (a) Stable-endpoint mean-direction floor for
    the flat tail. (b) The floor divided by FT loss at the theorem's
    explicit pair; ratios above one favor FT. Contours at \(1\),
    \(10\) and \(30\) nearly coincide for the three tails.}
    \label{fig:regime-map}
\end{figure}

Figure~\ref{fig:rate-separation} compares the limiting losses across
three tail shapes. For \(\lambda/\mu_0\le0.25\), the endpoint floor is
\(9.9\) to \(405\) times the loss of the theorem's explicit FT pair over
these 20 configurations. The plotted rate curves are guides to the eye. A fine population-response search under the same
exposure cap finds still smaller FT losses, consistent with the value of
jointly tuning shift and time. The implemented selector instead scores
candidates by the local quadratic model (Section~\ref{sec:method}).

Figure~\ref{fig:regime-map} separates the size of the endpoint
obstruction from FT's relative performance over nine aspect ratios and
ten values of \(\lambda/\mu_0\) for each tail. The endpoint floor is
largest on this grid under weak regularization and at larger
\(\zeta\). In all \(90\) cells with \(\lambda/\mu_0\le0.3\) and
\(\zeta\le0.15\), it exceeds the explicit FT loss by at least a factor
of \(11\). The ratio falls below \(0.8\) at \(\lambda/\mu_0=0.9\),
where that pair offers no gain. As \(\zeta\) shrinks, the endpoint floor
also becomes small, so a large ratio can mean a small absolute reduction.

The open markers show the plug-in losses of the Gaussian-sketch mean
responses. The complete grid and uncertainty diagnostics accompany the code.

\subsection{Fixed-aspect-ratio scaling}

To test the proportional prediction, we hold \(d/m=16\) and use
\[
    (m,d)
    \in
    \{
        (16,256),
        (32,512),
        (64,1024),
        (128,2048),
        (256,4096),
        (512,8192)
    \}.
\]
The filter matched in the limit (\(\nu=18\), \(t=t_*\)) and a grid of stable
fixed-shift endpoints are evaluated on \(q=2^{17}/m\) disjoint workers at every
size, with no pilot selection. The quantity of the theorem is the
mean-direction loss, so we estimate it from the measured mean responses \(\hat r_1,\hat r_2\)
of the two spikes: for the source with equal Newton-energy weights,
\(\widehat R_\infty=\{(\hat r_1-\hat r_2)^2-\mathrm{se}^2\}/
\{2(\hat r_1^2+\hat r_2^2)\}\), with \(\mathrm{se}\) the standard error of the
paired difference, whose square is the noise carried by the squared gap. This
estimate has no \(\omega/q\) term, unlike the loss of the averaged direction,
which at a fixed total budget is dominated by that term once \(q\) falls to
\(256\). Each endpoint uses the worker-local guard of the experiments, and its
fallback rate is recorded.

\begin{figure}[ht]
    \centering
    \includegraphics[width=\linewidth]
        {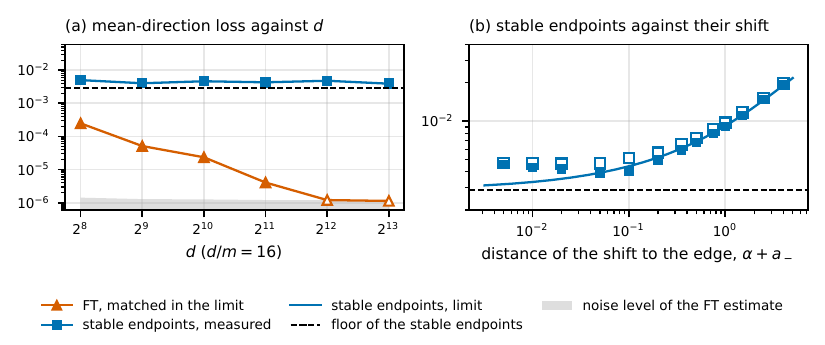}
    \caption{\textbf{Fixed aspect ratio \(d/m=16\).} (a) Mean-direction loss of the
    measured mean responses against \(d\): the filter matched in the limit
    falls to the noise level of the estimate (grey; an open marker is a value
    below it), while every stable endpoint stays above the floor of the family
    (dashed). (b) The mean-direction loss of the whole stable endpoint grid against
    its shift \(\alpha+a_-\) at \(d=1{,}024\) (open) and \(d=8{,}192\)
    (filled), with the limit (line): no shift reaches the floor, which the
    family approaches only as \(\alpha\to-a_-\).}
    \label{fig:fixed-gamma}
\end{figure}

The floor holds for every stable endpoint. Over the whole grid of
admissible negative shifts, the smallest
mean-direction loss is \(1.4\) to \(1.7\) times the floor \(0.0029\) at every
dimension, and it is approached only as the shift tends to the limiting edge
\(-a_-\), where the worker fallback rate rises (Figure~\ref{fig:fixed-gamma}b).
The filter matched in the limit, by contrast, has zero limiting loss. Its
estimate falls from \(2.5\times10^{-4}\) at \(d=256\) to the noise level
\(10^{-6}\) from \(d=2{,}048\) on (Figure~\ref{fig:fixed-gamma}a),
so the measured separation from the best
endpoint grows from a factor \(20\) to more than \(10^{3}\). Its normalized
worker variance is stable under proportional scaling (\(3.75\) at \(d=256\),
\(3.45\) at \(d=8{,}192\)), comparable to the endpoint's \(4.4\) to \(3.0\).
The advantage in the loss of the averaged direction therefore appears once
\(\widehat\omega/q\) falls below the endpoint loss, about five hundred workers
at every size (Theorem~\ref{thm:calibrated-workers}). The per-shift and
per-source tables are in the code repository.

\subsection{Fixed sketch size as the dimension grows}
\label{app:fixed-m}

Theorem~\ref{thm:rate-separation} is a proportional statement. This sweep
keeps \(m=16\) and lets \(d\) grow from \(10^3\) to \(10^5\) on the power-law
spectra of Appendix~\ref{app:power-law-head} (tail exponents \(0.6\), \(0.75\)
and \(0.9\); six head eigenvalues; \(\lambda=\mu_0/4\)).
In each cell the many-worker mean-direction loss is selected on
\(8{,}192\) workers and evaluated on \(8{,}192\) others, with a correction for
worker noise. The comparators are the best of 131 guarded stable shifts, the explicit pair of Theorem~\ref{thm:rate-separation} without
selection and the best pair of the 300-candidate FT grid.

For a source on the head, the best of these stable shifts stays on the same
scale as \(d\) grows, and the explicit pair stays \(2.05\) to \(9.5\) times below it (table).
The best grid pair is at least \(26\) times below it in all 15 cells, even
after adding twice its estimated noise level. The explicit pair's ratio shows
no trend in \(d\) for exponents \(0.75\) and \(0.9\); for exponent \(0.6\) it
drifts from \(3.6\) down to \(2.05\) as \(\zeta\) grows from \(0.25\) to
\(0.31\). With \(10\%\) or \(30\%\) of the Newton energy on the tail, the
explicit pair's loss is \(0.96\) to \(1.27\) times the endpoint's. The best grid
pair's loss is then at least \(1.9\) times below the endpoint's in all 30
cells, again after adding twice its estimated noise level.

\begin{center}
\scriptsize
\setlength{\tabcolsep}{4pt}
\textbf{Head source, \(m=16\).} Best of the 131 stable shifts, loss of the
explicit pair, and their ratio.\\[3pt]
\begin{tabular}{@{}rccccccccc@{}}
\toprule
& \multicolumn{3}{c}{Exponent \(0.6\)} & \multicolumn{3}{c}{Exponent \(0.75\)}
& \multicolumn{3}{c}{Exponent \(0.9\)} \\
\cmidrule(lr){2-4}\cmidrule(lr){5-7}\cmidrule(l){8-10}
\(d\) & Stable & Explicit & Ratio & Stable & Explicit & Ratio & Stable & Explicit & Ratio \\
\midrule
\(10^3\) & 0.0084 & 0.0024 & 3.57 & 0.0033 & 0.00066 & 4.93 & 0.0011 & 0.00018 & 6.21 \\
\(3\cdot10^3\) & 0.0074 & 0.0028 & 2.67 & 0.0036 & 0.00068 & 5.31 & 0.0016 & 0.00017 & 9.50 \\
\(10^4\) & 0.0079 & 0.0032 & 2.43 & 0.0030 & 0.00075 & 4.03 & 0.0012 & 0.00019 & 6.35 \\
\(3\cdot10^4\) & 0.0100 & 0.0035 & 2.84 & 0.0038 & 0.00075 & 5.00 & 0.0014 & 0.00018 & 7.93 \\
\(10^5\) & 0.0080 & 0.0039 & 2.05 & 0.0032 & 0.00078 & 4.10 & 0.0013 & 0.00019 & 6.76 \\
\bottomrule
\end{tabular}
\end{center}

\section{Independent-Pilot Worker Crossover}
\label{app:ensemble-experiments}

This experiment tests how many workers are needed to turn FT's lower
mean-direction loss into a gain for independently selected filters.
It fixes \(H=\operatorname{diag}(a_i-\lambda)\),
where \(a_i=i^{-\log(1000)/\log(500)}\), \(d=500\), \(m=16\) and
\(\lambda=10^{-4}\). For this spectrum, \(d_1(\lambda)=476.3\),
\(d_2(\lambda)=454.1\) and \(\mu_0=0.0391\). In each of five replications, an
independent 256-worker pilot selects one FT filter and one guarded endpoint
for each source and target \(q=1024\). The selected physical parameters are
frozen. A disjoint worker pool estimates \(R_\infty\) and \(\omega\), and
separate assessment pools measure the actual ray loss at increasing \(q\).
This design isolates worker averaging from filter retuning; pilot and
assessment costs are recorded separately.

On the above-fold source, FT has the smaller estimated mean-direction loss,
\(\widehat R_{\infty,\FT}=0.0056\) against
\(\widehat R_{\infty,\mathrm{end}}=0.0673\), but the larger normalized worker
variance, \(\widehat\omega_{\FT}=7.5\) against
\(\widehat\omega_{\mathrm{end}}=4.0\). The curve of
Theorem~\ref{thm:calibrated-workers} at these moments tracks the measured FT
loss within \(3\%\) at every \(q\) from \(1\) to \(1024\), where it gives
\(0.0128\) against a measured \(0.0129\), and it places the crossing at
\(q^*=49\); FT is measured worse at \(q=16\) and better at \(q=64\), and
reaches \(0.0129\) against \(0.0731\) at \(q=1024\)
(Figure~\ref{fig:mechanism}c). The
endpoint is measured up to \(22\%\) above its curve, at \(q=64\); for both
families the \(95\%\) interval across replications covers the curve at every
\(q\). The sufficient count of Corollary~\ref{cor:calibrated-crossover}, whose
constant six holds for every direction distribution, is \(587\) on this
source.

Below the fold the worker variances are large, \(120\) against \(89\), and
the mean-direction losses close, \(0.40\) against \(0.43\), so the predicted
crossing moves to \(q^*=365\) and is observed between \(256\) and \(1024\);
the isotropic source behaves in the same way (\(q^*=259\)). The source decides
how many workers finite time needs. The FT fallback rate is zero in the
moment-assessment sample and that of the guarded endpoint is about
\(0.12\%\), so the trend is not explained by changes in endpoint
admissibility.

\section{Closed-Loop Optimization and Data Experiments}
\label{app:next-stage}

\subsection{Common protocol}

All closed-loop experiments use fresh sketches at every outer iteration.
Unless otherwise stated, the local sketch size is \(m=16\), the primary
target is a certified relative objective gap of \(10^{-4}\), and the
prespecified secondary target is \(10^{-2}\). Runs terminate after 120
accepted rounds or the specified time budget. At each tolerance, a run
that does not reach the target before termination is counted as no hit.

Parameter reuse retains only physical shift and
stopping-time values; no sketch or factorization is reused across outer
iterations.

Method definitions and candidate-selection rules
appear in Appendix~\ref{app:algorithm}.

\subsection{Sampled covariance models}
\label{app:sampled-covariance}

This study defines a population signal before drawing the empirical
objective. Write \(\Sigma=\operatorname{diag}(s_1,\ldots,s_d)\), let
\(Z_{ij}\) be independent standard Gaussians, and generate
\[
    X=Z\Sigma^{1/2},\qquad y=X\beta+\varepsilon,\qquad
    F(x)=\frac{\|Xx-y\|^2}{2n}+\frac{\lambda}{2}\|x\|^2.
\]
We use \(d=128\), \(\lambda=0.01\), \(m=16\), and
\(q\in\{256,1024\}\). All methods start at zero and receive the same
raw-data gradient and HVP oracle \(Hv=X^\top(Xv)/n\). The empirical
head--tail block \(X_T^\top X_H/n\) is retained, so a population-head
signal produces tail components in the empirical gradient. Separate random
streams generate the signal, data, response noise and paired worker sketches.

\paragraph{Seven cases.}
The two-spike covariance has head eigenvalues \(7.5,15\); the spread-head
covariance has 12 logarithmically spaced eigenvalues from \(4\) to \(64\).
Both have tail eigenvalues proportional to \(z^{-3/4}\) for equally spaced
\(z\in[1,4]\), normalized to mean one, and are tested at \(n=128,512\).
The fifth case adds independent \(N(0,0.1^2)\) response noise to the
spread-head model at \(n=128\). The polynomial case uses
\(s_j\propto j^{-\log(1000)/\log(128)}\), normalized to unit mean over
coordinates \(13,\ldots,128\), with signal on the first 12 coordinates.
In these six cases, \(\beta_j=\xi_j/\sqrt{k s_j}\) on the \(k\) head
coordinates, with independent random signs \(\xi_j\), and zero elsewhere;
thus \(\beta^\top\Sigma\beta=1\). The remaining case uses three
population eigenvalue levels \(1,0.01,0.0001\) on \(16,42,70\) coordinates,
again normalized to unit tail mean, and allocates \(90\%\) of the
population signal energy to the head and \(10\%\) to a random tail
direction. The polynomial and multibulk cases use \(n=128\).
Responses are noiseless except in the designated noisy case.

\paragraph{Selection and measurement.}
Three paired seeds are run to relative empirical objective gap
\(10^{-4}\), with a 120-iteration budget and no time truncation.
FT uses the 300-candidate shift--time grid of Appendix~\ref{app:grid}.
Quality-aware reuse receives the same initial and refresh grid. The tuned
endpoint searches its 130-shift grid; endpoint reuse retains the physical
shift until a stability refresh. Native L-BFGS is run once per input and
appears at both worker counts. Dense reference solves and spectral
diagnostics are evaluator-only.

\begin{table}[ht]
    \centering
    \scriptsize
    \setlength{\tabcolsep}{2.3pt}
    \caption{\textbf{Sampled covariance models at \(q=1024\).}
    Accepted outer iterations to relative gap \(10^{-4}\), mean
    \(\pm\) sample standard deviation over three paired seeds.
    ``No hit'' means none reaches the target within 120 iterations;
    bold marks the fewest iterations in each row.
    FT and the tuned endpoint use \(c_Q\) except in the indicated column;
    FT reuse is quality-aware and endpoint reuse is stability-triggered.}
    \label{tab:closed-loop}
    \begin{tabular}{@{}lrrrrrrr@{}}
\toprule
 & \multicolumn{3}{c}{Finite time} & \multicolumn{2}{c}{Endpoint} & & \\
\cmidrule(lr){2-4}\cmidrule(lr){5-6}
Model & retuned & reuse & no $c_Q$ & retuned & reuse & RZP & L-BFGS \\
\midrule
Two spikes, $n=128$ & $\mathbf{4.0}\!\pm\!\mathbf{0.0}$ & $\mathbf{4.0}\!\pm\!\mathbf{0.0}$ & $\mathbf{4.0}\!\pm\!\mathbf{0.0}$ & $9.0\!\pm\!0.0$ & $9.7\!\pm\!0.6$ & $27.0\!\pm\!2.6$ & $8.0\!\pm\!1.0$ \\
Two spikes, $n=512$ & $\mathbf{3.0}\!\pm\!\mathbf{0.0}$ & $\mathbf{3.0}\!\pm\!\mathbf{0.0}$ & $\mathbf{3.0}\!\pm\!\mathbf{0.0}$ & $5.3\!\pm\!0.6$ & $5.3\!\pm\!0.6$ & $16.0\!\pm\!0.0$ & $6.0\!\pm\!0.0$ \\
Spread head, $n=128$ & $\mathbf{5.7}\!\pm\!\mathbf{0.6}$ & $6.0\!\pm\!0.0$ & $6.7\!\pm\!1.2$ & $18.0\!\pm\!2.6$ & $19.3\!\pm\!3.1$ & $47.7\!\pm\!6.0$ & $24.0\!\pm\!2.6$ \\
Spread head, $n=512$ & $\mathbf{4.0}\!\pm\!\mathbf{0.0}$ & $\mathbf{4.0}\!\pm\!\mathbf{0.0}$ & $\mathbf{4.0}\!\pm\!\mathbf{0.0}$ & $10.0\!\pm\!0.0$ & $10.7\!\pm\!0.6$ & $26.0\!\pm\!0.0$ & $16.0\!\pm\!0.0$ \\
Noisy head, $n=128$ & $\mathbf{18.3}\!\pm\!\mathbf{2.5}$ & $19.0\!\pm\!3.0$ & $21.3\!\pm\!2.5$ & $78.7\!\pm\!12.5$ & $99.3\!\pm\!16.8$ & no hit & $56.3\!\pm\!2.1$ \\
Polynomial, $n=128$ & $\mathbf{4.3}\!\pm\!\mathbf{0.6}$ & $\mathbf{4.3}\!\pm\!\mathbf{0.6}$ & $5.0\!\pm\!0.0$ & $16.7\!\pm\!5.5$ & $18.3\!\pm\!6.1$ & $25.3\!\pm\!4.2$ & $24.0\!\pm\!2.0$ \\
Multibulk, $n=128$ & no hit & no hit & no hit & no hit & no hit & no hit & no hit \\
\bottomrule
\end{tabular}

\end{table}

\begin{table}[ht]
    \centering
    \scriptsize
    \setlength{\tabcolsep}{2.3pt}
    \caption{\textbf{The same sampled inputs at \(q=256\).}
    Reporting conventions match Table~\ref{tab:closed-loop}.
    FT retuning and quality-aware reuse beat native L-BFGS in all
    18 paired runs across the six non-multibulk cases.}
    \label{tab:sampled-q256}
    \begin{tabular}{@{}lrrrrrrr@{}}
\toprule
 & \multicolumn{3}{c}{Finite time} & \multicolumn{2}{c}{Endpoint} & & \\
\cmidrule(lr){2-4}\cmidrule(lr){5-6}
Model & retuned & reuse & no $c_Q$ & retuned & reuse & RZP & L-BFGS \\
\midrule
Two spikes, $n=128$ & $\mathbf{5.0}\!\pm\!\mathbf{1.0}$ & $5.3\!\pm\!0.6$ & $6.0\!\pm\!1.0$ & $11.3\!\pm\!1.5$ & $12.0\!\pm\!2.0$ & $31.0\!\pm\!5.6$ & $8.0\!\pm\!1.0$ \\
Two spikes, $n=512$ & $\mathbf{3.7}\!\pm\!\mathbf{0.6}$ & $4.0\!\pm\!0.0$ & $4.0\!\pm\!0.0$ & $6.3\!\pm\!0.6$ & $6.7\!\pm\!0.6$ & $18.3\!\pm\!0.6$ & $6.0\!\pm\!0.0$ \\
Spread head, $n=128$ & $\mathbf{9.3}\!\pm\!\mathbf{0.6}$ & $9.7\!\pm\!1.2$ & $11.0\!\pm\!1.7$ & $24.0\!\pm\!4.6$ & $33.3\!\pm\!16.4$ & $51.3\!\pm\!8.1$ & $24.0\!\pm\!2.6$ \\
Spread head, $n=512$ & $\mathbf{4.7}\!\pm\!\mathbf{0.6}$ & $\mathbf{4.7}\!\pm\!\mathbf{0.6}$ & $5.7\!\pm\!0.6$ & $11.0\!\pm\!0.0$ & $11.3\!\pm\!1.2$ & $28.7\!\pm\!0.6$ & $16.0\!\pm\!0.0$ \\
Noisy head, $n=128$ & $\mathbf{21.7}\!\pm\!\mathbf{3.2}$ & $22.7\!\pm\!2.5$ & $23.7\!\pm\!2.5$ & $77.7\!\pm\!13.5$ & $100.0\!\pm\!14.9$ & no hit & $56.3\!\pm\!2.1$ \\
Polynomial, $n=128$ & $\mathbf{8.0}\!\pm\!\mathbf{0.0}$ & $8.3\!\pm\!0.6$ & $8.7\!\pm\!0.6$ & $16.3\!\pm\!1.5$ & $18.7\!\pm\!2.5$ & $30.7\!\pm\!4.7$ & $24.0\!\pm\!2.0$ \\
Multibulk, $n=128$ & no hit & no hit & no hit & no hit & no hit & no hit & no hit \\
\bottomrule
\end{tabular}

\end{table}

Every sampled input has \(m<d_2(\lambda)\).

\subsection{Nonlinear objectives}
\label{app:synthetic-problems}

Two sampled-data classification models test the method with a varying
Hessian. Both start at \(x_0=0\), and all generated inputs are saved.

\paragraph{Logistic.} \(n=1500\) observations and \(p=150\) features.
Rows are Gaussian with correlation \(0.85\) between neighbouring features,
and feature \(j\) is scaled by a geometric sequence from \(1\) to \(0.03\).
Labels follow the logistic model whose coefficient vector has norm \(3\) and a
uniformly random direction; \(\lambda=10^{-3}\).

\paragraph{Softmax.} \(n=1000\), \(p=60\) and four classes, that is \(180\)
parameters. Features are Gaussian plus a rank-six factor component, with the
same geometric scaling; labels follow the softmax model with coefficient
columns of norm \(3\); \(\lambda=10^{-3}\).

At \(q=1024\), retuned FT reaches the target in \(14.0\) iterations on
logistic and \(28.3\) on softmax; quality-aware reuse takes \(15.0\) and
\(31.7\). FT without \(c_Q\) takes \(12.0\) and \(27.0\), showing that
the filter retains its advantage without outer calibration. The tuned
endpoint takes \(46.3\) and \(91.7\) iterations
(Table~\ref{tab:additional-closed-loop}).

\begin{table}[ht]
    \centering
    \scriptsize
    \setlength{\tabcolsep}{2.3pt}
    \caption{\textbf{Nonlinear objectives.}
    Mean first-hit iterations to relative gap \(10^{-4}\),
    with three seeds. ``No hit'' denotes zero
    successes under the common iteration/time budget. Bold marks the
    fewest iterations in each row. Here FT uses the 90-candidate grid.}
    \label{tab:additional-closed-loop}
    \begin{tabular}{@{}lrrrrrrrr@{}}
\toprule
 & & \multicolumn{3}{c}{Baselines} & \multicolumn{4}{c}{Finite time and tuned endpoint} \\
\cmidrule(lr){3-5}\cmidrule(lr){6-9}
Problem & $q$ & RZP & endpoint & L-BFGS & FT & FT quality & FT, no $c_Q$ & tuned endpoint \\
\midrule
Logistic & 1024 & no hit & no hit & 56.0 & 14.0 & 15.0 & \textbf{12.0} & 46.3 \\
Softmax & 1024 & no hit & no hit & 45.0 & 28.3 & 31.7 & \textbf{27.0} & 91.7 \\
\bottomrule
\end{tabular}

\end{table}

\begin{figure}[ht]
    \centering
    \includegraphics[width=\linewidth]
        {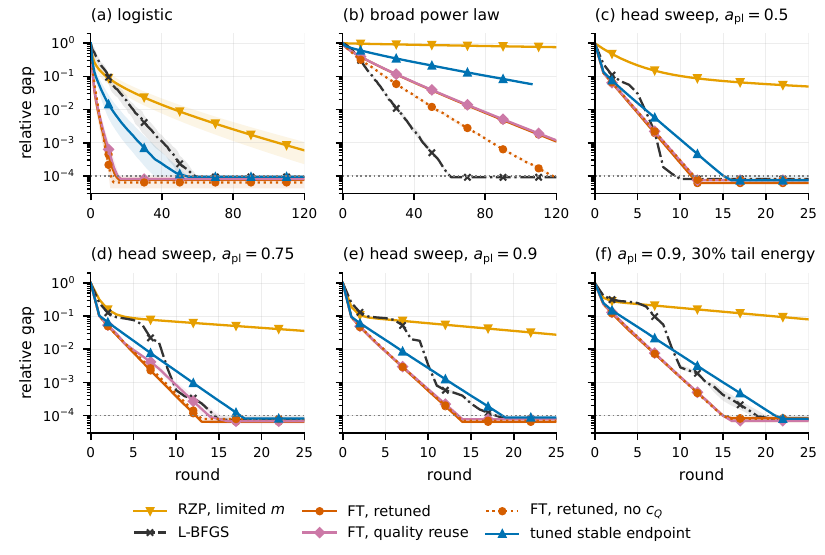}
    \caption{\textbf{Closed-loop trajectories at \(m=16\).} Certified
    relative gap against round, geometric mean over three seeds,
    seed range shaded. A run that reaches \(10^{-4}\) (dotted) is held at
    its final gap, and a curve ends where a seed exhausted its budget.
    (a) Logistic at \(q=1024\); (b) the fixed-Hessian,
    broad-source power law with \(d=10^4\),
    \(\kappa(A)=10^3\) and \(q=1024\); (c)--(f) the power-law-tail head
    sweep of Appendix~\ref{app:power-law-head} at \(d=10^4\) and
    \(q=1024\), first 25 of 100 rounds: tail exponents \(a_{\rm pl}=0.5\), \(0.75\)
    and \(0.9\) with \(10\%\) tail energy, and \(a_{\rm pl}=0.9\) with \(30\%\).
    RZP at limited \(m\) reaches the target in none of them.}
    \label{fig:convergence}
\end{figure}

\subsection{Corn: data, selection and protocol}
\label{app:corn}

Corn tests FT on real spectra with regularization selected by predictive
validation before the optimizer comparison.

\paragraph{Data and preprocessing.}
The Eigenvector corn dataset contains near-infrared spectra of 80 corn
samples and four measured properties: moisture, oil, protein and starch
\citep{eigenvectorCorn}. We use the \texttt{m5} instrument's 700 channels,
covering 1100--2498 nm in 2 nm increments, and retain all four responses.
A fixed split assigns 64 samples to development and 16 to held-out
evaluation. Each predictor and response is centered and scaled using
development-set statistics; cross-validation fits these transformations
separately within each training fold. Each response defines a ridge
objective \(\|Xx-y\|^2/(2n)+\lambda\|x\|^2/2\), with no separate
intercept after centering.

\paragraph{Weak regularization selected before optimization.}
An independent dataset screen evaluates predictive error, without running
FT or its competitors. Three repeats of five-fold cross-validation use
the grid \(\{0\}\cup\{10^{-10+j/2}:j=0,\ldots,32\}\).
For every corn response the pooled minimum occurs at zero. We fix the
common positive value \(\lambda=10^{-8}\): each response's CV error is
within \(0.03\%\) of its minimum. This choice and the retention of all
four outcomes precede the optimizer comparison. The held-out samples are
scored after optimization and do not enter parameter selection or stopping.

\paragraph{Matched comparison.}
All methods start at zero. Each of the six sketched methods evaluated on
corn in Table~\ref{tab:realdata-main} uses \(m=16\),
\(q\in\{64,256,1024\}\), three paired sketch seeds and a 120-iteration
budget. Streams are nested across worker counts and refreshed at each
iteration. FT uses the expanded 300-candidate grid with exposure at most
12 (Section~\ref{sec:method}). Native L-BFGS uses SciPy's L-BFGS-B with ten pairs, its native line search
and no HVP or added scalar. Its four completion runs change only the
iteration budget to 10,000.

\paragraph{Iteration gains and tuning work.}
All three FT policies reach the primary target in every tested
outcome/worker/seed combination, earlier than the paired tuned endpoint.
At \(q=256\), reuse reduces candidate evaluations by \(76\%\)--\(95\%\)
relative to full retuning while taking more outer iterations. Every
sketched iteration costs \(qm\) HVP columns; searching its cached
small-matrix factors adds no HVPs. Recorded solver times for retuned FT
are \(1.09\), \(10.10\), \(8.92\), and \(8.71\) seconds on moisture,
oil, protein and starch, versus \(0.19\), \(1.02\), \(1.14\), and
\(1.11\) for native L-BFGS to the same target. These host-contended
measurements accompany the iteration comparison.

\subsection{CT slice and superconductivity: data and protocol}
\label{app:uci-data}

These studies test whether FT's iteration gains extend to CT slice
prediction and superconductivity regression.

\paragraph{Data and grouped splits.}
The UCI CT slice dataset contains \(53{,}500\) rows with 384 histogram
features and a slice-location response
\citep{emrich2010ct,graf2011ctslice}. Superconductivity contains
\(21{,}263\) rows with 81 numerical features and critical temperature as
the response \citep{hamidieh2018critical,hamidieh2018superconductivitydata}.
Patient identifiers and chemical formulas define the respective groups.
Three seeds give paired 60/20/20 grouped training/validation/test splits,
subsampled to 2000/500/1000 rows. Features are standardized and responses
centered using training statistics only.

\paragraph{Selection and optimization.}
An optimizer-free geometry screen selects these two datasets. Each split
selects a common
ridge penalty from \(\{10^{-5},10^{-4},10^{-3},10^{-2}\}\) by validation
loss and freezes it across methods: CT uses \(10^{-2}\) on all splits,
and superconductivity uses \(10^{-4},10^{-4},10^{-3}\).
The saved studies use \(m=16\), \(q\in\{64,256\}\), 120 outer iterations
and a 180-second solver cap. Table~\ref{tab:realdata-main} reports
\(q=256\); none of these runs is time-censored. These studies use the
90-candidate FT grid of Appendix~\ref{app:grid}; corn uses the expanded grid of
Appendix~\ref{app:corn}.
Reuse and baseline rules follow Section~\ref{sec:method}; endpoint reuse
was not run here. Test data enter neither selection nor stopping.

\paragraph{Primary and secondary targets.}
CT reaches \(10^{-4}\) on every FT run. Superconductivity
reaches this target on one split for each FT policy, while the endpoints
and L-BFGS exhaust the iteration budget. At the prespecified secondary
target \(10^{-2}\), retuned FT, quality reuse and plain FT succeed on all
three superconductivity splits in \(16.7\), \(24.3\) and \(13.7\)
iterations on average, against \(38.0\) for the tuned endpoint and
\(53.7\) for L-BFGS.

\subsection{High-dimensional fixed-Hessian boundary}
\label{app:broad-source}

This control tests performance when most gradient energy lies below the
fold. It uses a fixed Hessian with \(d=10^4\),
\(A=\operatorname{diag}(a_i)\), \(a_i=i^{-\log\kappa(A)/\log d}\),
\(\lambda=0.1/\kappa(A)\), and \(H=A-\lambda I\), with
\[
    \kappa(A)\in\{250,1000,4000\}.
\]
The solution is proportional to \((\xi_i/\sqrt{a_i})_i\), where the
\(\xi_i\) are independent standard Gaussians, normalized to unit
\(A\)-norm. Thus all \(d\) distinct curvature modes are active at
\(x_0=0\), with equal expected Newton energy. The local sketch remains
\(m=16\), and the source initially places less than \(0.21\%\) of its
Newton energy above the fold (\(0.08\%\), \(0.15\%\) and \(0.20\%\) for the three
condition numbers). These experiments therefore
lie outside the setting of Theorem~\ref{thm:rate-separation}, whose source
sits on a head above the tail.

Runs use \(q\in\{256,1024\}\), three seeds, and an extended time cap. At
\(q=1024\), a 100-round budget permits \(1{,}638{,}400\) sketch
columns. Table~\ref{tab:powerlaw-round100} compares gaps under this
common sketch-work budget.

\begin{table}[ht]
    \centering
    \scriptsize
    \setlength{\tabcolsep}{4pt}
    \caption{\textbf{Fixed-Hessian broad-source control at \(d=10^4\).}
    Certified relative gap after 100 rounds, averaged over three seeds,
    under a budget of \(1{,}600q\) HVP columns. Runs that converged
    earlier retain their final gap. FT uses quality-aware reuse with
    \(c_Q\); the tuned stable endpoint uses the same calibration.
    The ratio compares their gaps; larger than one favors FT.
    The released full table includes every FT variant.}
    \label{tab:powerlaw-round100}
    {%
        \begin{tabular}{@{}rrrrrr@{}}
\toprule
$\kappa(A)$ & $q$ & RZP & tuned endpoint & FT quality & endpoint / FT \\
\midrule
250 & 256 & 0.760 & 0.00548 & $2.42\times10^{-4}$ & 22.6 \\
250 & 1024 & 0.759 & 0.00414 & $1.55\times10^{-4}$ & 26.7 \\
1,000 & 256 & 0.794 & 0.071 & 0.00594 & 11.9 \\
1,000 & 1024 & 0.794 & 0.067 & 0.00311 & 21.5 \\
4,000 & 256 & 0.833 & 0.244 & 0.067 & 3.6 \\
4,000 & 1024 & 0.833 & 0.245 & 0.034 & 7.2 \\
\bottomrule
\end{tabular}

    }
\end{table}

At \(q=1024\), FT with quality-aware reuse has gaps \(7\) to \(27\)
times smaller than the tuned stable endpoint (Table~\ref{tab:powerlaw-round100}).
The full table also shows that FT without \(c_Q\) improves over RZP.
These are objective gaps over a measured horizon; the endpoint floor of
Proposition~\ref{prop:negative-endpoint-floor} concerns the mean direction
of one round and does not by itself imply a limiting objective gap.

At condition number \(250\), calibrated FT variants and uncalibrated
retuning reach the primary target at \(q=1024\).
At \(1000\), only FT retuning without \(c_Q\) reaches it; at \(4000\), no
sketched method does. The calibration optimizes the current step.

FT improves on the endpoint even for this broad source. L-BFGS
reaches the primary target in \(32.0\), \(60.7\), and \(112.3\) rounds on
the three problems, respectively, and remains a strong practical baseline.

\subsection{Power-law-tail head sweep at \texorpdfstring{\(d=10^4\)}{d=10\textasciicircum 4}}
\label{app:power-law-head}

This sweep tests whether FT's head-response advantage persists when the
gradient also carries tail energy. It adds a six-eigenvalue head to the
power-law family used in the broad-source control above.

\paragraph{Setup.}
We use tail eigenvalues
\(h_i=i^{-a_{\rm pl}}\) for \(a_{\rm pl}\in\{0.5,0.6,0.75,0.9\}\) on
\(d-6\) coordinates, with six head eigenvalues geometrically spaced from
\(1.5\) to \(6\) times the tail's top eigenvalue,
\(\lambda=\mu_0/4\) and \(m=16\). The head lies above the sketched tail:
the largest outlier statistic is \(0.60\), at \(a_{\rm pl}=0.5\), and \(0.42\),
\(0.32\) and \(0.29\) at \(a_{\rm pl}=0.6\), \(0.75\) and \(0.9\).
Every source places \(10\%\) or \(30\%\) of its Newton energy on a
Gaussian tail vector. The initial gradient therefore has a nonzero component
on every eigenvector, rather than being confined to a small invariant
subspace. This tests response matching across six head eigenvalues and a
tail, beyond the two-spike example of Section~\ref{sec:spiked-experiment}.

Heavier tails move the fold toward the tail's top eigenvalue:
\(\zeta=\mu_0/1.5\) is \(0.49\), \(0.29\), \(0.15\) and \(0.086\), and
\(\kappa(A)\) is \(32\), \(54\), \(105\) and \(186\), for the four exponents.
We use three paired seeds, \(q=1024\), a 100-round cap and the
300-candidate grid.

\paragraph{Iteration gains.}
Table~\ref{tab:power-law-head} and Figure~\ref{fig:convergence}(c)--(f)
give the results. Retuned FT reaches the target in fewer rounds than the
endpoint with per-round retuning in all 24 paired runs, as does FT without \(c_Q\);
the ratio of their rounds is \(1.3\) to \(1.4\) for every exponent, and RZP
at limited \(m\) reaches the target in none.

After one round FT leaves \(0.2\%\) to \(4\%\) of the remaining Newton
energy on the head, the endpoint \(1.8\%\) to \(14\%\). The ratio does not
grow for heavier tails: with \(10\%\) tail energy the tail's response
mismatch dominates the endpoint's mean-direction loss (floor proxy \(0.050\) to
\(0.054\) at every exponent).

L-BFGS tracks \(\kappa(A)\), from
\(10\) rounds at \(a_{\rm pl}=0.5\) to \(18.7\) at \(a_{\rm pl}=0.9\); retuned FT is
ahead of it for \(a_{\rm pl}=0.75\) (\(13\) against \(15\)) and \(a_{\rm pl}=0.9\)
(\(14\) against \(18.7\)) and behind it for \(a_{\rm pl}=0.5\) (\(12\) against
\(10\)). With \(30\%\) tail energy every sketched arm needs at most four
more rounds and the ordering is unchanged.

\begin{table}[ht]
    \centering
    \scriptsize
    \setlength{\tabcolsep}{2.6pt}
    \caption{\textbf{Power-law-tail head sweep at \(d=10^4\), \(10\%\) tail
    energy, \(q=1024\).} Accepted outer iterations to relative gap
    \(10^{-4}\), mean \(\pm\) sample standard deviation over three paired
    seeds; ``no hit'' means none within 100 iterations; bold marks the
    fewest iterations in each column.}
    \label{tab:power-law-head}
    {\begin{tabular}{@{}lrrrr@{}}
\toprule
 & \multicolumn{4}{c}{$q=1024$} \\
\cmidrule(lr){2-5}
Method & $a_{\rm pl}=0.5$ & $a_{\rm pl}=0.6$ & $a_{\rm pl}=0.75$ & $a_{\rm pl}=0.9$ \\
\midrule
\textbf{FT, retuned} & $12.0\!\pm\!0.0$ & $\mathbf{12.0}\!\pm\!\mathbf{0.0}$ & $\mathbf{13.0}\!\pm\!\mathbf{0.0}$ & $\mathbf{14.0}\!\pm\!\mathbf{0.0}$ \\
\textbf{FT, quality reuse} & $12.0\!\pm\!0.0$ & $\mathbf{12.0}\!\pm\!\mathbf{0.0}$ & $14.7\!\pm\!1.2$ & $\mathbf{14.0}\!\pm\!\mathbf{0.0}$ \\
\textbf{FT, no $c_Q$} & $12.0\!\pm\!0.0$ & $12.3\!\pm\!0.6$ & $\mathbf{13.0}\!\pm\!\mathbf{0.0}$ & $\mathbf{14.0}\!\pm\!\mathbf{0.0}$ \\
\midrule
Tuned endpoint & $15.7\!\pm\!0.6$ & $17.0\!\pm\!0.0$ & $18.0\!\pm\!0.0$ & $19.0\!\pm\!0.0$ \\
Endpoint reuse & $16.0\!\pm\!0.0$ & $17.0\!\pm\!0.0$ & $18.3\!\pm\!0.6$ & $20.0\!\pm\!0.0$ \\
RZP, limited $m$ & no hit & no hit & no hit & no hit \\
Native L-BFGS & $\mathbf{10.0}\!\pm\!\mathbf{0.0}$ & $\mathbf{12.0}\!\pm\!\mathbf{0.0}$ & $15.0\!\pm\!0.0$ & $18.7\!\pm\!0.6$ \\
\bottomrule
\end{tabular}
}
\end{table}

\paragraph{Rounds after the first.}
On a quadratic, \(\zeta\) and the outlier statistic \(m_\theta\) depend only on
\(H\), \(m\) and \(\lambda\), so they stay constant along the trajectory; only
the source changes. For exponent \(0.6\), \(10\%\) initial tail energy and
\(q=1024\) (gap: geometric mean over three seeds; head share: median share of
the remaining Newton energy on the head):

\begin{center}
\scriptsize
\begin{tabular}{@{}lcccc@{}}
\toprule
After round & 1 & 2 & 5 & 10 \\
\midrule
Gap, FT retuned & 0.11 & 0.058 & 0.0079 & \(2.8\times10^{-4}\) \\
Gap, tuned endpoint retuned & 0.12 & 0.071 & 0.017 & \(1.6\times10^{-3}\) \\
Head share, FT & 2.2\% & 3.5\% & 2.6\% & 2.7\% \\
Head share, endpoint & 8.8\% & 6.0\% & 6.6\% & 6.6\% \\
\bottomrule
\end{tabular}
\end{center}

Round 1 is nearly a tie: both methods remove almost all of the head error
and leave most of the tail error. This example lies outside
Corollary~\ref{cor:tail-energy}, which needs the tail energy small relative
to \(\zeta^2\approx0.085\), so no round-1 separation is predicted. The later
gains come from the tail error, which Propositions~\ref{prop:any-source}
and~\ref{prop:tail-band} address; the run with zero initial head energy below
measures them.

Theorem~\ref{thm:rate-separation} explains the steps in which the error
sits on the head. Those steps dominate on the sampled models of
Appendix~\ref{app:sampled-covariance}, where the gains are larger (\(1.8\)-
to \(4.3\)-fold fewer rounds, against \(1.3\) to \(1.4\) here). There the
error stays above the fold for several rounds: after round 1 at \(q=1024\),
FT leaves \(14\%\) to \(50\%\) of the remaining Newton energy above the fold
and the tuned endpoint \(73\%\) to \(93\%\) (medians over three seeds and six
models). On the two sampled models replayed from the same state and workers
(two-head with \(n=512\) and noisy spread-head), one FT step at the start
leaves \(3.9\) and \(4.8\) times less of the gap than the best stable shift,
and \(1.5\) to \(2.1\) times less after one or two rounds.

\paragraph{Zero initial head energy.}
A run on the same Hessians and seeds starts with all Newton energy
on the tail. At \(q=1024\), FT with full retuning reaches \(10^{-4}\) in
\(14.8\) rounds on average against \(20.1\) for the tuned endpoint with full
retuning, with fewer rounds in all 12 paired runs. From round 2 on, FT's
steps leave a median \(55\%\) of the tail energy against \(65\%\) for the
endpoint's. FT with quality-aware reuse needs \(16.2\) rounds; the endpoint with
reuse reaches the target in 6 of 12 runs within 100 rounds, and RZP in none.
The ratio of mean rounds, endpoint over FT, is \(1.10\) at \(q=256\) and
\(1.35\) at \(q=1024\).

\subsection{Cumulative cost to a common accuracy}
\label{app:cumulative-cost}

The table gives cumulative costs to relative gap \(10^{-4}\) at \(q=1024\) from
the saved logs, with every run kept; a run that misses the target is charged
the full cap, 120 rounds on the sampled models and 100 in the power-law
sweep. The sampled models are the six non-multibulk cases of
Section~\ref{sec:closed-loop} (\(d=128\)); on the multibulk control no method
reaches the target. Round trips count sequential stages: FT and the tuned
endpoint use two per round (spectral summaries, then candidate directions),
plus one when a quality check triggers a full search; the 64-worker selection
below adds one per round, and RZP uses one. HVPs are
in thousands. Bytes are modeled payloads in GiB, with two vectors per candidate and
worker. RZP is the fixed-size rule of \citet{romanov2025newton}, run as
published (Appendix~\ref{app:baselines}).

\begin{center}
\scriptsize
\setlength{\tabcolsep}{3pt}
\begin{tabular}{@{}llrrrrrr@{}}
\toprule
Setting & Method & Reached & Rounds & Round trips & HVPs & Candidates
& GiB \\
\midrule
Sampled & FT, retuned & 18/18 & 6.6 & 13.1 & 107 & 1{,}967 & 3.88 \\
Sampled & FT, quality reuse & 18/18 & 6.7 & 13.7 & 110 & 525 & 1.04 \\
Sampled & FT without \(c_Q\), retuned & 18/18 & 7.3 & 14.7 & 120 & 2{,}200 & 4.34 \\
Sampled & FT, 64-worker selection & 18/18 & 16.4 & 49.2 & 269 & 4{,}933 & 0.653 \\
Sampled & Tuned endpoint, retuned & 18/18 & 22.9 & 45.9 & 376 & 2{,}983 & 5.87 \\
Sampled & Tuned endpoint, reuse & 18/18 & 27.1 & 54.2 & 444 & 407 & 0.828 \\
Sampled & RZP, limited \(m\) & 15/18 & 43.7 & 43.7 & 715 & 44 & 0.0853 \\
\midrule
Power law & FT, retuned & 24/24 & 13.2 & 26.5 & 217 & 3{,}975 & 608 \\
Power law & FT, quality reuse & 24/24 & 13.6 & 27.8 & 223 & 628 & 96.9 \\
Power law & FT without \(c_Q\), retuned & 24/24 & 13.6 & 27.2 & 223 & 4{,}075 & 623 \\
Power law & FT, 64-worker selection & 24/24 & 13.6 & 40.8 & 223 & 4{,}089 & 42.0 \\
Power law & Tuned endpoint, retuned & 24/24 & 18.3 & 36.6 & 300 & 2{,}378 & 364 \\
Power law & Tuned endpoint, reuse & 24/24 & 19.0 & 38.1 & 312 & 261 & 41.3 \\
Power law & RZP, limited \(m\) & 0/24 & 100.0 & 100.0 & 1{,}638 & 100 & 15.3 \\
\bottomrule
\end{tabular}
\end{center}

The ratios of Section~\ref{sec:closed-loop} are ratios of these pooled
means, for FT with full retuning or reuse against the endpoint with either
rule: \(3.3\) to \(4.1\) on the sampled models and \(1.3\) to \(1.4\) in the
power-law sweep; with full retuning on both sides they are \(3.5\) and
\(1.4\). Per model, rounds on the sampled models fall \(1.8\)- to
\(4.3\)-fold. In bytes the picture is mixed. As implemented, FT with full
retuning sends more than the endpoint with full retuning in the power-law
sweep (\(608\) against \(364\) GiB) and less on the sampled models (\(3.88\)
against \(5.87\)); with reuse FT sends more in both settings.

Two changes cut FT's traffic. Quality-aware reuse scores
\(3.7\) to \(6.3\) times fewer candidates than full retuning, with about the
same number of rounds; in the power-law sweep it cuts FT's traffic from
\(608\) to \(96.9\) GiB. The 64-worker variant
selects \((\alpha,t)\) on 64 of the 1,024 workers and averages the other
960 directions at the selected pair, which those workers return in an
additional exchange per round. The pair
is then independent of the averaged workers, so
Theorem~\ref{thm:calibrated-workers} bounds each step (the independent-pilot
mode of Appendix~\ref{app:selection-modes}). In the power-law sweep this cuts
FT's modeled traffic from \(608\) to \(42.0\) GiB, close to the endpoint's
\(41.3\) GiB with reuse, at about the same rounds
(\(13.6\) against \(13.2\)). On the sampled models it costs rounds (\(16.4\)
against \(6.6\)).

\subsection{Restricted shifts and search budget}
\label{app:ablation}

We restricted FT to nonnegative shifts or to the zero shift and varied the
number of candidates on three cases: the two-head and
noisy spread-head sampled models and corn protein. The runs use the original
seeds and sketches, \(m=16\) and \(q=1024\) (\(256\) for corn). Entries are
mean rounds to \(10^{-4}\) with the range over three runs, or the number of runs
that reach the target within 120 rounds.

\begin{center}
\scriptsize
\setlength{\tabcolsep}{4pt}
\begin{tabular}{@{}lccc@{}}
\toprule
Family (candidates) & Two-head & Noisy spread-head & Corn protein \\
\midrule
Signed FT (300) & 3.0 [3--3] & 18.3 [16--21] & 38.3 [36--40] \\
Signed FT (130) & 3.0 [3--3] & 18.0 [16--20] & 38.7 [37--40] \\
Signed FT, coarse (81) & 3.0 [3--3] & 19.3 [16--22] & 39.0 [38--40] \\
FT with \(\alpha\ge0\) (125) & 7.3 [7--8] & 1 of 3 reach & 0 of 3 reach \\
FT with \(\alpha\ge0\) (300) & 7.3 [7--8] & 1 of 3 reach & 0 of 3 reach \\
FT with \(\alpha=0\) (25) & 7.3 [7--8] & 1 of 3 reach & 0 of 3 reach \\
FT with \(\alpha=0\) (300) & 7.3 [7--8] & 1 of 3 reach & 0 of 3 reach \\
Tuned endpoint (130) & 5.3 [5--6] & 78.7 [66--91] & 93.7 [82--100] \\
Tuned endpoint (300) & 5.3 [5--6] & 78.3 [66--90] & 93.3 [81--100] \\
\bottomrule
\end{tabular}
\end{center}

FT restricted to \(\alpha\ge0\) or \(\alpha=0\) needs more rounds than the tuned
endpoint or misses the target, even with 300 candidates. The \(\alpha\ge0\)
arms chose \(\alpha=0\) in all 1,478 of their rounds, so their rows match the
\(\alpha=0\) rows. Signed FT with 81 candidates stays within one round of the
300-candidate grid, and 300 candidates change the endpoint's rounds by less
than one. In the closed loops of Appendices~\ref{app:sampled-covariance}
and~\ref{app:power-law-head} at \(q=1024\), the selected FT shift lay past the
stability edge of the current workers in every logged round (118 to 326
rounds per arm and setting). The gain comes from negative shifts.

\subsection{Full retuning with a retained reference}
\label{app:retained-run}

Proposition~\ref{prop:retained-reference} covers selection on the current
workers when a reference pair fixed before the current sketches are drawn
stays among the candidates. The rules of Algorithm~\ref{alg:server-ft} do not always keep such a
pair. With quality-aware reuse at \(q=1024\), the exposure screen removed the
stored pair in 7 of 103 later rounds on the sampled models and in 5 of 302 in
the power-law sweep, and full retuning does not include it by default. We
therefore reran full retuning at
\(q=1024\) with one change. From round 2 on, the previous round's selected
pair is one more candidate; it is scored by the same calibrated model and is
exempt from the exposure screen. Round 1 has no reference. The seeds, sketches
and all other settings are those of the full-retuning runs, and two of these runs
were first reproduced exactly. The variant needs the same rounds as full
retuning without the retained pair in every paired run: all 18 on the sampled models (\(6.56\) on
average) and all 24 in the power-law sweep (\(13.25\)). The retained pair was
selected in 18 of 100 later rounds on the sampled models and in 59 of 294 in
the power-law sweep. Its exposure on the current workers reached \(12.45\),
above the screen's cap of 12. The step bound of
Proposition~\ref{prop:retained-reference} therefore holds for this variant
from round 2 on, with one extra candidate per round and no change in rounds.

\section{Thresholds and Fixed-Budget Allocation}
\label{app:sweep}

\subsection{Threshold map}

Table~\ref{tab:threshold-map-full} records the effective-dimension
thresholds of the spiked mechanism models and the real-data objectives.
Each lies below the fold at \(m=16\). These scales locate the local sketch
cap relative to endpoint matching and RZP's sketch-selection guarantee.

\begin{table}[ht]
    \centering
    \scriptsize
    \setlength{\tabcolsep}{2.5pt}
    \caption{\textbf{Thresholds of the spiked models and real data.}
    At the initial iterate and stated regularization: the fold scale
    \(d_2(\lambda)\), the debiasing threshold \(d_1(\lambda)\), the lower
    scale \(1.5\,d_1(\lambda)\) in RZP's sketch-selection guarantee, and the fraction of Newton
    energy above the fold of a sketch of size \(16\). Corn shares one
    Hessian across four outcomes; its head-energy range covers all four. CT slice
    and superconductivity give ranges over their three grouped splits.
    A dash marks a quantity not evaluated for that experiment.}
    \label{tab:threshold-map-full}
    \resizebox{0.8\linewidth}{!}{%
        \begin{tabular}{lrrrrrr}
\toprule
Problem & $d$ & $\lambda$ & $d_2(\lambda)$ & $d_1(\lambda)$ & $1.5\,d_1(\lambda)$ & Head energy \\
\midrule
Spiked model, $d=256$ & 256 & 0.75 & 85 & 147 & 221 & -- \\
Spiked model, $d=1024$ & 1,024 & 0.75 & 335 & 586 & 879 & -- \\
Corn (m5) & 700 & $10^{-8}$ & 62.9 & 63.0 & 94.4 & 95.0--99.8\% \\
CT slice & 384 & 0.01 & 317.4--320.1 & 338.6--341.1 & 507.9--511.7 & 84.4--86.3\% \\
Superconductivity & 81 & $10^{-4}$, 0.001 & 62.8--75.0 & 68.5--77.3 & 102.7--116.0 & 83.2--86.9\% \\
\bottomrule
\end{tabular}

    }
\end{table}

\subsection{Budget-matched sketch-size sweep}

For each local sketch size \(m\), an independent pilot selects one FT filter
and one endpoint filter. The policies are then frozen and assessed on
disjoint workers at total budgets \(N=qm\in\{2^{13},2^{15},2^{17}\}\). The
assessment budget excludes pilot selection, whose cost is reported separately
in the code repository. The problems are the polynomial spectrum of
Appendix~\ref{app:ensemble-experiments} (\(d=500\), \(\lambda=10^{-4}\)), two
spikes \((32,16)\) on a flat background \(b=1\) (\(d=1{,}024\),
\(\lambda=0.75\)) and the power law \(h_k=k^{-1/2}\) (\(d=2{,}000\)) with
\(\lambda\in\{10^{-2},10^{-1},1\}\). Figure~\ref{fig:mechanism}b shows the head
source of the polynomial spectrum at the largest budget; the code
repository tabulates the other budgets, problems and sources.

On the weakly regularized problems, FT has lower loss throughout the tested
below-fold range, with the largest relative advantage at small \(m\). The
gap narrows as \(m\) approaches the fold or effective-dimension scale.

The strongly regularized control locates the transition to endpoint
matching. At \(\lambda=1\), FT has higher loss at the smallest sketch and
becomes indistinguishable from the endpoint as \(m\) grows. The recorded RZP
fallback fraction is \(100\%\) through \(m=128\) and \(0\%\) at
\(m=256,512\). The scale \(1.5d_1(\lambda)\) is the lower end of RZP's
selection guarantee; acceptance uses the empirical Stieltjes test. Their
test accepts with high probability once \(m\ge2d_1(\lambda)\), under its
stated assumptions \citep[Section~3]{romanov2025newton}.

\section{Reproducibility}
\label{app:reproducibility}

\subsection{Protocols and objectives}

Every experiment has a protocol frozen before
execution.

All objectives have the form \(F(x)=f(x)+\tfrac{\lambda}{2}\|x\|^2\).
Quadratics use \(f(x)=\tfrac12x^\top Hx-b^\top x\) with \(H\succeq0\) and the
exact solution \(x^\star=(H+\lambda I)^{-1}b\). Binary logistic regression
uses \(f(x)=n^{-1}\sum_i\log(1+e^{-y_ia_i^\top x})\) with
\(y_i\in\{-1,1\}\). Softmax regression uses the mean cross-entropy; the final
class coefficient is fixed to zero for identifiability, all retained
coefficients are regularized, and no unpenalized intercept is used. Ridge
regression uses \(f(x)=(2n)^{-1}\|Xx-y\|^2\).

\subsection{Data and preprocessing}

Corn is distributed by Eigenvector Research at
\url{https://www.eigenvector.com/data/Corn/}. The source archive is
\texttt{corn.mat\_.zip}; its \texttt{m5spec.data} and
\texttt{propvals.data} arrays provide the inputs and four responses.
Appendix~\ref{app:corn} gives the data and selection protocol.

CT slice location (UCI 206, DOI 10.24432/C5CP6G) uses
\texttt{slice\_localization\_data.csv}; superconductivity (UCI 464,
DOI 10.24432/C53P47) uses \texttt{train.csv} and \texttt{unique\_m.csv}.
Appendix~\ref{app:uci-data} gives their common-objective
comparison and the grid used by these saved runs.

\subsection{Reference solutions and certified gaps}

Reference solutions are analytic for diagonal quadratics, obtained by a
separately charged direct solve for ridge objectives, and obtained by a
high-accuracy reference optimizer for nonlinear objectives. For the computed
reference point \(x_{\mathrm{ref}}\), strong convexity gives
\(F(x_{\mathrm{ref}})-F(x^\star)\le\Delta_{\mathrm{ref}}
:=\|\nabla F(x_{\mathrm{ref}})\|^2/(2\lambda)\). With
\(G_0=F(x_0)-F(x_{\mathrm{ref}})\), the recorded certified relative gap is
\begin{equation}
    \widehat G_k
    =
    \max\left\{
        0,\,
        \frac{F(x_k)-F(x_{\mathrm{ref}})+\Delta_{\mathrm{ref}}}{G_0}
    \right\},
    \label{eq:certified-gap}
\end{equation}
which upper-bounds the true objective gap relative to the same normalization.
First-hit times are computed from \(\widehat G_k\), not from an interpolated
trajectory.

\subsection{Line search and failure handling}

Every sketched method uses the same Armijo backtracking on the objective.
For the selected direction \(p\), which includes \(c_Q\) when the method
uses it, the trial steps are \(s=1,\tfrac12,\tfrac14,\ldots\), and a step is
accepted when
\[
    F(x-sp)\le F(x)-10^{-4}\,s\,g^\top p.
\]
The step is halved at most 35 times, so the smallest trial step is
\(2^{-35}\approx2.9\times10^{-11}\); there is no other lower bound on the
step. If \(g^\top p\le0\) or is not finite, or if no trial step is accepted,
the run stops with a recorded failure status, the failed round is not
counted, and every target not yet reached is recorded as a miss.
L-BFGS uses the line search of SciPy's L-BFGS-B.

\subsection{Randomness, pairing and resource accounting}

Every run records the random seeds of problem or split construction, worker
sketches, pilot selection, moment estimation and ray-loss assessment.
Competing sketch methods use paired sketches whenever their admissibility
rules allow a common worker stream, and outer rounds use fresh sketches.
Independent-pilot experiments use disjoint pilot, moment and assessment
streams; filters selected on a pilot are frozen before assessment and are not
retuned as \(q\) changes. Same-pool and independent-pilot results are not
pooled in summaries.

One HVP equivalent is one column passed through the oracle; an \(m\)-column
block counts as \(m\). Filtering uses cached factors and adds no HVPs.
Data preparation, held-out evaluation and reference fitting sit outside
solver HVP totals. L-BFGS uses no HVPs; its gradient calls and rounds are
recorded. Serial runs use a Windows 11 desktop (ten-core Intel Core Ultra 5 225F,
32 GB RAM), Python 3.12--3.13, NumPy 2.1--2.5, SciPy 1.15--1.18 and
one to four BLAS threads. The sampled-covariance study runs up to three
single-threaded replicates concurrently. Corn runs up to four independent
two-threaded replicates concurrently. Appendix~\ref{app:algorithm} models
distributed costs.

\end{document}